%% file: main.tex
\documentclass[11pt,noindex]{writeup}

\usepackage[numbers,sort&compress]{natbib}
\usepackage{xurl}
\usepackage{array,tabularx,multirow}
\usepackage{caption,subcaption}
\usepackage{etoc}
\newtheorem{openprob}[theorem]{Open problem}
\crefname{openprob}{Open problem}{Open problems}
\usepackage{thm-restate}
\usetikzlibrary{arrows.meta,positioning,calc,fit}
\graphicspath{{figures/}}

\newcolumntype{Y}{>{\raggedright\arraybackslash}X}

\newcommand{\R}{\mathbb{R}}
\newcommand{\C}{\mathbb{C}}
\newcommand{\Z}{\mathbb{Z}}
\newcommand{\tp}{^{\top}}
\newcommand{\sym}{\operatorname{sym}}
\newcommand{\rk}{\operatorname{rank}}
\newcommand{\tr}{\operatorname{tr}}
\newcommand{\res}{\operatorname{res}}
\newcommand{\Frac}{\operatorname{Frac}}
\newcommand{\Newt}{\operatorname{Newt}}
\newcommand{\supp}{\operatorname{supp}}
\newcommand{\eps}{\varepsilon}
\newcommand{\Sph}{\mathbb{S}}
\newcommand{\Qc}{\mathcal{Q}}
\newcommand{\cG}{\mathcal{G}}
\newcommand{\cM}{\mathcal{M}}
\newcommand{\cP}{\mathcal{P}}
\newcommand{\cA}{\mathcal{A}}
\newcommand{\cC}{\mathcal{C}}
\newcommand{\cT}{\mathcal{T}}
\newcommand{\cR}{\mathcal{R}}
\newcommand{\one}{\mathbf{1}}
\newcommand{\ii}{\mathrm{i}}
\newcommand{\Lneu}[1]{\Lambda^{\mathrm{neu}}_{#1}}
\newcommand{\Latt}[1]{\Lambda^{\mathrm{att}}_{#1}}
\DeclareMathOperator{\silu}{silu}
\newcommand{\sW}{\mathsf{W}}
\newcommand{\sT}{\mathsf{T}}

\title[Identifiability of LLaMA-style decoders]{Identifiability of LLaMA-style decoders }
\author{Pranav Venkata Konda\thanks{Columbia University,
\texttt{pvk2108@columbia.edu}}}
\date{December 1, 2026}

\begin{document}
\maketitle

\begin{abstract}
\footnotesize
We prove that a LLaMA-style decoder, with pre-norm RMSNorm, skip
connections, rotary positions, grouped-query attention, a causal mask,
SwiGLU feed-forward layers and a tied or untied unembedding, is
determined by the function it computes on soft tokens, up to an
explicit gauge group, for all parameters outside a proper algebraic
subset. The group consists of one orthogonal change of frame of the
residual stream, a torus and a general linear group for each key-value
group, a scaling for each neuron, and permutations. For Mistral-7B its
orbits have dimension $1.3\cdot10^{7}$, which is $0.18\%$ of the
parameters. For $\eps>0$ and contexts longer than three times the head
dimension, the function also determines each of the $2D$ sublayers at
non-generic parameters and against wider networks, whenever every
block has a head whose attention pattern occurs in no other block. A
tied unembedding fixes the frame of the residual stream up to signed
permutations. The method treats exponentials of attention scores and
gate pre-activations as coordinates on a torus, shows that the
partition function of a head that sees three positions is prime, and
isolates heads and neurons by residues of an expansion at large input
norm. We then test what exact equality leaves open in practice. In six
released checkpoints of up to $7.2\cdot10^{9}$ parameters, the
assumptions of the long-context corollary hold, and random gauge
transformations move the weights by more than their norm while
changing the logits by at most $5\cdot10^{-13}$. On small decoders,
all $580$ students that converge to their teacher lie on its orbit, or
agree with it sublayer by sublayer when they are wider. At the trained
weights of small decoders the differential of the parameter map has
rank equal to the number of parameters minus the dimension of the
group, on soft tokens and on sequences of hard tokens in which every
token occurs.
\end{abstract}

\begin{center}
  \includegraphics[width=\linewidth,keepaspectratio,
    height=\dimexpr\pagegoal-\pagetotal-\baselineskip\relax]{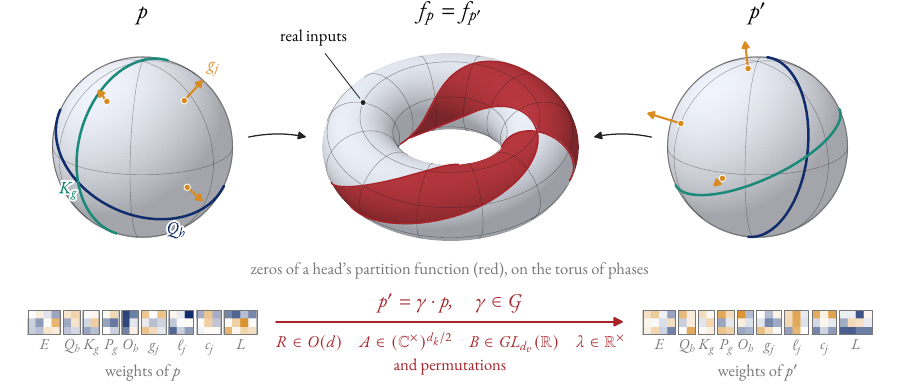}
\end{center}
\newpage
\etocdepthtag.toc{body}
\etocsettagdepth{body}{subsection}
\etocsettagdepth{appendices}{none}
\tableofcontents
\newpage
\section{Introduction}\label{sec:intro}

A neural network is specified by its weights, but a network is used
only through the function it computes. Many different weights compute
the same function, so it is natural to ask the following: which
properties of the weights are properties of the function? For
transformers \citep{vaswani2017attention}, the known transformations
of the weights which leave the function invariant are permutations of
the heads and of the neurons, and changes of basis inside the
query-key and value-output products of a head
\citep{zhang2025rotation,theus2025glmc,tran2025nfn}. Whether this list
is complete for a decoder of the kind that is deployed has not been
shown. Knowing the answer to this enables us to answer many related
questions, such as in the domains of comparing or merging two
checkpoints in weight space (which requires aligning them first by the
symmetries of the architecture
\citep{ainsworth2023git,entezari2022role,imfeld2024fusion}). The claim
that a neuron or a head is a unit of a model (the mechanistic
interpretability framework)
\citep{elhage2021framework,arora2026neurons} is a claim about the
function only if the function determines that neuron or head. Finally,
the dimension of the space of functions computed by an architecture is
the number of parameters minus the dimension of a generic fiber of the
parameter map \citep{henry2025lightning} (and thus enables us to think
of the neuroalgebraic geometry of transformers).

Several cases are known. For feed-forward networks with analytic
activations such as $\tanh$, the function determines the weights up to
permutations and sign flips
\citep{sussmann1992uniqueness,albertini1993function,%
fefferman1994reconstructing},
and for ReLU up to permutations and positive rescalings, under
conditions on the network
\citep{phuong2020functional,rolnick2020reverse}. For attention,
\citet{henry2025lightning} treat attention without normalization at
any depth. Plain stacks of softmax attention layers are treated in
\citet{konda2026identifiability} (and concurrently by
\citet{amarel2026identifiability}), and a single multi-head layer in
\citep{tran2025nfn,kimkim2026queries,henry2026generic,%
nguyen2026symmetries}.
We discuss these related works in \S\ref{sec:related}.
We note that none of
them covers normalization, skip connections, gated feed-forward
layers, rotary positions and grouped heads together, for a network
that is read from its output alone. This is the case of the decoders
in use today, such as in many open-weight LLMs. 

In this paper we consider LLaMA-style decoders
\citep{touvron2023llama}: these are decoders with pre-norm RMSNorm,
skip connections, rotary positions, grouped-query attention with a
causal mask, SwiGLU feed-forward layers, and a tied or untied
unembedding (see \S\ref{sec:model}). We evaluate a decoder on
\emph{soft tokens}, which are arbitrary real combinations of the
embedding vectors, as in prompt tuning \citep{lester2021prompt}, and
we read its output at the last position. Our main result, informally,
is the following:

\begin{theorem*}[Identifiability of LLaMA-style decoders]
Let $p$ be a LLaMA-style decoder whose embedding and unembedding have
full rank, whose heads have full rank
and pairwise different attention patterns, and whose neurons have
gates that are pairwise neither equal nor
opposite. If a decoder $p'$ of the same shape computes the same
function on soft tokens, then $p'$ is obtained
from $p$ by one orthogonal change of frame of the residual stream, an
invertible change of basis of each value
space, one non-zero complex scalar per rotary plane of each key-value
group, a rescaling of each neuron,
permutations, and (for probabilities) a shift of the logits.
\end{theorem*}

We give the exact statement in Theorem~\ref{thm:main}. Its assumptions
\textup{(A1)--(A4)} concern only $p$, and they fail only on a proper
algebraic subset of parameter space (the condition on the gates above
abbreviates \textup{(A4)}, which also contains a condition on
quadratic maps). The transformations in the statement generate a group
$\cG$, which we call the \emph{gauge group} (see \S\ref{sec:gauge}).
For a decoder of depth $D$ and width $d$, with $G$ key-value groups
and $J$ neurons per block and head dimensions $d_k$ and $d_v$, we have
\[\dim\cG=D\big(G(d_k+d_v^2)+J\big)+\tbinom d2,\]
plus $d$ when the outputs are probabilities, and one more positive
scalar when $\eps=0$ (both only when the unembedding is untied).
For Mistral-7B, counting stored parameters (such that the gains of the
normalization layers are gauge as well) and reading probabilities, the
orbit of $\cG$ has dimension $13{,}342{,}720$, which is $0.18\%$ of
the parameters.

The assumptions of this theorem exclude decoders with merged heads,
repeated gates or dead units, and it requires both decoders to have
the same architecture. Our second result requires less than
this: suppose that
$\eps>0$, that the context has length $n\geq 3d_k+1$, and that every
block of $p$ has an \emph{anchor}, which is a head whose attention
pattern occurs in no other block. Then the function determines each of
the $2D$ attention and feed-forward sublayers of $p$ up to one
orthogonal change of frame, and here $p'$ may have any widths (see
Theorem~\ref{thm:sublayers}\textup{(i)} and
Corollary~\ref{cor:generic}). Thus merged heads, repeated gates, dead
units and wider networks are all covered at the level of sublayers. We
do not describe in this paper the parameters behind a sublayer at such
points (see \S\ref{sec:future}).

We now explain why this case is different from that of a plain stack
of attention layers. In a plain stack, depth is graded: around
consensus inputs (those whose tokens all agree) the $i$-th layer first
appears at order
$2\cdot3^{i-1}$, and the layers are removed one at a time
\citep{konda2026identifiability}. With normalization and skip
connections there is no such grading. The inputs at which a decoder is
trivial are those of large norm, as every sublayer reads the stream
only through the normalization and adds to it a bounded
vector. At
such inputs, every head and every neuron of every block appears
together at first order, where the order of the blocks is invisible.
The order only appears at second order, as a sum over ordered pairs of
atoms. Thus two things are required which were not required
previously:
the independence of every head and neuron of the decoder at once, and
a way to read the order of the sublayers from pairs.

For the first, we treat the exponentials of the attention scores and
of the gate pre-activations as independent coordinates on a torus over
the field of rational functions of the inputs. In these coordinates a
head is the logarithmic derivative of its partition function, which is
a prime element as soon as the head sees three positions, such that a
residue along it isolates that head. Neurons give cyclotomic primes in
the same way. For the second, iterated residues of the second-order
term isolate each ordered pair, which places every class of atoms in
its sublayer. We give an overview of the argument in
\S\ref{sec:overview}.

We note what the theorem states about the objects in which a model is
usually described. The gate pre-activation $v\mapsto g_j\tp v$ of each
neuron and its rank-one matrix $c_j\ell_j\tp$ are determined by the
function, up to the frame of the stream. The residual stream has an
inner product which is determined by the function (up to a positive
scalar when $\eps=0$), and no preferred coordinates, which agrees with
the observation that it has no privileged basis
\citep{elhage2023privileged}. The exception is an unembedding that is
tied to the embedding through a final gain with pairwise different
entries: there the frame is determined up to signed permutations, and
the gain is identifiable (Proposition~\ref{prop:tiedgain}). Inside a
value space nothing is preferred, whereas the neurons of a
feed-forward layer are determined one by one, which is relevant to the
discussion of neurons as units of analysis
\citep{arora2026neurons,transcoderneurons2026}. We remark that these
are statements about what the function determines at generic
parameters, and that in particular they are not statements about 
what a trained model uses.

The theorem is a statement of exact equality of functions on soft
tokens, at parameters satisfying \textup{(A1)--(A4)}, and we report
four experiments on what this leaves open in practice (see
\S\ref{sec:checks} and Table~\ref{tab:checks}). First, we audit six
released checkpoints of between $1.3\cdot10^{8}$ and $7.2\cdot10^{9}$
parameters. The assumptions of the long-context corollary
(Corollary~\ref{cor:generic}) hold in each of them, such that each
is determined by its function on soft tokens up to $\cG$ among
decoders of its architecture. The assumptions which exclude a
coincidence between two heads or two neurons hold with margins of
order one, while the rank conditions are poorly conditioned in a
minority of heads. Second, random elements of $\cG$ move the weights
of these checkpoints by more than their norm and change the logits by
at most $5\cdot10^{-13}$ of the largest logit, while three nearby
transformations which are not in $\cG$ change them by at least
$5\cdot10^{-2}$. Third, we fit students to the logits of a random
small decoder: of $5120$ students, $580$ converge, and all $580$ are
on the orbit of the teacher (or, for a wider student, equal to it
sublayer by sublayer). Fourth, at the trained weights of small
character-level decoders, the differential of $p\mapsto f_p$ has rank
$\dim\cP-\dim\cG$ in every measurement on soft tokens, and also on
sequences of hard tokens in which every token occurs. The last of
these is
not covered by our theorems, and only checked here
experimentally.

We now state the limits of these results. They concern soft tokens and
not hard tokens, and exact equality of functions: in
particular, we do not treat stability. 
They do not cover biases, GELU, LayerNorm with
mean subtraction, or absolute positions. Theorem~\ref{thm:main}
requires the same architecture on both sides, and the parameters at
non-generic points are deferred to appear in a future
version (\S\ref{sec:future}). The experiments
on students and on the differential concern small decoders, and they
are the computed absence of a counterexample, rather than a proof.

The paper is organized as follows. We discuss related work in
\S\ref{sec:related}. In \S\ref{sec:model} we define the decoder, soft
tokens and the gauge group, and in \S\ref{sec:results} we state the
results. We give an overview of the proof in \S\ref{sec:overview}, the
experiments in \S\ref{sec:checks}, and the scope, open problems and
further results in \S\ref{sec:discussion}. The proofs are
provided in full detail in the
appendices.

\paragraph{Contributions.}
\begin{enumerate}[label=\arabic*., ref=\arabic*]
\item \textbf{Identifiability of a deployed architecture.} A
LLaMA-style decoder satisfying \textup{(A1)--(A4)} is determined by
its function on soft tokens up to the gauge group $\cG$
(Theorem~\ref{thm:main}). To our knowledge this is the first such
result which includes normalization, skip connections, rotary
positions, grouped heads and gated feed-forward layers together (see
\S\ref{sec:related} for what the nearest results cover).
\item \textbf{The function determines the sublayers, beyond generic
points.} For $\eps>0$ and $n\geq 3d_k+1$, with an anchor in every
block, the $2D$ sublayers are determined up to one orthogonal frame,
with no assumption on the second network, which may be wider
(see Theorem~\ref{thm:sublayers}\textup{(i)} and 
Corollary~\ref{cor:generic}).
\item \textbf{A sublayer is a pair of matrix-valued measures.} An
attention sublayer is its head measure, and a feed-forward sublayer is
the even part of its gate measure together with one quadratic moment
(see Proposition~\ref{prop:sublayers}). Identifiability of the
parameters is then a factorization problem inside one sublayer (see
Theorem~\ref{thm:params}).
\item \textbf{Method of primes on a torus, and an expansion at
infinity.} The partition function of a head that sees three positions
is prime (see Proposition~\ref{prop:primes},
Corollary~\ref{cor:headprime}). At large input norm all heads and
neurons appear at first order, and the order of the sublayers at
second order (Proposition~\ref{prop:expansion}). Residues isolate each
of them (see Theorems~\ref{thm:first} and~\ref{thm:second},
Lemma~\ref{lem:HH}, and Proposition~\ref{prop:mlps}).
\item \textbf{Consequences.} On the generic set the gauge group acts
freely and the fibers of the parameter map are its orbits. On a dense
open subset the differential has rank $\dim\cP-\dim\cG$, which is the
dimension of the space of functions (Corollary~\ref{cor:atomspace}). A
tied unembedding with a final gain has a privileged basis of the
stream and an identifiable gain (see Proposition~\ref{prop:tiedgain}).
\item \textbf{The assumptions and the gauge group on released
checkpoints.} In six released checkpoints of up to $7.2\cdot10^{9}$
parameters the assumptions of the long-context corollary hold, and we
report the margins:
coincidences between atoms are excluded with margins of at least
$0.18$, and the rank conditions hold with ratios down to
$1.3\cdot10^{-8}$ (\S\ref{sec:exp-audit}). Random elements of $\cG$
change the logits of these checkpoints by at most $5\cdot10^{-13}$
(\S\ref{sec:exp-gauge}).
\item \textbf{The conclusion at finite distance, and at trained
weights.} All $580$ students that reproduce a small teacher are on its
orbit, or equal to it sublayer by sublayer when they are wider
(\S\ref{sec:exp-recovery}). At the trained weights of small
character-level decoders the kernel of the differential is the tangent
space of the orbit, on soft tokens and on sequences of hard tokens in
which every token occurs (\S\ref{sec:exp-rank}), which is evidence for
Open problem~\ref{op:rank} and for a statement on hard tokens that we
do not prove.
\end{enumerate}

\section{Related work}\label{sec:related}

We collect the nearest results to our work as an overview in
Table~\ref{tab:positioning}, and note that each covers one part of
the architecture and does not cover the whole decoder from its output.

\begin{table}[htbp]\centering\small
\begin{tabularx}{\linewidth}{%
  @{}>{\raggedright\arraybackslash}p{0.24\linewidth}YY@{}}
\toprule
Work & Setting & What is shown \\
\midrule
\href{https://arxiv.org/abs/2408.17221v2}{Henry, Marchetti, Kohn 2025}
\citep{henry2025lightning} & Attention without normalization
(``lightning''), any depth & Generic fibers and dimension, conjecture
for normalized attention, proved for one layer \\[3pt]
Konda 2026, \href{https://arxiv.org/pdf/2610.09620}{arXiv:2610.09620}
\citep{konda2026identifiability} & Plain single-head stacks,
real-analytic normalizers, no skip connections & Effective parameters
determined, collapse, and depth grading \\[3pt]
\href{https://neurips.cc/virtual/2026/157458}{Amarel et al. 2026}
(concurrent) \citep{amarel2026identifiability} & Deep
softmax self-attention, every depth, at least two tokens & Weights
determined when the final linear map is non-zero and the earlier score
matrices are not skew-symmetric, and a Borel normalizer for which this
fails \\[3pt]
Tran et al. 2025, arXiv:2410.04209 \citep{tran2025nfn} & One
multi-head layer, full-rank heads with different query-key products &
Independence of heads, and same function if and only if related by a
permutation and one $GL\times GL$ per head \\[3pt]
\href{https://icml.cc/virtual/2026/68133}{Henry 2026} (ICML workshop)
\citep{henry2026generic} & Multi-head attention & No hidden symmetries
at generic parameters, and functional dimension \\[3pt]
\href{https://arxiv.org/pdf/2609.34549}{Nguyen and Mont\'ufar 2026}
\citep{nguyen2026symmetries} & One softmax grouped-query layer, no
positions, no normalization, no skip connections & Near a full-rank
parameter with different query-key products, equivalent parameters
differ by one $GL\times GL$ per group, and conservation laws \\[3pt]
\href{https://icml.cc/virtual/2026/poster/62983}{Tran et al. 2026},
arXiv:2606.17830 \citep{tran2026functional} & One multi-head layer
with sinusoidal or rotary positions & With rotary positions the
query-key factor drops to $(\C^\times)^{d_k/2}$, with sinusoidal ones
the group is unchanged \\[3pt]
\href{https://arxiv.org/pdf/2609.33901}{Sarangi et al. 2026}
\citep{sarangi2026probes} & Stacks of softmax multi-head layers, no
MLPs, no normalization & Finitely many generic probes determine the
function from the output and, for almost every parameter, the function
of each layer from the hidden layers \\[3pt]
This paper & Pre-norm RMSNorm, skip connections, rotary positions,
grouped heads, causal mask, SwiGLU, any depth & Parameters up to $\cG$
at generic points from the output alone, sublayers at non-generic
points for $\eps>0$ and long contexts \\[3pt]
\bottomrule
\end{tabularx}
\caption{A summary of the nearest prior work and what is already
covered. The last entry depicts the results of this paper,
Theorem~\ref{thm:main} and
Theorem~\ref{thm:sublayers}\textup{(i)}.}\label{tab:positioning}
\end{table}

\paragraph{Identifiability of feed-forward networks.}
The question of which weights compute the same function was first
answered for feed-forward networks. For $\tanh$ and similar smooth
activations, the function of a network determines its weights up to
permutations of the neurons and sign flips, under non-degeneracy
conditions on the weights
\citep{sussmann1992uniqueness,albertini1993function,%
kurkova1994functionally,fefferman1994reconstructing,%
vlacic2021affine}.
For ReLU, the sign flips are replaced by positive rescalings, and the
statement requires conditions on the architecture and on the
parameters
\citep{phuong2020functional,rolnick2020reverse,%
stock2023embedding,bonapellissier2023parameter}, outside of which
further symmetries appear \citep{grigsby2023hidden}. In general, the
symmetries of a layer that an activation allows form its intertwiner
group \citep{godfrey2022symmetries}. The feed-forward part of our
argument is the gated analog of these results. We note that
$\silu(z)-\silu(-z)=z$, such that changing the sign of a gate $g_j$
changes its neuron by the quadratic map $v\mapsto(g_j\tp v)\,T_jv$.
Thus the sign class $\{\pm g_j\}$ of a gate plays the role that sign
flips play for odd activations, and the sign is fixed by the quadratic
moment (Definition~\ref{def:measures}). The only symmetries of a
feed-forward sublayer which remain are then the rescalings
\textup{(g2)} and the permutations \textup{(g3)}.

\paragraph{Neuroalgebraic geometry and attention.}
Our approach belongs to the program of \citet{marchetti2025position},
which studies the functions computed by an architecture (its
neuromanifold) and the fibers of the parameter map by algebraic
methods, as was done for polynomial and linear networks
\citep{kileel2019expressive,trager2020pure}. For attention without
normalization, \citet{henry2025lightning} determine the generic fibers
and the dimension at any depth. They also conjecture the corresponding
statement for normalized attention, and prove it for one layer.
\citet{konda2026identifiability} treats plain stacks of single-head
layers with real-analytic normalizers and no skip connections.
Concurrently and independently, \citet{amarel2026identifiability}
announced a proof of identifiability for deep softmax self-attention,
machine-verified in Lean~4 \citep{demoura2021lean}, together with a
normalizer for which it fails. Thus the case of a plain stack is prior
and concurrent work. The method here is different, as depth is no
longer graded. In a plain stack the layers appear at different orders
around consensus inputs and are removed one at a time, whereas in a
decoder every head and every neuron of every block appears together at
first order at infinity, and the order of the sublayers only at second
order (see \S\ref{sec:overview-expansion}).

We also note that \citet{shahverdi2026equivariant} show that an
equivariant network which is identifiable is equivariant layer by
layer. Here, identifiable means that any two parameters with the same
function are related, one layer at a time, by symmetries of the latent
spaces, and the authors state the case of deep non-linear attention as
open. Theorem~\ref{thm:sublayers} is a statement of this form for the
decoder, with the same rotation of the stream at every sublayer.
We have not checked the remaining assumptions of their theorem for the
decoder.

\paragraph{Symmetries of transformers.}
A transformation of the parameters which leaves the function invariant
bounds identifiability from one side. Several prior works exhibit such
symmetries for transformers beyond permutations: rotations of the
matrices of an attention layer \citep{zhang2025rotation}, and
orthogonal and general invertible maps, which are used to align
independently trained models \citep{theus2025glmc}. For one multi-head
attention layer, the list is known to be complete at generic
parameters. Two layers with full-rank heads and pairwise different
query-key products compute the same function if and only if they
differ by a permutation of the heads and a change of basis in each
query-key and each value-output pair \citep{tran2025nfn} (see also
\citet{henry2026generic}, and \citet{nguyen2026symmetries} for one
grouped-query layer, locally). With rotary positions,
\citet{tran2026functional} show for one layer that the group acting on
a query-key pair drops from $GL_{d_k}(\R)$ to the matrices which act
on each rotary plane as multiplication by a non-zero complex number.
Under the condition \textup{(F)} this is our $\cC^\times$ (see
\S\ref{sec:gauge}), of dimension $d_k$ rather than $d_k^2$, which also
agrees with the count of \citet{morrow2026identification}.
Theorem~\ref{thm:main} states that nothing else survives in the whole
decoder: besides \textup{(g1)} in each key-value group, the only
symmetries are the rescalings of the neurons, the permutations, and
one orthogonal change of frame of the stream (along with \textup{(g5)}
and \textup{(g6)} when $L$ is untied).

Continuous symmetries also give conservation laws for gradient flow
\citep{kunin2021neural,zhao2023symmetries}, and these have been
determined for single attention layers and for gated feed-forward
blocks
\citep{marcotte2025conservation,tran2026conservation,%
nguyen2026symmetries}.
Symmetries also act on quantities that are defined on the weights and
not on the function: the sharpness of a minimum is not invariant under
the rescalings of a ReLU network \citep{dinh2017sharp}, and no
standard optimizer is equivariant to the reparameterizations of a
transformer \citep{kim2026trajectory}. We do not study training in
this paper.

\paragraph{Recovering attention from queries, and weight-space
learning.}
A related line of work recovers attention from its values at chosen
inputs. \citet{bhattamishra2026queries} recover a single head from
$O(d^2)$ queries, and \citet{kimkim2026queries} recover one layer of
multi-head softmax attention, in a canonical form and up to
permutation of the heads, from $O(Hd^2)$ queries. For stacks of
softmax multi-head layers without MLPs or normalization,
\citet{sarangi2026probes} show that finitely many generic probes
determine the function of the network from its outputs, and (for
almost every parameter) the function of each layer from the responses
of the hidden layers. Our theorem is complementary to these results:
it does not bound the number of inputs, but it starts from the
function of the full decoder, read at its output alone, and returns
the parameters of every block. We remark that architectures which take
weights as input are built to be equivariant to the symmetries of
those weights \citep{navon2023dws,zhou2023nfn,tran2025nfn}, such that
they require the symmetry group as an input. For a LLaMA-style decoder
at generic parameters, this group is $\cG$.

Finally, \citet{carlini2024stealing} recover the final projection of
production models up to its symmetries from the outputs of an API, and
\citet{finlayson2024logits} recover the hidden dimension in the same
way. We take this as evidence that reading only the output is a
realistic setting. We note however that their queries are sequences of
hard tokens, while our theorem requires soft tokens (see
\S\ref{sec:scope}).

\paragraph{Interpretability.}
Mechanistic accounts of transformers take as their units the heads and
their compositions \citep{elhage2021framework}, the neurons
\citep{arora2026neurons,transcoderneurons2026}, or the features of a
learned dictionary
\citep{bricken2023monosemanticity,dunefsky2024transcoders}, and
observe that the residual stream has no privileged basis
\citep{elhage2023privileged}. Our results state which of these objects
are determined by the function at parameters satisfying
\textup{(A1)--(A4)}, namely every head and every neuron up to
\textup{(g1)--(g3)}, and the stream up to one orthogonal change of
frame, or (for $\eps>0$) up to a signed permutation when the
embeddings are tied through a final gain with pairwise different
entries (see Proposition~\ref{prop:tiedgain}).\footnote{We note that
\citet{brunner2020identifiability} use the word identifiability for
the attention weights of a fixed model given its outputs, which is a
different question.}

\section{Setup}\label{sec:model}

\subsection{The decoder}\label{sec:decoder}

We fix the following: a width $d$, a vocabulary size $v$, a
depth $D$, a context length $n$, a number of heads per block
$H$, split into $G$ \emph{key-value groups} (each containing
$\frac{H}{G}$ heads, as in grouped-query attention
\citep{ainslie2023gqa}), head dimensions $d_k$ and $d_v$ (where
the former is even), a number of neurons per block $J$,
frequencies $\omega_1, \ldots, \omega_{d_k/2}$, and
an $\eps \geq 0$. We denote positions by $1, \ldots,
n$. 

We define the normalization $N_\eps(x)$ where $x \in
\R^d$ (this is RMSNorm \citep{zhang2019rmsnorm} without
its gain) as 
\[ N_\eps(x) = \frac{x}{\sqrt{\frac{|x|^2}{d} +
  \eps}}. \] Note that for $\eps = 0$ it takes
  values in the sphere $\Sph = \{ u \in \R^d
  \mid |u|^2 = d\}$. We additionally write $P_u = I -
  uu\tp /d$ for the projection matrix onto $T_u\Sph$
  the tangent space of $\Sph$ at $u$. 

Let us consider a head $h$, which lies in group $g = g(h)$.
It has parameters $Q_h \in \R^{d\times d_k}$ and $O_h
\in \R^{d\times d_v}$, and has shared parameters
(with the rest of the heads in $g$) of $K_g \in \R^{d
\times d_k}$, and $P_g \in \R^{d_v \times d}$. 

Now, let $\cR_\delta$ be the block-diagonal rotation
of $\R^{d_k}$ that rotates the $i$-th coordinate
plane by an angle of $\delta\omega_i$. 

We define the \emph{score system} and \emph{value map} of a
head $h$ as (for $\delta \leq 0$)
\[ M_h^{(\delta)} = Q_h\cR_{\delta} K_g\tp\text{,
and } V_h = O_hP_g, \] respectively. Consider a sequence of
vectors $U = (u_1, \ldots, u_n)$. At position $a$, the head $h$
returns 
\[ \mathrm{head}_h(U)_a = V_h \frac{\sum_{c \leq a}
e_h(a, c)u_c}{\sum_{c \leq a} e_h(a, c)}, \] where $e_h(a,
c) = \exp(u_a\tp M_h^{(c-a)}u_c)$. In the definitions of
\S\ref{sec:partition}, this is the head of the score system 
$C=\{c\le a\}$, $M_c=M_h^{(c-a)}$ on normalized tokens. Note that 
the sum over $c \leq a$ is the causal mask, and the
dependence of the score on $c-a$ is the rotary position
encoding \citep{su2021roformer}, as the query at position
$a$, and the key at position $c$ are rotated by $\cR_a$ and
$\cR_c$ before we take their inner product. 

Now we consider a neuron $j$, with a gate $g_j \in \R^d$,
with input direction $\ell_j \in \R^d$ and output direction
$c_j \in \R^d$. At a position $a$, the neuron returns 
\begin{equation}\label{eq:neuron}
\mathrm{neuron}_j(U)_a=\silu(g_j\tp u_a)\,T_ju_a,\qquad
\silu(z)=\frac{z}{1+e^{-z}}, 
\end{equation}
where $T_j = c_j\ell_j\tp$. This is one hidden unit of a
SwiGLU feed-forward layer \citep{shazeer2020glu}, where
$\silu$ is the sigmoid-weighted linear unit
\citep{elfwing2018silu}.

\begin{figure}[htpb]
\includegraphics{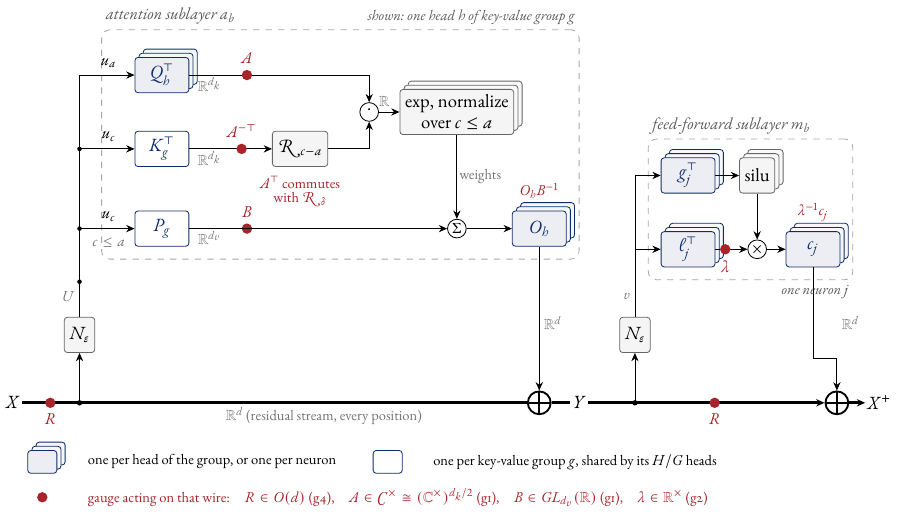}
\caption{One block of a LLaMA-style decoder (\S\ref{sec:decoder}),
acting on the residual stream $X\mapsto Y\mapsto X^+$. The attention
sublayer $a_b$ is drawn for one head $h$ of a key-value group $g$, and
the feed-forward sublayer $m_b$ for one neuron $j$. Both read the
stream through the normalization $N_\eps$. Stacked boxes are
parameters of a single head or of a single neuron, and single boxes
are shared by the $H/G$ heads of a key-value group. The red dots mark
the wires on which the gauge group acts (see \S\ref{sec:gauge}): $R\in
O(d)$ on the stream, $A\in\cC^\times$ and $B\in GL_{d_v}(\R)$ inside a
key-value group, and $\lambda\in\R^\times$ inside a
neuron.}\label{fig:block}
\end{figure}

We now consider blocks (see Figure~\ref{fig:block}). A
block maps a sequence $X$ of
stream vectors to $X^+$, where we have (applying $N_\eps$ to
each position)
\[Y=X+\sum_h\mathrm{head}_h\big(N_\eps(X)\big),\qquad
X^+=Y+\sum_j\mathrm{neuron}_j\big(N_\eps(Y)\big).\]
We define the parameters of a decoder as the tuple $p = (E,
\theta, L)$, where $E\in\R^{d\times v}$,
$\theta=(\theta_1,\dots,\theta_D)$ and $L\in\R^{v\times d}$. 

Consider an input $Z \in \R^{v\times n}$. The decoder sets
$X^{(0)}=EZ$, then applies the $D$ blocks, and at position
$a$ returns
\[f_p(Z)_a=L\,N_\eps\big(x^{(D)}_a\big)\in\R^v\quad\text{(logits)},
  \qquad\text{or
its class in }\R^v/\R\one\quad
\text{(probabilities)}.\]

We say a decoder is \emph{tied} if $L = E\tp$. We
additionally define each head and each neuron as
\emph{atoms}. 

We define the \emph{attention sublayer} and the \emph{feed-forward
sublayer} of a block $b$ as 
\[a_b(U)=\sum_{h\in b}\mathrm{head}_h(U),\qquad m_b(v)=\sum_{j\in
b}\silu(g_j\tp v)\,T_jv\] respectively. The feed-forward
sublayer is applied at each position. The block then maps
$X$ to $Y=X+a_b(N_\eps(X))$, and then to
$Y+m_b(N_\eps(Y))$. We enumerate the sublayers (of which
there are $2D$ in total) as $1, \ldots, 2D$. We consider
$a_b$ and $m_b$ as functions on sequences of vectors, since
they are valid for all such sequences of vectors in $\R^d$. 

\subsection{Soft tokens and same functions}\label{sec:soft}

We say that a column of $Z$ that is a standard basis vector is a
\emph{hard token} (or simply a token), and a general $Z$ is a
sequence of \emph{soft tokens}. Two
decoders compute the same function if they agree at the last
position for all $Z \in \R^{v\times n}$ at which both
decoders are defined. This implies, under the assumptions of
Theorem~\ref{thm:main} that they agree at every position of
every sequence. 

From here on we assume that the $d_k$ values $e^{\pm \ii
\omega_i}$ are pairwise distinct, which is a condition on
the architecture. Note that all of the LLaMA frequencies 
$\omega_i=\vartheta^{-2(i-1)/d_k}\in(0,1]$, with base
$\vartheta>1$ ($10^4$ in LLaMA and LLaMA-2, and
$5\cdot10^{5}$ in LLaMA-3), satisfy this
assumption (which we refer to as \textup{(F)}). All decoders
we compare have the same values of $d, v, D, d_k$,
frequencies, $\eps$, and $n$. A second decoder of \emph{any
widths} may have any numbers of heads, key-value groups, and
neurons in each block, and any value of $d_v$. These values do not
have to be the same in all blocks. 

\subsection{Effective parameters}\label{sec:effective}

Note that the parameters of the decoder in
\S\ref{sec:decoder} are not exactly the parameters that a
LLaMA checkpoint stores: in addition, the checkpoint has a
gain vector in each RMSNorm, and a factor of $d_k^{-1/2}$ in
the scores. A gain $\Gamma=\mathrm{diag}(\gamma)$ after
normalization is absorbed by the linear maps that read it,
as follows: for the first norm of a block, this is
$Q,K\mapsto\Gamma Q,\Gamma K$ and $P\mapsto P\Gamma$. For
the second norm it is $g_j,\ell_j\mapsto\Gamma
g_j,\Gamma\ell_j$, and for the final norm it is $L\mapsto
L\Gamma$. 

For this reason we define the parameters of
\S\ref{sec:decoder} as the \emph{effective parameters}. When
$L$ is untied, the fiber of the passage from stored
to effective parameters has dimension $(2D+1)d$. Under these
conventions, the model in \S\ref{sec:decoder} is the 
function computed by the
\texttt{LlamaForCausalLM} class of the \texttt{transformers} 
library. We refer to Appendix~\ref{sec:numerics} for
checks on random small models that the model of
\S\ref{sec:decoder} and \texttt{LlamaForCausalLM} agree to
$10^{-13}$, once the library's
normalization (hard-coded in single precision) is evaluated
in double precision. 

\subsection{The gauge group}\label{sec:gauge}

Let $\cC^\times\subset GL_{d_k}(\R)$ be the group of invertible
matrices commuting with every $\cR_\delta$. We define the gauge
group $\cG$ as the group generated by the following
transformations (which we summarize in Table~\ref{tab:gauge}): 
\begin{enumerate}[label=(g\arabic*)]
\item For each block and key-value group, $A\in\cC^\times$ and $B\in
GL_{d_v}(\R)$:
$Q_h\mapsto Q_hA\tp$ (for heads of a group), $K_g\mapsto
K_gA^{-1}$, $P_g\mapsto BP_g$, $O_h\mapsto O_hB^{-1}$.
\item For each neuron, $\lambda\in\R^\times$:
$\ell_j\mapsto\lambda\ell_j$, $c_j\mapsto\lambda^{-1}c_j$.
\item All permutations of the neurons in a block,
  permutations of a block's key-value groups, and of the
  heads inside a group. 
\item There is a group action of $O(d)$ on the residual
  stream. For $R \in O(d)$ acting on the stream, $E\mapsto
  RE$, $Q,K,O\mapsto RQ,RK,RO$, and $P\mapsto PR\tp$.
  Additionally, $g_j,\ell_j,c_j\mapsto Rg_j,R\ell_j,Rc_j$, 
  and $L\mapsto LR\tp$. 
\item When outputs are probabilities and $L$ is untied, $L\mapsto
L+\one c\tp$, $c\in\R^d$.
\item When $L$ is untied and $\eps = 0$, we have
  additionally $\alpha>0$ acting by
$E,O,c_j\mapsto\alpha E,\alpha O,\alpha c_j$.
\end{enumerate}

Note that all of these transformations are function
preserving in the sense of leaving $f_p$ invariant: to see
this, note for (g1) that 
\[Q_hA\tp\cR_\delta A^{-\top}K_g\tp=Q_h\cR_\delta K_g\tp,\]
which follows as $A\tp$ commutes with $\cR_\delta$. For
(g4), note that $N_\eps(Rx)=RN_\eps(x)$, and for (g6) we
have  $N_0(\alpha x)=N_0(x)$. Transformations (g1)--(g3)
leave atom functions invariant. 

\input{tab-2.tex}

Under the condition \textup{(F)}, $\cC^\times$ consists of
the matrices that act on each coordinate plane as
multiplication by a non-zero complex number: thus
$\cC^\times\cong(\C^\times)^{d_k/2}$, and in particular
$\dim_{\R}(\cC^\times) = d_k$. 

\section{Main results}\label{sec:results}

We now, after stating our assumptions, give the main
identifiability theorem with its implications. We provide the
proof in two parts, each with their own theorem statement.
We also state the weaker assumptions under which Part I
holds for long contexts. 

\subsection{Assumptions}\label{sec:hyp}

All assumptions concern only the first parameter $p$:
\begin{enumerate}[label=\textup{(A\arabic*)}]
  \item We assume $\rk E = \rk L = d$. If outputs are also
    probabilities, then we also assume $\one \notin L(\R^d)$. 
  \item We assume every $Q_h$ and $K_g$ has rank $d_k$,
    and every $O_h$ and $P_g$ has rank $d_v$. If $H/G\geq
    2$, then we assume the columns spaces of the $K_g$ of
    one block are pairwise different. 
  \item We assume different heads of the decoder, regardless
    of them being in the same block or not, have different
    pairs 
    $\big(M_h^{(-1)},M_h^{(-2)}\big)$.
  \item We assume all $g_j$, $\ell_j$, $c_j$ are non-zero,
    and that different neurons of the decoder have gates
    with $g_j \neq \pm g_{j'}$.
    We also assume that for every non-empty set $F$ of
    neurons of the decoder, that the quadratic map 
    $v\mapsto\sum_{j\in F}(g_j\tp v)(\ell_j\tp v)\,c_j$ is
    not of the form $v\mapsto(w\tp v)\,v$.
\end{enumerate}

We remark that the parameters violating \textup{(A1)--(A4)}
form a proper algebraic subset of parameter space. Indeed
each assumption is equivalent to the non-vanishing of
finitely many polynomials, and each holds somewhere in
parameter space. 

We now explain the motivation behind each assumption.
\textup{(A1)} fixes the frame of the stream, which is the
only condition we put on $E$ and $L$. \textup{(A2)} and
\textup{(A3)} state that every head class
(Definition~\ref{def:measures}) is a single head of full
rank, such that the head measure has one realization up to
\textup{(g1)} and \textup{(g3)}: in particular every head
has $V_h \neq 0$ and a score function of its own which is
then an anchor (Definition~\ref{def:anchor}) of its block.
\textup{(A4)} states that every gate class is a single
neuron, and also that no change of signs of gates preserves
the quadratic moment. 

\subsection{Identifiability}\label{sec:statements}

\begin{theorem}[Identifiability of LLaMA-style decoders on
  soft tokens]\label{thm:main}
  Let $d \geq 3$, $n \geq 3$, and $\eps \geq 0$. Let $p=(E,
  \theta, L)$ satisfy the assumptions \textup{(A1)--(A4)},
  and let $p' = (E', \theta', L')$ be any parameter tuple of
  the same architecture such that 
  \[f_{p'}(Z)_n=f_p(Z)_n\qquad\text{for all }Z\in\R^{v\times
  n} \] where both the LHS and RHS are defined. 
  Then $p' = \gamma\cdot p$ for some $\gamma \in \cG$. If
  both decoders are tied, then $\gamma$ is a product
  of transformations of the classes \textup{(g1)--(g4)}. 
\end{theorem}
The proof follows from
Theorem~\ref{thm:sublayers} \textup{(ii)} and
Theorem~\ref{thm:params}, and we give it in
Appendix~\ref{sec:generic}. 

For $\eps > 0$, both $f_{p'}(Z)_n$ and $f_p(Z)_n$ are defined
everywhere. By the theorem above, agreement at the last
position of sequences of length $n$ implies that we have
agreement at every position of every sequence. Thus nothing
is gained by reading all of the positions. 

We now discuss the image of the parameter map. Let $\cP$ be
the space of parameters, and let $\cP^\circ$ be the
Zariski-open subset where \textup{(A1)--(A4)} hold. We
define $\operatorname{at}(p)$ as consisting of $E, L$, and
for each block the unordered collection of its neuron atoms
$(g_j, T_j)$, together with the unordered collection of its
key-value groups modulo \textup{(g1)} and \textup{(g3)}.
Note that by $\textup{(g4)}$, 
$O(d)$ acts on $\operatorname{at}(p)$. 

\begin{corollary}[The image of the parameter
  map]\label{cor:atomspace}
Let $\eps > 0$, and we read logits. Then: 
\begin{enumerate}[label=\textup{(\alph*)}]
  \item For $p\in\cP^\circ$ and any $p'\in\cP$, $f_{p'}=f_p$ on soft
tokens if and only if
$\mathrm{at}(p')=R\cdot\mathrm{at}(p)$ for some $R\in O(d)$.
  \item The group $\cG$ acts freely on $\cP^\circ$,
    with orbits the fibers of
$p\mapsto f_p$ in $\cP^\circ$.

\item On a dense open subset of $\cP^\circ$, the kernel of the
differential of $p\mapsto f_p$ is the tangent space
of the orbit, and on finitely many soft sequences the differential has
rank
\[\dim\cP-\dim\cG=\underbrace{2vd}_{E,\,L}+D\big(G\,a_{\mathrm{grp}}
  +J\,(3d-1)\big)-\tbinom
d2,\qquad
a_{\mathrm{grp}}=\big(1+\tfrac HG\big)(dd_k+dd_v)-d_k-d_v^2 .\]
\end{enumerate}
\end{corollary}
We give the proof in Appendix~\ref{sec:generic}. Note that
the number in (c) above is the dimension
of the space of atom configurations modulo $O(d)$: a neuron
atom is a pair of a vector and a rank-one matrix, 
and a key-value group has 
$(1+H/G)(dd_k+dd_v)$ parameters modulo a
group of dimension $d_k+d_v^2$. In this sense, it is the
dimension of the image of $\cP^\circ$. 

In particular, near the image of a generic parameter, the
space of functions computed by the architecture (its
neuromanifold, in the terminology of
\citet{marchetti2025position}) is a quotient by $O(d)$ of a
product of explicit varieties, specifically a determinantal
variety for each value map, the variety of rotary score
systems for each query-key pair, and a vector times a
rank-one matrix for each neuron. 

We remark that whether the kernel of the differential is the tangent
space of the orbit at every point of $\cP^\circ$ is Open
problem~\ref{op:rank}.

We now consider tied checkpoints. In this case, the
unembedding is the embedding table followed by the final
gain, which in effective parameters means $L=E\tp\Gamma$
where $\Gamma$ is diagonal. Then the gain cannot be
absorbed, which breaks the rotation symmetry:
\begin{proposition}[Tied decoders with a final
gain]\label{prop:tiedgain}
Let $\eps>0$, $p=(E,\theta,E\tp\Gamma)$ and
$p'=(E',\theta',E'^{\top}\Gamma')$ with $\Gamma,\Gamma'$ diagonal and
invertible, and let $p$ satisfy \textup{(A1)--(A4)}. If the
two decoders compute the same function on soft tokens, then
$p'=\gamma\cdot p$ with $\gamma\in\cG$, and the rotation $R$
in $\gamma$ satisfies $\Gamma'=R\,\Gamma R\tp$. If the
diagonal entries of \/ $\Gamma$ are
pairwise different, then $R$ is a signed
permutation matrix.
\end{proposition}
We provide the proof in Appendix~\ref{sec:generic}. The
content of the proposition is that a tied RMSNorm decoder
has a privileged basis of the residual stream that is
canonical up to order and signs, and that its final gain is
identifiable. In stored parameters, the fiber has dimension
\[D\big(G(d_k+d_v^2)+J\big)+2Dd. \] Notably the terms
$\binom{d}{2}$ and $d$ of the untied case are not present.
We confirmed this experimentally on small models through the
Hugging Face implementation (details are in
Appendix~\ref{sec:numerics}). 

\subsection{The two parts of the proof}\label{sec:halves}

We first define score functions and measures. Consider a
head with parameters $(Q, K)$, and let $q_i\in\C^d$ be the 
$(2i-1)$-st column of $Q$ plus $\ii$ times the
$2i$-th column of $Q$. Let $k_i$ be defined likewise for
$K$. Note that on the $i$-th plane, the rotation 
$\cR_\delta$ is
$\cos(\delta\omega_i)I+\sin(\delta\omega_i)J$,
where $J$ is the rotation by a quarter turn. Thus we have 

\begin{equation}\label{eq:score}
M^{(\delta)}=Q\,\cR_\delta
K\tp=\sum_{i=1}^{d_k/2}\operatorname{Re}\big(e^{-\ii\delta\omega_i}\,
  \Xi_i\big)
=\tfrac12\sum_{i=1}^{d_k/2}\Big(e^{-\ii\delta\omega_i}\,\Xi_i
  +e^{\ii\delta\omega_i}\,\overline{\Xi_i}\Big),
\qquad\Xi_i=q_i\,k_i^{*},
\end{equation}
where each $\Xi_i$ is a complex $d\times d$ matrix of rank
at most one. Note additionally that the above defines 
$M^{(\delta)}$ for all $\delta\in\Z$.

\begin{definition}[Score functions]\label{def:scorefn}
  The \emph{score function} of a head is the sequence
  $s=(M^{(\delta)})_{\delta\in\Z}$, or equivalently the tuple
  $(\Xi_i)_i$. We write $M_s^{(\delta)}$ for its values. We say a head
  is \emph{uniform} if $s=0$, and we say a head is \emph{attentive}
  otherwise. The group $O(d)$ acts on score functions by $(R\cdot
  s)^{(\delta)}=RM_s^{(\delta)}R\tp$.
\end{definition}

The scores of a head are $u_a\tp M^{(c-a)}u_c$, so the
output of a head at any position of any sequence only
depends on $(Q, K)$ through $s$. In particular, a uniform
head returns $V$ times the mean of the tokens it sees. 
The transformation \textup{(g1)} acts by $q_i\mapsto z_iq_i$,
$k_i\mapsto\bar z_i^{-1}k_i$ with $z_i\in\C^\times$, and it
leaves $s$ invariant. 

\begin{definition}[Measures]\label{def:measures}
  For an attention sublayer with heads $h$ and a
  feed-forward sublayer with neurons $j$, we put 
  \[\sW_s=\sum_{h:\,s_h=s}V_h,\qquad\sT_\gamma=\sum_{j:\,g_j=\gamma}T_j
  \quad(\gamma\ne0),\qquad
\sT^+_\gamma=\sT_\gamma+\sT_{-\gamma},\qquad q(v)=\sum_j(g_j\tp
v)(\ell_j\tp v)\,c_j .\]

We say that $\sW$ is the \emph{head measure}, $\sT$ is the
\emph{gate measure}, and $\sT^+$ its \emph{even part} and
$q$ its \emph{quadratic moment}. We say a \emph{head class}
is the set of heads of a sublayer with a given score
function, and a \emph{gate class} is the set of its neurons
with gate $\gamma$ or $-\gamma$. For a decoder, we write 
$\sW^{(b)}$, $\sT^{(b)}$, $q^{(b)}$ for the sublayers of block $b$.
\end{definition}

Thus we note $\sW$ is indeed a measure (with finitely many
atoms) on the space of score functions, with values in 
$\R^{d\times d}$, and $\sT$ is such a
measure on $\R^d\setminus\{0\}$. We note that in this
formalism the quadratic moment is
\[q(v)=\int(\gamma\tp v)\,d\sT(\gamma)\,v.\] We note that a
neuron with gate zero is the zero function. 

The attention sublayer is a function of its head measure,
specifically $a(U)_a=\sum_s\sW_s\,N_{s,a}/Z_{s,a}$ in the notation of
Appendix~\ref{sec:first}. We will show in
Proposition~\ref{prop:sublayers} that the feed-forward
sublayer is a function of $(\sT^+,q)$, and that in turn
these data are determined by the sublayers. 

\begin{definition}[Anchors]\label{def:anchor}
  We define an \emph{anchor} of a block $b$ of a decoder as
  an attentive score function $s$ with $\sW^{(b)}_s\neq 0$ and
$\sW^{(b')}_s=0$ for all $b'\neq b$.
\end{definition}

As an example, consider the case where the heads of block
$b$ with score function $s \neq 0$ have value maps that do
not sum to zero, and that no head of another block has the
same score function $s$. Then $s$ is indeed an anchor. Note
that this definition does not involve neurons, and that
anchors survive the degenerations inside of a block, as a
class of merged heads is still an anchor as long as its
values do not cancel (see Figure~\ref{fig:measures}). 

\begin{restatable}[Part I: the function determines its
  sublayers]{theorem}{thmsublayers}\label{thm:sublayers} Let $d\geq
  3$, $n\geq 3$, $\eps\geq 0$, and let $p=(E,\theta,L)$ satisfy
  \textup{(A1)}, and suppose $p'=(E',\theta',L')$ is a decoder such
  that
\[f_{p'}(Z)_n=f_p(Z)_n\qquad\text{for all }Z\in\R^{v\times
n} \] such that both the LHS and RHS are defined.
Additionally, assume one of the following holds: 
\begin{enumerate}[label=\textup{(\roman*)}]
\item \emph{Long contexts:} we have that $\eps>0$, $n\ge3d_k+1$, 
  every block of $p$
has an anchor, and $p'$ is of any widths.
\item \emph{Generic decoders:} we have that $p$ satisfies
\textup{(A2)--(A4)}, and $p'$ has the architecture of $p$.
\end{enumerate}

Then there are $R \in O(d)$, $\alpha > 0$ with $E' = \alpha
RE$, $L' = LR\tp$ \textup{(}for probabilities,
$L'=LR\tp+\one c\tp$ with $c\in\R^d$\textup{)}, such that
for every block $b$, 
\begin{equation}\label{eq:conj}
a'_b(RU)=\alpha\,R\,a_b(U),\qquad m'_b(Rv)=\alpha\,R\,m_b(v)
\end{equation} for all sequences $U$ of at most $n$ vectors
of \/ $\R^d$ and all $v\in\R^d$. Here, $\alpha=1$ if $\eps >
0$, and $\alpha =1$, $c=0$ if both decoders are tied.
Conversely, a decoder $p'$ with these properties computes
the same function as $p$ at every position. 
\end{restatable}

We give the proof of Part I in Appendix~\ref{sec:proof}.
Note that the converse is clear, as by \eqref{eq:conj} and
the identities $N_\eps(Rx)=RN_\eps(x)$, respectively
$N_0(\alpha Rx)=RN_0(x)$, the stream of $p'$ is $\alpha R$
times the stream of $p$ after every sublayer. Then by 
Proposition~\ref{prop:sublayers}, for $n\ge2d_k+1$ the
conclusion \eqref{eq:conj} is equivalent to
\begin{equation}\label{eq:conjmeasures}
\sW'^{(b)}_{R\cdot s}=\alpha R\,\sW^{(b)}_sR\tp,\qquad
\sT'^{(b)+}_{R\gamma}=\alpha R\,\sT^{(b)+}_\gamma R\tp,\qquad
q'^{(b)}(Rv)=\alpha R\,q^{(b)}(v),
\end{equation}
for all score functions $s$ and all $\gamma$.

\begin{restatable}[Part II (generic case): a sublayer
  determines its parameters]{theorem}{thmparams}\label{thm:params}
  Let $d \geq 2$ and $n \geq 3$. Then we have 
  \begin{enumerate}[label=\textup{(\alph*)}]
\item Let an attention sublayer $a$ satisfy \textup{(A2)}, and let its
heads have pairwise different pairs
$(M_h^{(-1)},M_h^{(-2)})$. If an attention sublayer $a'$ with the same
numbers of heads and groups and the same
$d_v$ satisfies $a'(U)_n=a(U)_n$ for all $U\in\Sph^n$, then its
parameters are obtained from those of $a$ by
\textup{(g1)} and \textup{(g3)}.
\item Let a feed-forward sublayer $m$ have non-zero $g_j,\ell_j,c_j$
and gates with $g_j\ne\pm g_{j'}$ for
$j\ne j'$, and suppose that for every non-empty set $F$ of
its neurons,
the map
$v\mapsto\sum_{j\in F}(g_j\tp v)(\ell_j\tp v)c_j$ is non-zero. If a
feed-forward sublayer $m'$ with the same
number of neurons satisfies $m'=m$ on\/ $\Sph$, then its parameters
are obtained from those of $m$ by
\textup{(g2)} and \textup{(g3)}.
\end{enumerate}
\end{restatable}
We provide the proof in Appendix~\ref{sec:generic}. Without
the assumptions of the theorem, we note that a sublayer
still determines its measures (we show this in
Proposition~\ref{prop:sublayers}). The parameters with given
measures are then the solutions of a factorization problem
inside the sublayer, which is ongoing work to arrive in a
subsequent version. 

\subsection{Weaker assumptions and wider networks}\label{sec:weaker}

We work in the setup of
Theorem~\ref{thm:sublayers}\textup{(i)} here, which requires
less. In particular, the second network may be wider: 
\begin{corollary}[Long contexts]\label{cor:generic}
  Let $d\geq 3$, $\eps>0$, $n\geq 3d_k+1$. Let $p$ satisfy
  \textup{(A1)}, \textup{(A2)}, and additionally
\begin{itemize}
\item[\textup{(A3$'$)}] we assume the heads of each block have
pairwise different pairs $(M_h^{(-1)},M_h^{(-2)})$, and that every
block has an anchor.
\item[\textup{(A4$'$)}] we assume that every
  $g_j,\ell_j,c_j$ is non-zero, that 
  $g_j\neq \pm
g_{j'}$ for different neurons of a block, and that
for every non-empty set $F$ of neurons of a block, the map
$v\mapsto\sum_{j\in F}(g_j\tp v)(\ell_j\tp v)c_j$ is
non-zero.
\end{itemize}
Then we have that
\begin{enumerate}[label=\textup{(\alph*)}]
\item if $p'$ has the architecture of $p$, and $f_{p'}=f_p$ on soft
tokens, then $p'\in\cG\,p$.
\item if $p'$ is of any widths, then $f_{p'}=f_p$ on soft tokens if
and only if, up to $O(d)$, the measures of each sublayer of $p'$ are
those of $p$. Concretely, either the heads and neurons that $p'$ has
in addition are dead (they compute the zero function) or they lie in
classes whose sums are atoms of $p$ or zero.
\end{enumerate}
\end{corollary}
Additionally, we have the following result: 
\begin{corollary}[One block]\label{cor:oneblock}
  For the case of $D=1$ and $\eps > 0$, the conclusion of
  Theorem~\ref{thm:sublayers} holds for all $p$ satisfying
  \textup{(A1)}, and every $p'$ of any widths and $n \geq
  2d_k + 1$, and in particular does not require an anchor. 
\end{corollary}
We provide the proofs of both results in
Appendix~\ref{sec:generic} and Appendix~\ref{sec:proof},
respectively. 

We will now discuss the motivation behind the variants
\textup{(A3$'$)} and \textup{(A4$'$)}. We note that the assumptions
\textup{(A3)} and \textup{(A4)} compare heads (respectively neurons)
across the whole decoder, and \textup{(A4)} excludes quadratic maps of
the form $(w\tp v)v$. Both come from the proof of
Theorem~\ref{thm:sublayers}\textup{(ii)}. In the argument there the
first-order term is read through $P_u$ (as it must be when $\eps =
0$), and we attribute atoms to blocks by counting. When $\eps > 0$ the
streams themselves agree, and the radial terms are visible, so the
conditions are only needed inside each block, and in the weaker
assumption \textup{(A4$'$)}.

In particular, we only use $\eps > 0$ once, when we pass
from equal normalized outputs to equal streams. For $\eps =
0$, the radial part of an atom is invisible at first order,
and class sums are determined only modulo multiples of
the identity (this is from Theorem~\ref{thm:first}(b)), and
we have not worked out the argument in that case. We use the
condition $n\geq 3d_k+1$ only through
Lemma~\ref{lem:long}(c), which makes every attentive head of
$p'$ (which we place no assumptions on) non-degenerate at
the positions we use in the argument. 

Suppose instead that all attentive heads of both decoders
were assumed to have non-zero score matrices at offsets $-1,
-2, -3$, and additionally that they were distinguished by
them. Then the same argument should work when $n \geq 5$ (we
have not written this out here). We note that anchors are
used to separate the sublayers, and \S\ref{sec:noanchor}
illustrates the case when there are no anchors. 

\section{Proof overview}\label{sec:overview}

\begin{figure}[htpb]
  \includegraphics{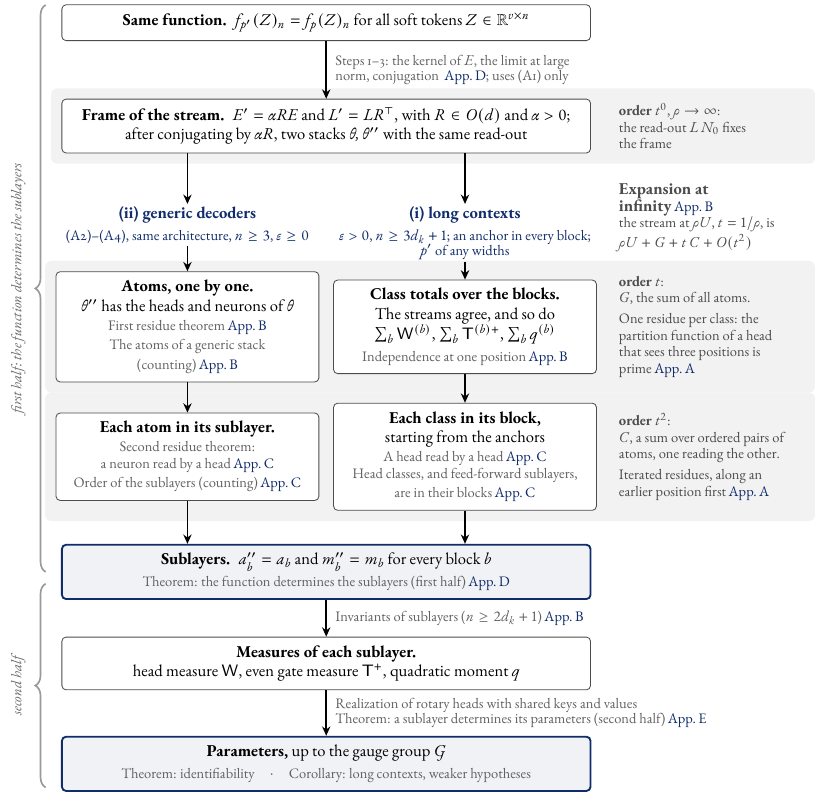}
  \centering
  \caption{An overall illustration of the arguments and proofs of the
  main results.}\label{fig:overview}
\end{figure}

In this section, we explain the main ideas behind our
argument. The proof first goes from the function to the
frame of the stream, and then the classes of the atoms, and
then the sublayers. Then it goes from the sublayers to their
measures, and then the parameters. We state the formulas and
expressions that each step depends on. The full (exact)
statements, along with their proofs, are in the appendices
and are referenced here. We summarize the argument in
Figure~\ref{fig:overview}. 

\subsection{Atoms as logarithmic derivatives on a
torus}\label{sec:overview-torus}

We denote the complexification of the sphere $\Sph$ by
$\Qc=\{u\in\C^d:u\tp u=d\}$, and let $K = \C(\Qc^n)$ be the
field of rational functions of $n$ normalized tokens $U =
(u_1, \ldots, u_n)$. Note that the exponents occurring in a
decoder, specifically 
the gate pre-activations $g\tp u_a$ and the scores $u_a\tp
Mu_c$, generate a group $\Lambda$ of regular functions on
$\Qc^n$. This group is a direct sum of blocks, one for each
position and one for each pair of positions. The
exponentials of its elements satisfy \emph{no} relation over
$K$ (this is Lemma~\ref{lem:blocks}, and
Corollary~\ref{cor:torus}): 
\[\Lambda=\bigoplus_a\Lneu{a}\ \oplus\bigoplus_{a\le
c}\Latt{a,c},\qquad
K[\Lambda]\hookrightarrow\cM(\Qc^n),\quad\chi_\lambda\longmapsto
e^\lambda .\]

Thus the exponentials are independent coordinates $\chi_\lambda$ on
the torus $T_\Lambda=\operatorname{Spec}K[\Lambda]$ over $K$, which
implies that exponentials that belong to different pairs of positions
or to a neuron and a head are independent variables. In particular,
any identity between two decoders is thus an identity in the fraction
field $K(\Lambda)$ of a ring of Laurent polynomials.

With these coordinates, every atom is a logarithmic derivative: a head
with a score function $s$ and a value map $V$ outputs
$V\,N_{s,a}/Z_{s,a}$ at position $a$. A neuron with gate $g$ outputs
$\silu(\gamma)\,Tu_a$ with $\gamma=g\tp u_a$, where
\[\frac{N_{s,a}}{Z_{s,a}}=\frac{\partial}{\partial\xi}\Big|_{\xi=0}
  \log\sum_{c\le
a}e(c)\,e^{\xi\tp u_c},\qquad
\silu(\gamma)=\gamma\,\frac{d}{d\gamma}\log\big(1+e^{\gamma}\big)=
  \gamma\Big(1-\frac1{1+\chi_\gamma}\Big).\] 
  Here, $e(c)=\exp(u_a\tp M_s^{(c-a)}u_c)$, and $Z_{s,a}=\sum_{c\le
a}e(c)$ and $N_{s,a}=\sum_{c\le a}e(c)\,u_c$ are the partition
function
and the numerator of the head respectively. This implies an
atom has at most a simple pole along the zero divisor of its
partition function on $T_\Lambda$, and no other poles. 

\begin{figure}[htpb]
  \centering 
  \includegraphics{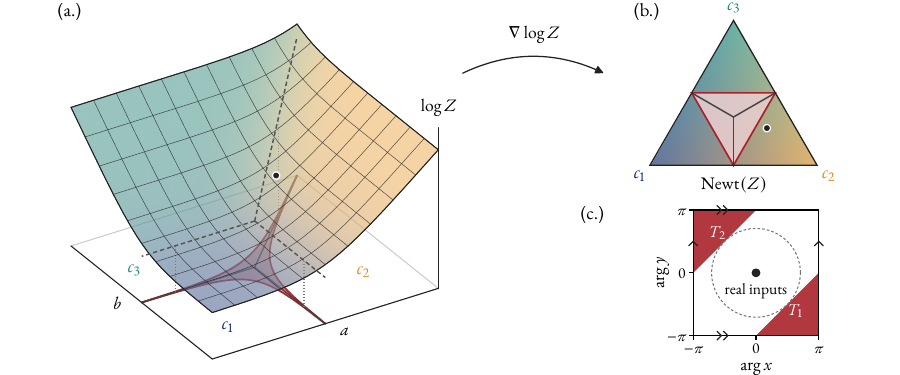}
  \caption{The partition function $Z=e(c_1)\,(1+x+y)$ of a head that
  sees three positions, in the coordinates $a=\log|x|$, $b=\log|y|$,
  on which real inputs are differences of scores. \textup{(a.)} On
  real inputs, $\log(1+e^a+e^b)$ is convex, and its gradient is the
  attention distribution. Complex zeros of $Z$ exist exactly over the
  shaded region of the plane, which surrounds the lines where two
  positions tie. \textup{(b.)} The gradient maps the plane onto the
  open triangle of attention distributions, which is the Newton
  polytope of $Z$, and the shaded region onto the part of it where no
  position receives more than half of the attention. \textup{(c.)} The
  phases $(\arg x,\arg y)$ of the zeros of $Z$. No zero has both
  phases equal to zero, that is, $Z$ does not vanish on real
  inputs.}\label{fig:head}
\end{figure}

We call this construction, in analogy with statistical mechanics
\citep{leeyang1952}\footnote{For a spin system, the partition function
is a polynomial in the exponentials of the couplings. Lee and Yang
located its zeros off the physical values. In our case, the analog of
this is the exponentials of the scores.}, the \emph{Lee--Yang divisor}
of the atom. On real inputs, every $\chi_\lambda$ is positive, so the
divisors do not meet the real points and thus they only become visible
on the torus (see Figure~\ref{fig:head}).

\begin{figure}[htpb]
  \centering
  \includegraphics{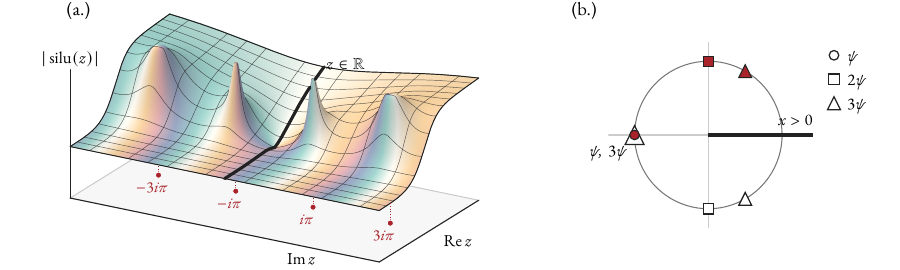}
  \caption{\textup{(a.)} The modulus of $\silu(z)=z/(1+e^{-z})$ for
  complex $z$, colored by its phase. On the real axis it is the
  activation function. Its poles are simple and lie at the odd
  multiples of $\ii\pi$. \textup{(b.)} The zeros of $1+x$, $1+x^2$ and
  $1+x^3$ on the unit circle, where $x=\chi_\psi$. The gates $\psi$
  and $3\psi$ share the prime $\fp_\psi=x+1$, and the gates $\psi$ and
  $2\psi$ share none.}\label{fig:neuron}
\end{figure}

Our argument reads off coefficients along the divisors, so
we require a criterion of when a divisor is prime, and when
two divisors coincide. These are
Proposition~\ref{prop:primes} and
Corollary~\ref{cor:headprime}, and Lemma~\ref{lem:long},
respectively: 
\begin{enumerate}[label=(\roman*.)]
  \item Suppose $Z=\kappa_0+\sum_t\kappa_t\chi_{\mu_t}$ has at least
  three terms, with the $\mu_t$ in different blocks. Then $Z$ is
  prime, and in particular $Z \mid Z'$ implies that $Z' = \kappa Z$
  for $Z'$ of the same form. Thus a head with non-zero score matrices
  at two positions $c < a$ has a prime partition function, and this
  determines its score matrices at the positions $c < a$. When $a \geq
  2d_k + 1$, this holds for all $s \neq 0$, and then we have that
  $Z_{s,a}\mid Z_{s',a}$ implies $s'=s$.
  \item A head must see three positions, as in general a
    binomial is not prime, and 
$1+\kappa\chi_\mu=\kappa\chi_\mu(1+\kappa^{-1}\chi_{-\mu})$ is
associated to the binomial of the opposite scores. 
  \item Fix a gate $\gamma = m\psi$, where $\psi$ is
    primitive in $\Lambda$. Then the 
    element $\fp_\gamma=\chi_\psi-e^{\ii\pi/m}$ is prime, and
$\fp_\gamma\mid1+\chi_{\gamma'}$ if and only if
$\gamma'\in(2\Z+1)\,\gamma$. In particular, the gates
$\gamma$ and $-\gamma$ have the same divisor
(Figure~\ref{fig:neuron}). 
\end{enumerate}

Consider a prime $\pi$ and $f \in K(\Lambda)$, with a pole
of order at most $k$ along $\pi$. We have that 
\[ \res^k_\pi
f=(\pi^kf\bmod\pi)\in\kappa(\pi)=\Frac(K[\Lambda]/\pi). \]
Residues are tractable for the following reasons: 
\begin{enumerate}[label=(\roman*.)]
  \item A residue can be taken twice. To see this, note that
    if $\Lambda=\Lambda'\oplus\Lambda''$ and $\pi\in K[\Lambda']$,
then $\kappa(\pi)=\Frac K_\pi[\Lambda'']$ for a field $K_\pi\supset
K$. Then the other blocks still form a torus (over a larger
field) and the three statements above hold over every field
of characteristic zero (see Lemma~\ref{lem:scalars}). 
\item Numerators are not divisible by their partition
  functions: if the entries of a matrix $A$ lie in $K$ and
  only depend on $u_a$, then $Z_{s,a}\mid A\,N_{s,a}$
  implies $A=0$ (see Lemma~\ref{lem:numerator}). Thus we
  have that
  $\res_{Z_{s,a}}(W\,N_{s,a}/Z_{s,a})=W\,\overline{N}_{s,a}$
  vanishes only if $W = 0$. 
\end{enumerate}

\subsection{The expansion at
infinity}\label{sec:overview-expansion}

\begin{figure}[htpb]
  \centering
  \includegraphics{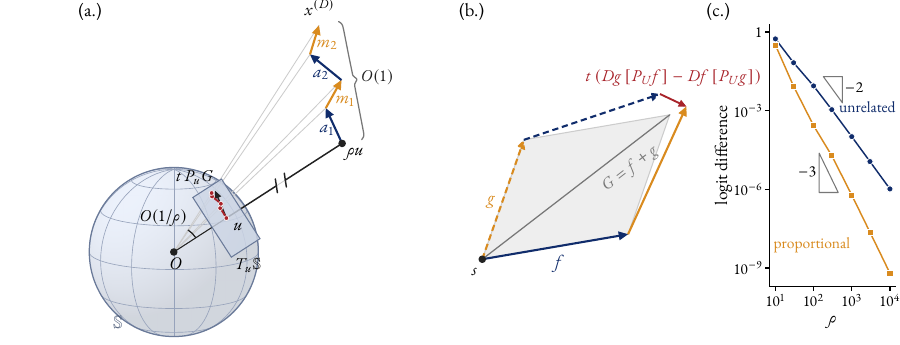}
  \caption{The expansion at infinity: \textup{(a.)} On the input $\rho
  U$ the sublayers add bounded vectors at distance $\rho$ from the
  origin, so every sublayer reads the normalized stream at $u$ up to
  $O(1/\rho)$. The normalized output is $u+t\,P_uG+O(t^2)$.
  \textup{(b.)} Two sublayers $f,g$ applied in the two orders. The
  streams agree at leading order, where both are displaced by $G=f+g$,
  and they differ by $t\,(Dg\,[P_Uf]-Df\,[P_Ug])$. \textup{(c.)} The
  measured difference of the logits under an exchange of two blocks
  (Appendix~\ref{sec:numerics}, part~A).}\label{fig:infinity}
\end{figure}

In the case of a plain stack, every layer is trivial on consensus
inputs, and \citet{konda2026identifiability} expands around them. In a
decoder each sublayer reads the stream only through $N_\eps$ and adds
a bounded vector to it, so sublayers are trivial at infinity. Let
$U\in\Sph^n$ and $t=1/\rho$. Then since $N_\eps(\rho
u+a)=u+t\,P_ua+O(t^2)$, on the input $\rho U$ every sublayer reads the
normalized stream at $U$ up to $O(t)$ (see Figure~\ref{fig:infinity}),
and
\[X^{(D)}(\rho U)=\rho\,U+G_\theta(U)+t\,C_\theta(U)+O(t^2),\qquad
G_\theta=\sum_{\alpha}\alpha,\qquad
C_\theta=\sum_{s(\alpha)<s(\beta)}D\beta\,[P_U\alpha],\]
where $\alpha,\beta$ run over the atoms and
$s(\alpha)\in\{1,\dots,2D\}$
is the sublayer of $\alpha$ (see
Proposition~\ref{prop:expansion}). When $u = u_n$, the
decoder returns $L$ applied to
\[N_\eps\big(x^{(D)}_n\big)=u+t\,P_uG_\theta(U)_n+t^2
  \big(P_uC_\theta(U)_n+q_u-\tfrac\eps2\,u\big)+O(t^3),\]
  where $q_u$ depends only on $G_\theta(U)_n$
  (\eqref{eq:readout}). The depth is in particular invisible
  to $G_\theta$, as at leading order all atoms act in
  parallel on the same normalized input. The order of the
  sublayers enters the argument only through the ordered pairs in
  $C_\theta$. This is the structure of a time-ordered
  product: \[\prod_r(\mathrm{id}+t f_r). \] For example,
  consider two sublayers $f$ and $g$ applied in the two
  orders. They give streams that differ by
  $t\,(Dg\,[P_Uf]-Df\,[P_Ug])+O(t^2)$, so we must both
  separate the atoms inside the single sum $G_\theta$, and
  read the order of the sublayers from the pairs in
  $C_\theta$. 

\subsection{First order: one residue per
class}\label{sec:overview-first}
Consider the last position. With $u = u_n$, the first-order
term is the element 
\[G_\theta(U)_n=\sum_{s}\Big(\sum_b\sW^{(b)}_s\Big)
  \frac{N_{s,n}}{Z_{s,n}}+\sum_{\gamma}\silu(\gamma\tp
u)\Big(\sum_b\sT^{(b)}_\gamma\Big)u\]
of $K(\Lambda)^d$, where $s$ runs over the score functions,
and $\gamma$ runs over the gates of the decoder. Each class
of heads where $s \neq 0$ and each class of neurons
contributes a simple pole, and the coefficient at the pole is
the total value of the class. 

Now, let $\theta''$ be a second stack (the blocks of a decoder,
without $E$ and $L$) with  
$G_{\theta''}(U)_n=G_\theta(U)_n$ and let $n\ge2d_k+1$. 
We write $\Delta_\gamma=\sum_b(\sT^{(b)}_\gamma-\sT''^{(b)}_\gamma)$
and $w_\gamma=1/(1+\chi_\gamma)$. Then we have 
\begin{align*}
0=\res_{Z_{s,n}}\big(G_\theta-G_{\theta''}\big)(U)_n&=\Big(\sum_b
  \sW^{(b)}_s-\sum_b\sW''^{(b)}_s\Big)\,\overline{N}_{s,n}
&&(s\ne0),\\
0=\res_{\fp_{\gamma_0}}\big(G_\theta-G_{\theta''}\big)(U)_n&=-
  \res_{\fp_{\gamma_0}}(w_{\gamma_0})\,(\gamma_0\tp
u)\big(\Delta_{\gamma_0}+\Delta_{-\gamma_0}\big)u ,
\end{align*}
where $\gamma_0$ is a gate of largest norm among gates where
$\Delta_\gamma+\Delta_{-\gamma}\ne0$. Thus there is no such
gate. 

The second line above uses the fact that
$\silu(z)-\silu(-z)=z$, such that $\silu(\gamma)$ and
$\silu(-\gamma)$ have the same poles with the same residues.
Then
\[\sum_b\sW^{(b)}_s=\sum_b\sW''^{(b)}_s,\qquad\sum_b\sT^{(b)+}_\gamma=
  \sum_b\sT''^{(b)+}_\gamma,\qquad
\sum_bq^{(b)}=\sum_bq''^{(b)} \] (this is
Proposition~\ref{prop:indep}). 

Thus the first order gives only the total over the blocks of every
class. Only the even part $\sT^+$ of the gate measure appears atom by
atom, as a pair of neurons with $\gamma,-\gamma$ and matrices $T,-T$
has no pole. The odd part enters the argument only through the
quadratic moment $q$. Applied to a single sublayer, the same residues
show that an attention sublayer is the same thing as $\sW$, and a
feed-forward sublayer the same thing as $(\sT^+,q)$ (this is
Proposition~\ref{prop:sublayers}). When $\eps = 0$, only
$P_uG_\theta(U)_n$ is visible, and the sums over the gate classes are
determined modulo multiples of the identity (this is
Theorem~\ref{thm:first}). In the case of a generic stack, every class
is a single atom, and the residues return the atoms themselves (this
is Corollary~\ref{cor:atoms}).

\subsection{Second order: iterated residues}

We now consider the second-order term at the last position.
This is a sum over pairs at which the atom $\beta$ at
position $n$ reads the output of the atom $\alpha$ at a
position $c$. Suppose $\beta$ is a head with score function
$s'$ and $c<n$. Then with $M=M_{s'}^{(c-n)}$, we have 
$e=e(n,c)$ and
$\sigma=u_n\tp M\delta$, so \[C_\theta(U)_n=\sum_{s(\alpha)<s(\beta)}\
\sum_{c\le
n}D_c\beta(U)_n\big[P_{u_c}\alpha(U)_c\big],\qquad
D_c\beta(U)_n[\delta]=V_\beta\Big[\frac{e\,(\delta+\sigma
u_c)}{Z_{s',n}}-\frac{e\,\sigma\,N_{s',n}}{Z_{s',n}^2}\Big].\]
It follows that $D_c\beta$ has a pole of order two along $Z_{s',n}$,
with a coefficient that is linear in $\delta$, and
$\delta=P_{u_c}\alpha(U)_c$ has itself a pole along the divisor of
$\alpha$ at position $c$. Note that the two divisors lie in different
blocks of the torus, so the second is still prime after a residue
along the first, and the two residues isolate the pair
$(\alpha,\beta)$.

Let $n\ge3d_k+1$ and $s,s'\ne0$, and choose $c^*<n$ such
that
$c^*\ge2d_k+1$ and $M=M_{s'}^{(c^*-n)}\ne0$. Then, modulo
$Z_{s',n}$, we have 
\[\res^2_{Z_{s',n}}\,\res_{Z_{s,c^*}}\,C_\theta(U)_n=-\,e(n,c^*)\,
  \big(\varphi\otimes\mathrm{id}\big)\big(\Pi_\theta(s,s')
  \big)\,N_{s',n},\qquad
\Pi_\theta(s,s')=\sum_{r<r'}\sW^{(r)}_s\otimes\sW^{(r')}_{s'},\]
where $\varphi(\Theta)=u_n\tp
M\,P_{u_{c^*}}\Theta\,\overline{N}_{s,c^*}$. The tensor
$\Pi_\theta(s,s')$ records how much of the class $s$ lies in blocks
before the class $s'$, and by two applications of
Lemma~\ref{lem:numerator}, it is determined by the iterated residue.
Thus we have that two stacks whose streams agree to second order have
the same tensors (this is Lemma~\ref{lem:HH}).

Now, let $s_b$ be an anchor of a block of $\theta$, and let
it have value $W_b$. The totals and the tensors
$\Pi(s_b,s_{b'})$ give
\[\sW''^{(r)}_{s_b}=\mu_b(r)\,W_b,\qquad O=(\mu_1,\dots,\mu_D)\in
O(D),\qquad O\tp U_DO=U_D,\qquad O\one=\one,\]
where $U_D$ is the $D\times D$ matrix with entries $1$ above the
diagonal and $0$ elsewhere. But note that such a matrix is
the identity (see Lemma~\ref{lem:linalg}). Thus the anchors
are in the same blocks of both stacks, and then
$\Pi_\theta(s_b,s')=W_b\otimes\sum_{r'>b}\sW^{(r')}_{s'}$
places every other class of heads
(this is Proposition~\ref{prop:heads}). 

The treatment of the other pairs is the same. Refer to the
table at the beginning of Appendix~\ref{sec:second} for a
list. For a head read by a neuron, both divisors are at the
last position in the blocks $\Latt{n,c}$ and $\Lneu{n}$.
Note that the poles along the divisor of an anchor
give a functional equation \eqref{eq:E} for the difference of the
feed-forward sublayers from block $b$ onward, and residues
along the primes $\fp_\gamma$ show that this difference is
zero (this is Proposition~\ref{prop:mlps}). For a neuron
read by a head, the
residue along $\fp_\gamma$ at position $n-1$ followed by the residue
of order two along $Z_{\beta,n}$ shows that every neuron
precedes the same heads in two generic stacks with the same
atoms (see Theorem~\ref{thm:second}). In this case the pair
suffices as a neuron in block $b$ has exactly $(D-b)H$ heads
after it (see Corollary~\ref{cor:order}). In the case of a
neuron read by a neuron, both divisors lie in the block
$\Lneu{n}$, so there is no iterated residue. Thus for a
block to be separated from its neighbors it requires a head
in the form of an anchor (see \S\ref{sec:noanchor}). 

\subsection{From sublayers to
parameters}\label{sec:overview-params}\label{sec:overview-frame}

By the above argument, a sublayer is the same as its
measures, and what remains to solve is a factorization
problem inside one sublayer. At generic points, every class
is a single atom, and two offsets determine the queries and
keys of a head up to the commutant of the rotations: 
\[Q'\cR_\delta K'^{\top}=Q\,\cR_\delta
K\tp\ \ (\delta=-1,-2)\ \Longrightarrow\ Q'=QA\tp,\ \ K'=KA^{-1},
  \qquad
A\in\cC^\times\cong(\C^\times)^{d_k/2} \] (see
Lemma~\ref{lem:realization}). This is another reason why we
require $n \geq 3$. For a neuron, the even part gives
$(\{\pm g_j\},T_j)$, and the sign of the gate is fixed by
the quadratic moment (see Theorem~\ref{thm:params}).
Note that the frame of the stream is found
before all of this (see \S\ref{sec:frame}): 
the kernel of $E$ gives
$E'=TE$, and the limit of large inputs gives
$L'N_0(Tx)=L\,N_0(x)$, and we have $T=\alpha R$ with $\alpha>0$, $R\in
O(d)$,
and $L'=LR\tp$.


\section{Experiments}\label{sec:checks}

Theorem~\ref{thm:main} is a statement of exact equality of functions
on soft tokens, at parameters satisfying \textup{(A1)--(A4)}. We now
report four experiments on what such a statement leaves open in
practice. Specifically, we ask whether the assumptions hold for
released checkpoints (and by what margin), whether the gauge group
leaves the functions of these checkpoints invariant in floating
point arithmetic, 
whether a student that reproduces a teacher is found on the
orbit of the teacher, and whether the kernel of the differential is
the tangent space of the orbit at trained weights. We ask
the last question on soft tokens, where it is
Open problem~\ref{op:rank}, and on hard tokens,
which is out of the scope of this paper. 

We run all experiments in double precision, and provide 
the experimental protocols and the full tables in
Appendix~\ref{sec:numerics}, together with the checks at random points
of small models (the model of \S\ref{sec:model} against
\texttt{LlamaForCausalLM}, random elements of $\cG$, the rank of the
differential, and the orders of the expansion at infinity). We
summarize the results in Table~\ref{tab:checks}.

\begin{table}[t]\centering\small
\begin{tabularx}{\linewidth}{%
  @{}>{\raggedright\arraybackslash}p{0.23\linewidth}%
  >{\raggedright\arraybackslash}p{0.27\linewidth}Y@{}}
\toprule
Experiment & What we test & Result \\
\midrule
Checks at random points (Appendix~\ref{sec:numerics}) & That the
object of the theorem is the deployed function, that $\cG$ preserves
it, and that nothing beyond $\cG$ is infinitesimally free & Logits
agree with \texttt{LlamaForCausalLM} to $8\cdot10^{-14}$, random
elements of $\cG$ change them by at most $3\cdot10^{-13}$,
and the rank
is $\dim\cP-\dim\cG$ in every instance \\[3pt]
Audit of six released checkpoints (\S\ref{sec:exp-audit}) &
That assumptions 
\textup{(A1)--(A4)}, \textup{(F)} and $n\geq 3d_k+1$ hold, and by what
margin & The assumptions of Corollary~\ref{cor:generic} hold.
Coincidences between atoms are
excluded with margins of at least $0.18$, and rank conditions hold
with
ratios down to $1.3\cdot10^{-8}$ \\[3pt]
Gauge elements on the same checkpoints (\S\ref{sec:exp-gauge}) & That
$\cG$ preserves the deployed function, and that three nearby
transformations do not & Weights move by $1.3$ to $1.7$ times their
norm and logits by at most $5\cdot10^{-13}$, and the three other
transformations change the logits by at least $5\cdot10^{-2}$ \\[3pt]
Teacher--student recovery on miniatures (\S\ref{sec:exp-recovery}) &
The conclusions of Theorems~\ref{thm:main} and~\ref{thm:sublayers}, at
finite distance from $p$ & $580$ students converge, and all
$580$ are on the orbit of the teacher (for a wider student: equal to
it sublayer by sublayer) \\[3pt]
The differential at trained weights (\S\ref{sec:exp-rank}) &
Open problem~\ref{op:rank} at points that are not random, the same
question on hard tokens & Rank $\dim\cP-\dim\cG$ in $11$ of $11$
measurements on soft tokens, and in $22$ of $22$ on sequences
of hard tokens in which every token occurs \\
\bottomrule
\end{tabularx}
\caption{A summary of the numerical checks and experiments treated
here. Full protocols and tables are in
Appendix~\ref{sec:numerics}.}\label{tab:checks}
\end{table}

\subsection{The assumptions on released
checkpoints}\label{sec:exp-audit}

We audited six released checkpoints of the architecture of
\S\ref{sec:decoder}, of parameter counts between
$1.3\cdot10^{8}$ and $7.2\cdot10^{9}$: SmolLM2-135M
\citep{allal2025smollm2} (which is tied), TinyLlama-1.1B
\citep{zhang2024tinyllama}, deepseek-coder-1.3b
\citep{guo2024deepseekcoder}, Phi-3-mini-4k \citep{abdin2024phi3},
Yi-6B \citep{young2024yi} and Mistral-7B-v0.1
\citep{jiang2023mistral}. We read only
the weights: for each assumption we compute a \emph{margin} in
effective parameters (\S\ref{sec:effective}), normalized such that a
margin of zero is an exact violation. For the rank conditions of
\textup{(A1)} and \textup{(A2)} the margin is the ratio of the
smallest to the largest singular value. For \textup{(A3)} it is the
smallest relative distance between the pairs
$\big(M_h^{(-1)},M_h^{(-2)}\big)$ of two heads of the decoder. For
\textup{(A4)} we compute three margins: the smallest norm of a $g_j$,
$\ell_j$ or $c_j$ relative to the median, the smallest relative
distance between a gate and plus or minus another gate, and (for the
condition on quadratic maps) the smallest eigenvalue of a Gram matrix
whose positivity is sufficient for it.

We find that the assumptions of the long-context corollary
(Corollary~\ref{cor:generic}) hold in all six checkpoints.
Condition \textup{(F)} holds, and every checkpoint has $\eps>0$ and a
context far longer than $3d_k+1$ (as an example, $4096$ against $385$
for Mistral-7B), so they are in the long-context case of
Theorem~\ref{thm:sublayers}. The margins are of two kinds, which
behave differently.

The assumptions that exclude a coincidence between two different atoms
hold with margins of order one. Specifically, in all six checkpoints
the two closest heads are at relative distance at least $0.28$, the
two closest gates (up to sign) at least $0.18$, and no $g_j$, $\ell_j$
or $c_j$ has norm below $0.08$ of the median. We note
additionally that none of the closest
pairs is within the resolution at which the weights are stored.

\begin{figure}[htpb]
  \centering
  \includegraphics{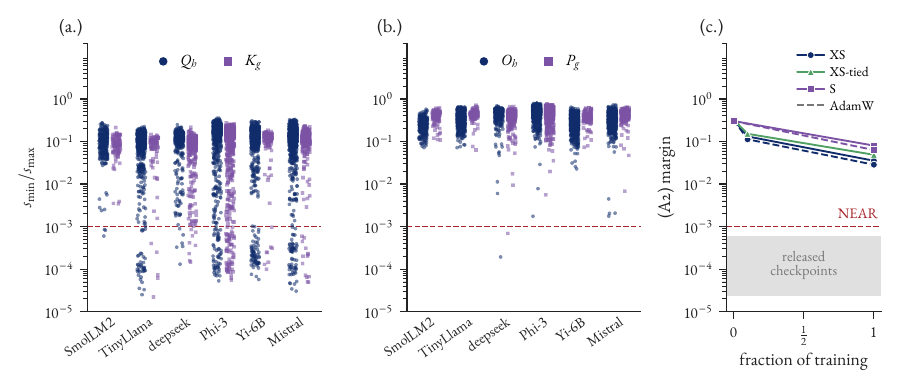}
  \caption{Conditioning of the attention maps, the quantity behind
  assumption \textup{(A2)}: \textup{(a.), (b.)} The ratio of the
  smallest to the largest singular value of every $Q_h$, $K_g$, $O_h$
  and $P_g$ (in effective parameters) of six released checkpoints. The
  ratios are non-zero, so \textup{(A2)} holds in all six, and a
  minority of the $Q_h$ and $K_g$ of each checkpoint lie below
  $10^{-3}$ (dashed). \textup{(c.)} The smallest such ratio in the
  three small decoders of \S\ref{sec:exp-rank} at initialization,
  after one-tenth of training and at its end, against the range of the
  six checkpoints (grey).}\label{fig:exp-conditioning}
\end{figure}

The rank conditions hold as well, but they are poorly conditioned in a
minority of heads (see Figure~\ref{fig:exp-conditioning}). In every
checkpoint the median of $s_{\min}/s_{\max}$ over the $Q_h$ is between
$0.10$ and $0.18$, while between $1\%$ and $6\%$ of the $Q_h$ (and up
to $6\%$ of the $K_g$) have a ratio below $10^{-3}$, the smallest
being $2.3\cdot10^{-5}$. The value maps are better conditioned: only
one $O_h$ and one $P_g$ of one checkpoint are below $10^{-3}$.
Additionally, the effective unembedding $L$ of Yi-6B and of
Mistral-7B has a single singular value at $4.5\cdot10^{-7}$ and
$1.3\cdot10^{-8}$ of the largest, where the next one is of order
$10^{-2}$. 

We note that we have certified the condition on quadratic maps
of \textup{(A4)} only for sets of neurons of one block (the
certificate over the whole decoder requires the spectrum of a matrix
of size $DJ+d$, which we did not complete for any checkpoint). 
Thus
what the audit establishes for these checkpoints is the assumptions of
Corollary~\ref{cor:generic}, whose conditions \textup{(A3$'$)} and
\textup{(A4$'$)} are stated block by block, and which applies as
we have $\eps>0$ and $n\geq 3d_k+1$.

In particular, each of these six checkpoints is determined by its
function on soft tokens up to $\cG$, among decoders of its
architecture. Our results do not concern stability, and we
note that the heads of small
$s_{\min}/s_{\max}$ are where a quantitative version would be
weakest, as such a head is close to one of lower rank, at which the
description of the fiber changes (\S\ref{sec:future}).

\subsection{The gauge group on released
checkpoints}\label{sec:exp-gauge}

For each of the six checkpoints we drew random elements of $\cG$
together with random gains for every RMSNorm (which are gauge in
stored parameters, \S\ref{sec:effective}): an orthogonal $R$, an
$A\in\cC^\times$ and a $B\in GL_{d_v}(\R)$ for each key-value group, a
$\lambda$ for each neuron, and permutations. For the tied
SmolLM2-135M, $R$ is a signed permutation, as is required by
Proposition~\ref{prop:tiedgain}. We compared the logits before and
after in double precision, at $512$ positions of a text and of a
sequence of soft tokens. We first checked that the model of
\S\ref{sec:model}, evaluated from the stored weights alone, agrees
with the library's own single-precision evaluation to between
$3\cdot10^{-6}$ and $3\cdot10^{-5}$, which is the rounding of the
latter.

The transformed weights differ from the original ones by between $1.3$
and $1.7$ times their norm, and the logits change by at most
$5\cdot10^{-13}$ of the largest logit. We then applied three
transformations that are close to elements of $\cG$ but do not lie in
it. Consider first $A$ replaced by a general invertible matrix, which
does not commute with the rotations $\cR_\delta$. Here, the logits
change by at least $0.46$. Next, consider a change of frame that is
not orthogonal (for the tied checkpoint, a rotation that is not a
signed permutation). In this case, the logits change by at least
$5\cdot10^{-2}$, and by $2.1$ for the tied checkpoint. Finally, a
change of frame applied to all blocks but one changes the logits by at
least $0.27$.

We remark that this is the easier direction of
Theorem~\ref{thm:main}, namely that $\cG$ preserves the
function. 

\subsection{Students reproducing a teacher}\label{sec:exp-recovery}

The experiments above, and all checks of
Appendix~\ref{sec:numerics}, either concern the group $\cG$ or are
infinitesimal. We now test the conclusion of the theorems directly.
Fix a small decoder $p$ (the \emph{teacher}) with random parameters
satisfying \textup{(A1)--(A4)} with all margins at least $0.02$. We
fit \emph{students} $p'$ to the last-position logits of $p$ on soft
tokens (by Adam on fresh inputs for students that start far from
$p$, and then by Levenberg--Marquardt in double precision), 
and we say a student has \emph{converged} if its
relative residual on held-out sequences is below $10^{-10}$. For a
converged student, Theorem~\ref{thm:main} states that $p'\in\cG\,p$
when $p'$ has the architecture of $p$, and
Theorem~\ref{thm:sublayers}\textup{(i)} states that $p'$ satisfies
\eqref{eq:conj} when it is of any widths. We measure the distance of
$p'$ to each conclusion after undoing the frame $R$, by
matching the atoms of $p'$ to those of $p$ and then
comparing the $2D$ sublayers as functions. 

We ran five distinct setups, all having $d=4$, $d_k=2$ and
$n=7=3d_k+1$. They are the cases of a decoder of one block, the
two-block miniature of \S\ref{sec:numfibers}, the same with a tied
unembedding and a final gain, the same with $\eps=0$, and the same
against a wider student (one more head and two more neurons in each
block, so $288$ parameters against $208$). Each setup had four
teachers, and each teacher had $192$ \emph{cold} start students (an
independent random student) and $64$ \emph{warm} start students (a
random element of $\cG\,p$, perturbed by a relative amount between
$10^{-3}$ and $1$).

\begin{figure}[htpb]
  \centering
  \includegraphics{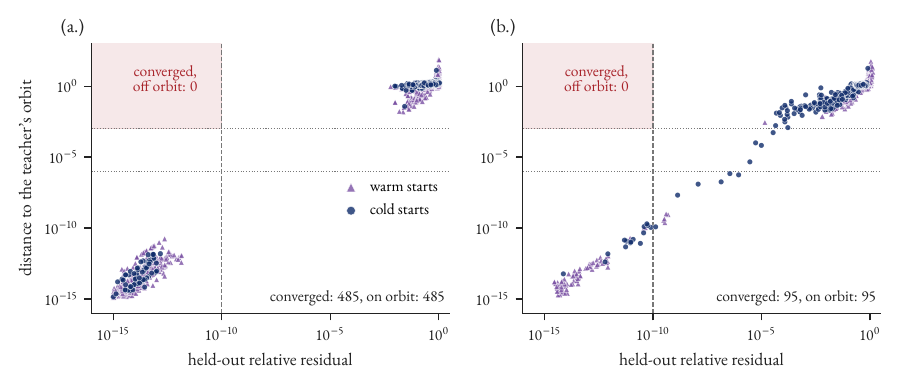}
  \caption{Students fitted to the logits of a random small decoder.
  Each point is one student: its relative residual on held-out soft
  sequences, against its distance to the conclusion of the theorem.
  \textup{(a.)} Students with the widths of the teacher (four setups):
  distance of their atoms to the orbit $\cG\,p$. \textup{(b.)} Wider
  students: distance of their sublayers to those of the teacher, in
  the sense of \eqref{eq:conj}. Students to the left of the dashed
  line have converged, and the dotted lines are the thresholds
  $10^{-6}$
  and $10^{-3}$, fixed before the run. A converged student in the
  shaded region would contradict Theorem~\ref{thm:main}, respectively
  Theorem~\ref{thm:sublayers}\textup{(i)}, and note there is
  none.}\label{fig:exp-recovery}
\end{figure}

Of the $5120$ students, $580$ converged, and all $580$ satisfy the
conclusion to within $2.1\cdot10^{-10}$, against a fixed threshold of
$10^{-6}$ (see Figure~\ref{fig:exp-recovery}). 
We note that in particular no converged student is off the
orbit. In the four setups with equal widths, the two outcomes are
cleanly separated: every converged student has residual at most
$1.4\cdot10^{-12}$, and every other student (not converged) 
has residual at least
$5.9\cdot10^{-3}$. In the setup where $\eps=0$, the converged students
use the scaling \textup{(g6)}, with $\alpha$ between $0.28$ and
$4.0$. In the setup with a wider student, the $95$ converged students
agree with the teacher sublayer by sublayer, although they have more
heads and neurons than it. The students that stopped short of
convergence lie at a distance comparable to their residual.

Note that as cold starts rarely converge ($84$ of $3840$ runs
converged, none in the tied setup), most of the evidence comes from
warm starts, which converge from perturbations of relative size up to
about $0.1$ (and $0.6$ for one block), that is, from a neighborhood of
the orbit that is not infinitesimal but is also not the whole
parameter space. This does not constitute a proof and is the computed
absence of a counterexample.

\subsection{The differential at trained weights}\label{sec:exp-rank}

Corollary~\ref{cor:atomspace}\textup{(c)} gives the rank
$\dim\cP-\dim\cG$ of the differential on a dense open subset of
$\cP^\circ$, and whether it holds at every point of $\cP^\circ$ is
Open problem~\ref{op:rank}. We trained three character-level decoders
on a text of $1.1\cdot10^{6}$ characters with a vocabulary of $65$
(TinyShakespeare \citep{karpathy2015unreasonable}): one of width $16$
($6{,}688$ parameters, $\dim\cG=264$), the same with a tied
unembedding and a final gain ($5{,}664$ parameters, $\dim\cG=144$),
and one of width $32$ ($22{,}592$ parameters, $\dim\cG=912$), with
Adam and with AdamW. At initialization, after one-tenth of training
(for width $16$) and at its end, we computed all singular values of
the differential of the last-position logits on four sets of inputs:
soft tokens, uniformly random sequences of hard tokens, random windows
of the text, and windows of the text chosen such that every character
occurs. The rank is the number of singular values above $10^{-13}$
times the largest, and we say it is resolved only if it is followed by
a gap of at least $10^{3}$.

\begin{figure}[htpb]
  \centering
  \includegraphics{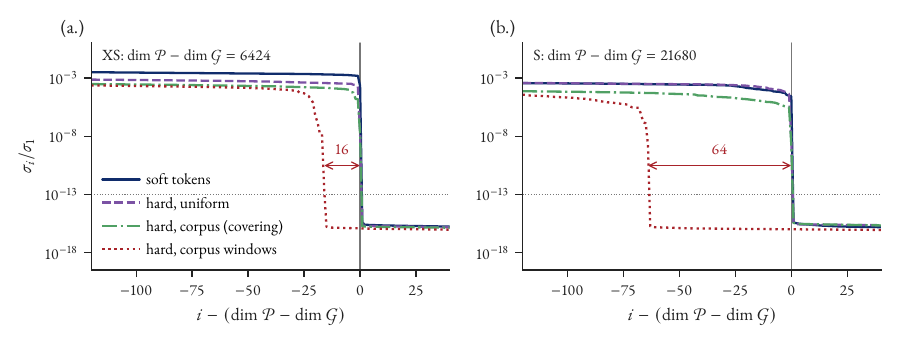}
  \caption{Singular values of the differential of $p\mapsto f_p$ at
  trained weights (end of training with Adam), around the index
  $\dim\cP-\dim\cG$, for a character-level decoder of width $16$
  \textup{(a.)} and of width $32$ \textup{(b.)}. On soft tokens, on
  uniformly random sequences of hard tokens, and on windows of the
  text in
  which every character occurs, the singular values drop by a factor
  of at least $10^{6}$ exactly at $\dim\cP-\dim\cG$. On random windows
  of the text the drop comes $d$ indices earlier for each character
  that occurs in no window: one character in \textup{(a.)}, two in
  \textup{(b.)}.}\label{fig:exp-spectrum}
\end{figure}

On soft tokens the rank equals $\dim\cP-\dim\cG$ in all $11$
measurements, with a gap of at least $4\cdot10^{9}$
(see Figure~\ref{fig:exp-spectrum}). Thus at these trained weights the
kernel of the differential is the tangent space of the orbit. The same
holds on hard tokens, for uniformly random sequences and for
windows of the text in which every character occurs ($22$ of $22$
measurements, with gaps of at least $5\cdot10^{6}$). On random windows
of the text the rank is smaller in $8$ of $11$ measurements, and in
each of these the deficit is exactly $d$ for every character that
occurs in no window ($16$ or $32$ for width $16$, and $64$ for width
$32$). These are the columns of $E$ of the absent characters, which no
model determines from such inputs. For the tied decoder there is no
deficit, as the embedding of an absent character is still read
through the unembedding.

We note that these measurements are local, and concern three small
decoders and one text. The results suggest that on sequences of hard
tokens in which every token occurs, the parameters are determined
infinitesimally exactly as on soft tokens, when the vocabulary is
larger than the width (for $v=d$ the kernel is larger, which is one
of the controls of Appendix~\ref{sec:numerics}). We have no theorem in
this direction (\S\ref{sec:future}), and it remains open. 

Finally, we remark that training moves these decoders toward the
boundary of \textup{(A2)}. The smallest margin among
\textup{(A1)--(A4)} at the end of training is that of \textup{(A2)} in
all five trained decoders, and it is between $3.8$ and $11$ times
smaller than at initialization
(Figure~\ref{fig:exp-conditioning}\textup{(c.)}). This is the
direction in which the released checkpoints of \S\ref{sec:exp-audit}
are found, several orders of magnitude further.

\section{Discussion}\label{sec:discussion}

\subsection{Scope}\label{sec:scope}

Our main result does not cover hard tokens (these are
sequences of vocabulary items rather than arbitrary
mixtures), biases, GELU, LayerNorm with mean subtraction, or
absolute positions. It is a statement of exact equality of
functions, and does not bound the distance between parameters
by the distance between functions. We also note that the
sublayers are
determined (see Theorem~\ref{thm:sublayers}\textup{(i)}),
but we have omitted in this paper the parameters of a
sublayer with given measures. The case $\eps = 0$ is not
covered by Theorem~\ref{thm:sublayers}\textup{(i)} itself,
and neither are the cases for contexts shorter than
$3d_k+1$, or decoders for which some block has no anchor
(see \S\ref{sec:noanchor}). 

\subsection{Open problems}\label{sec:open}
In light of the above discussion, we state the following as
open problems: 
\begin{openprob}[$\eps=0$ at non-generic points]\label{op:eps0}
Extend Theorem~\ref{thm:sublayers}\textup{(i)} to the case
of $\eps=0$. In this case, the
first-order term is read through $P_u$,
class sums are determined modulo $\R I$ and $q$ modulo maps $(w\tp
v)v$ (see Theorem~\ref{thm:first}), and the radial
parts enter at second order through the term $-\tfrac1d(u\tp G)P_uG$
of \eqref{eq:readout}. Conversely, prove
Theorem~\ref{thm:sublayers}\textup{(ii)} without counting, so that the
argument extends to wider second networks for all
$\eps$ and $n\ge3$.
\end{openprob}

\begin{openprob}[Short contexts]\label{op:short}
For $3\leq n\leq 3d_k$, a head of the second network can have a single
non-zero score matrix among the offsets it
uses. Then its partition function is a binomial, which is not prime
and can share factors with other
binomials. Treat these heads, or show by example that they enlarge
fibers.
\end{openprob}

\begin{openprob}[Decoders without anchors]\label{op:anchor}
Prove Theorem~\ref{thm:sublayers}\textup{(i)} for all decoders in
which no sublayer is identically zero. This
requires either the pair (neuron, neuron) at second order, where both
divisors lie in the same block of the
torus, or the third order of the expansion at infinity.
\end{openprob}

\begin{openprob}[Rank of the differential]\label{op:rank}
Prove that the kernel of the differential is the tangent space of the
fiber at every point satisfying \textup{(A1)--(A4)} (note
Corollary~\ref{cor:atomspace}(c) gives a dense open subset of them).
This is the infinitesimal version of Theorem~\ref{thm:main}.
\end{openprob}

\subsection{Further results and work in progress}\label{sec:future}

Several results that follow from the theorems of this paper,
or that are close to them, are left out of this version. We
record them here, with the status of the proofs. 

\paragraph{Fibers at non-generic points.}
\Cref{thm:sublayers}(i) determines the sublayers of a decoder at
points where \textup{(A2)--(A4)} fail, but we have not described the
parameters of a sublayer with given measures. We will add this to the
next revision of the paper. Under the assumptions of
\cref{thm:sublayers}(i), the fiber of the parameter map is the
$O(d)$-orbit of a product over the $2D$ sublayers, so a degeneration
in one sublayer enlarges one factor and leaves the others invariant.
By contrast, in a plain stack, a layer that collapses hides every
later layer \citep{konda2026identifiability}. Each factor is the set
of solutions of a matrix factorization problem. At \emph{tame} points,
where heads with the same attention pattern and neurons with the same
gate are otherwise in general position, the fiber is a manifold of
dimension
\[\dim\cG+\sum_{\text{blocks}}\Big[d\,d_v\sum_{\text{head classes}}(m-1)
  +\sum_{\text{gate classes}}(m^2-m)\Big],\]
where $m$ is the number of heads, respectively neurons, in a class. We
will also treat dead heads and neurons, neurons with opposite gates
and decoders narrower than their architecture, and give a point (two
neurons with one gate whose outputs are parallel) at which the kernel
of the differential is strictly larger than the tangent space of the
fiber, as for merging hidden units in feed-forward networks
\citep{fukumizu2000local,simsek2021geometry}. On one small
architecture the numerical rank of the differential equals the
predicted codimension at every planted point where the fiber is a
manifold. We have not computed the tangent cones of the space of
functions at these points.

\paragraph{The assumptions of Part I.}
Three restrictions of \cref{thm:sublayers}(i) are open problems
(\cref{sec:open}): the cases of $\eps=0$, contexts where $3\leq n\leq
3d_k$, and decoders in which some block has no anchor. For the last we
know of one failure of the conclusion, namely a block that computes
zero and can be exchanged with its neighbor, and we expect no other.
To prove this, one would need the pairs of two neurons at second order
or the third order of the expansion (\cref{sec:noanchor}). The fourth
open problem is infinitesimal. \Cref{cor:atomspace}(c) gives the rank
$\dim\cP-\dim\cG$ of the differential on a dense open subset of the
generic set, and every random point and every trained decoder we
measured had this rank, but we have no proof at every point satisfying
\textup{(A1)--(A4)}.

\paragraph{Learning coefficients.}
Where the fiber is a manifold of dimension $\varphi$ and the
differential has rank $\dim\cP-\varphi$, the squared loss against a
realizable target (for inputs with a density on soft tokens) is
non-degenerate transversally to the fiber. Its learning coefficient
\citep{watanabe2009algebraic} is $\tfrac12(\dim\cP-\varphi)$ with
multiplicity one. With \cref{cor:atomspace}(c) this is
$\tfrac12(\dim\cP-\dim\cG)$ on a dense open subset of parameters. We
have not computed it where the differential loses further rank, which
includes the points that matter for a target narrower than the model,
as a gate class there contains a reduced-rank regression (whose
coefficient is known \citep{aoyagi2005rrr}, coupled to gates that can
move apart). For text the relevant rank is the one on hard tokens,
which this paper does not determine.

\paragraph{Published shapes, invariants and conditioning.}
The formula for $\dim\cG$ can be evaluated from a configuration file.
Counting stored parameters, so that the gains of the normalization
layers are gauge as well, and reading probabilities, the orbit has
dimension $25{,}917{,}440$ for the shape of LLaMA-2-7B and
$13{,}342{,}720$ for that of Mistral-7B, which is $0.38\%$ and
$0.18\%$ of the parameters. Note that in both $8{,}386{,}560$ of these
dimensions are the rotation of the residual stream. Aligning two such
decoders is then a search over one orthogonal matrix for the whole
stream, an invertible matrix and a torus element for each key-value
group, a scaling for each neuron and the permutations, of which weight
matching by permutations \citep{ainsworth2023git} covers the last
(alignment beyond permutations is studied in
\citep{zhang2025rotation,theus2025glmc}). We also note that the atoms
modulo $O(d)$ are a complete invariant of the function at generic
points (\cref{cor:atomspace}(a)). A canonical form for comparing two
checkpoints, and invariants of single units that need no choice of
frame, such as the gate pre-activation of a neuron and a
frequency-resolved form of the scores of a head, will appear with the
applications.

Exact identifiability says nothing about conditioning, and this is
experimentally relevant. Condition (F) cuts the query-key symmetry of
a head from $GL_{d_k}$ down to a torus only through the angles that
the rotary planes turn over a context, so planes that turn little are
close to symmetric: at its full context of $8192$ positions, $8$ of
the $64$ planes of a LLaMA-3-8B head (whose base is $5\cdot10^{5}$)
turn less than $0.1$ radian. A quantitative theorem, bounding the
distance between two decoders as functions by the distance between
their gauge orbits and conversely, needs the singular values of the
differential, which are known only for plain single-head stacks
\citep{konda2026identifiability}.

\paragraph{Other architectures.}
We have not covered hard tokens, biases, GELU, LayerNorm with mean
subtraction and absolute positions. For GELU \citep{hendrycks2016gelu}
the obstruction is specific to the method, as $z\,\Phi(z)$ is not
rational in any exponential, so a GELU neuron has no divisor on the
torus and there is no residue to take. On hard tokens we have only the
numerical evidence of \S\ref{sec:exp-rank}. We also note that the
formalism of \cref{sec:formalism} gives a second proof, for softmax,
of the theorem of \citet{konda2026identifiability} on plain stacks.
Softmax stacks are also the subject of the concurrent work of
\citet{amarel2026identifiability}.

\paragraph{Applications and future work.}

Given the identifiability results of the paper, there are a
few compelling applications that are now possible: 
\begin{enumerate}[label=(\roman*.)]
  \item Comparing checkpoints by their atoms: after
    alignment over $\cG$, comparing checkpoints by atoms is
    possible such that differences in weights that only
    change gauge are not reported as changes. 
  \item Function properties versus parameterization
    artifacts: we can ask which internal quantities are
    properties of the function itself (every neuron with its
    gate pre-activation, the inner product on the residual
    stream, each rotary plane of a head, etc.) and which are
    artifacts of the parameterization (coordinates on the
    untied stream, coordinates inside a value space). This
    bears on mechanistic interpretability methods and the
    use of neurons and of learned dictionaries as units of
    analysis \citep{elhage2023privileged, arora2026neurons,
    dunefsky2024transcoders}. 
  \item We can also ask whether trained networks lie near
    the non-generic strata, which is an
    experimental question. 
\end{enumerate}

\bibliographystyle{plainnat}
\bibliography{main}

\newpage 

\appendix
\clearpage
\phantomsection
\addcontentsline{toc}{section}{Appendices}
\etocdepthtag.toc{appendices}
\begingroup
\etocsettagdepth{body}{none}
\etocsettagdepth{appendices}{subsection}
\etocsettocstyle{\section*{Appendices}}{}
\tableofcontents
\endgroup

\section{Algebra on the torus}\label{sec:formalism}
\input{appendix/A-torus.tex}

\section{The expansion at infinity and the first
order}\label{sec:first}
\input{appendix/B-first-order.tex}

\section{Second order}\label{sec:second}
\input{appendix/C-second-order.tex}

\section{Proof of Part I}\label{sec:proof}
\thmsublayers*
\input{appendix/D-part-one.tex}

\subsection{Without anchors}\label{sec:noanchor}
\input{appendix/D-without-anchors.tex}

\section{Part II at generic points}\label{sec:generic}

\input{appendix/E-part-two.tex}

\section{Full Experiments}\label{sec:numerics}
\input{appendix/F-experiments.tex}

\end{document}

%% file: tab-2.tex
\begin{table}[t]\centering\small
\begin{tabularx}{\linewidth}{@{}l>{\raggedright\arraybackslash}p{0.30\linewidth}Y>{$}l<{$}@{}}
\toprule
 & Transformation & Acts on & \text{Dimension} \\
\midrule
(g1) & $A\in\cC^{\times}\cong(\C^{\times})^{d_k/2}$, one per key-value group of each block
     & $Q_h\mapsto Q_hA\tp$ for the heads of the group, and $K_g\mapsto K_gA^{-1}$
     & DG\,d_k \\[3pt]
     & $B\in GL_{d_v}(\R)$, one per key-value group of each block
     & $P_g\mapsto BP_g$ and $O_h\mapsto O_hB^{-1}$
     & DG\,d_v^{2} \\[3pt]
(g2) & $\lambda\in\R^{\times}$, one per neuron
     & $\ell_j\mapsto\lambda\ell_j$ and $c_j\mapsto\lambda^{-1}c_j$
     & DJ \\[3pt]
(g3) & Permutations of the neurons, of the key-value groups, and of the heads inside a group, in each block
     & The labels of the atoms
     & 0 \\[3pt]
(g4) & $R\in O(d)$, on the residual stream
     & $E\mapsto RE$, $Q,K,O\mapsto RQ,RK,RO$, $P\mapsto PR\tp$, $g_j,\ell_j,c_j\mapsto Rg_j,R\ell_j,Rc_j$, and $L\mapsto LR\tp$
     & \tbinom{d}{2} \\[3pt]
(g5) & $c\in\R^{d}$, only if the outputs are probabilities and $L$ is untied
     & $L\mapsto L+\one c\tp$
     & d \\[3pt]
(g6) & $\alpha>0$, only if $\eps=0$ and $L$ is untied
     & $E,O_h,c_j\mapsto\alpha E,\alpha O_h,\alpha c_j$
     & 1 \\
\midrule
\multicolumn{4}{@{}l@{}}{For $\eps>0$:\quad
  $\dim\cG=D\big(G(d_k+d_v^{2})+J\big)+\tbinom{d}{2}+[\text{probabilities}]\,d$.} \\
\bottomrule
\end{tabularx}
\caption{The gauge group $\cG$ (\S\ref{sec:gauge}), in which each
transformation preserves $f_p$. The transformations (g1)--(g3) leave
every atom unchanged as a function. Note the isomorphism in (g1) uses
condition~(F), that $A$ multiplies each rotary plane by a non-zero
complex number. The dimension column is the real dimension summed over
the decoder, and the permutations (g3) form a finite group.}\label{tab:gauge}
\end{table}

%% file: appendix/A-torus.tex
We note that every statement of Section~\ref{sec:results} is an
identity between functions built from exponentials of attention scores
and of gate pre-activations. In this appendix, we set up the algebra
in
which we study such identities. Our arguments only use it for
normalized tokens, but we additionally include plain tokens (the
setting of \citet{konda2026identifiability}), as the statements and
their proofs are the same.

\subsection{Exponentials of regular functions}
Let $Y$ be a smooth irreducible complex affine variety. We denote its
ring of regular functions by $\mathcal O(Y)$, its function field by
$K=\C(Y)$, and the field of meromorphic functions on the complex
manifold $Y$ by $\cM(Y)$. Note that for $\lambda\in\mathcal O(Y)$, the
function $e^\lambda$ is holomorphic on $Y$.

\begin{lemma}[Independence of exponentials]\label{lem:ft}
We have the following:
\begin{enumerate}[label=\textup{(\alph*)}]
\item Suppose $\mu\in\mathcal O(Y)$ and $e^\mu\in K$. Then $\mu$ is
constant.
\item Suppose $\lambda_1,\dots,\lambda_m\in\mathcal O(Y)$, and that no
difference $\lambda_i-\lambda_j$, $i\neq j$, is constant. Then
$e^{\lambda_1},\dots,e^{\lambda_m}$ are linearly independent over $K$.
\end{enumerate}
\end{lemma}
\begin{proof}
(a) Let $r=e^\mu$, which by assumption is a rational function. Note
that $r$ is locally bounded on the smooth variety $Y$, and thus it is
regular. Now consider an irreducible curve $C\subset Y$, and let $\bar
C$ be the smooth projective model of $C$. Then $\mu|_C$ is a rational
function on $\bar C$, with poles only at the finitely many points over
infinity. Suppose that $\mu|_C$ is not constant. Then it has a pole at
such a point $x$, which implies that $e^{\mu}$ has an essential
singularity at $x$. However $r|_C$ is meromorphic at $x$, which is a
contradiction. Thus $\mu$ is constant on every irreducible curve in
$Y$, and since any two points of $Y$ lie on one irreducible curve
\citep{mumford1970abelian}, we have that $\mu$ is constant.

(b) Suppose for contradiction that there is a relation
$\sum_ib_ie^{\lambda_i}=0$ with all $b_i\in K^\times$, and take one
with $m\geq2$ minimal. Dividing by $b_1e^{\lambda_1}$, we have
\[1+\sum_{i\geq2}c_ie^{\mu_i}=0,\qquad\mu_i=\lambda_i-\lambda_1 .\]
We now apply a derivation $\partial$ of $K$ (that is, a rational
vector field on $Y$), which gives
\[\sum_{i\geq2}(\partial c_i+c_i\,\partial\mu_i)e^{\mu_i}=0 .\]
Note that this relation is shorter, so by the minimality of $m$ each
coefficient vanishes. In other words, $\partial(c_ie^{\mu_i})=0$ for
every $\partial$, which implies that $c_ie^{\mu_i}$ is a non-zero
constant. Then $e^{\mu_i}\in K$, and $\mu_i$ is constant by (a), which
contradicts our assumption.
\end{proof}
We remark that part (b) is the elementary case of the theorem of
\citet{ax1971schanuel}, and that we do not require anything deeper.

\begin{corollary}[The torus]\label{cor:torus}
Let $\Lambda\subset\mathcal O(Y)$ be a finitely generated subgroup
with $\Lambda\cap\C=0$. Then $\Lambda$ is free, and the homomorphism
of
$K$-algebras from the group algebra
\[K[\Lambda]\longrightarrow\cM(Y),\qquad\chi_\lambda\longmapsto
e^\lambda,\]
is injective. In particular, it extends to the field
$K(\Lambda)=\Frac K[\Lambda]$. The ring $K[\Lambda]$ is a ring of
Laurent polynomials over a field: thus it is a unique factorization
domain, and its units are the monomials $\kappa\chi_\lambda$,
$\kappa\in K^\times$.
\end{corollary}
\begin{proof}
Note that $\Lambda$ is torsion-free, as $\mathcal O(Y)$ is a
$\C$-vector space, and thus $\Lambda$ is free. Distinct elements of
$\Lambda$ differ by a non-constant function, so by
Lemma~\ref{lem:ft}(b) the images of the $\chi_\lambda$ are linearly
independent over $K$. This is exactly injectivity.
\end{proof}
Geometrically, $T_\Lambda=\operatorname{Spec}K[\Lambda]$ is a torus
over $K$, and the content of the corollary is that the point of
$T_\Lambda$ defined by the functions $e^\lambda$ is generic. In
particular, any identity between rational expressions in exponentials
of elements of $\Lambda$ (with coefficients in $K$) is an identity in
$K(\Lambda)$, which we can study by factoring Laurent polynomials.

\subsection{Tokens, scores and blocks}\label{sec:blocks}
We define the \emph{token variety} $\cT$ as either the affine space
$\mathbb A^d$ (which we refer to as \emph{plain tokens}), or the
quadric
\[\Qc=\{x\in\C^d:x\tp x=d\}\]
with $d\geq2$ (which we refer to as \emph{normalized tokens}). Note
that the latter is the complexification of the sphere
$\Sph=\{x\in\R^d:|x|^2=d\}$. Let $Y=\cT^n$, with coordinates
$X=(x_1,\dots,x_n)$, and let $K=\C(Y)$. The real points
$\R^{d\times n}$ (respectively $\Sph^n$) form a totally real
submanifold of full dimension in the connected manifold $Y$. Thus a
meromorphic function on $Y$ that vanishes on them vanishes
identically.

We note that three kinds of exponents occur in attention networks:
gate pre-activations $g\tp x_a$, scores between different positions
$x_a\tp Mx_c$ with $a\neq c$, and self-scores $x_a\tp Mx_a$. We write
a
self-score as $x_a\tp Sx_a+\tau$. For plain tokens, $S=\sym M$ and
$\tau=0$. For normalized tokens (on which $x\tp x=d$), we put
$S=\sym M-\tfrac1d\tr(M)I$ and $\tau=\tr M$. We now fix finitely many
gates and score matrices (in our arguments, these are those of the
networks being compared), and collect the exponents into groups, one
for each kind and each set of positions:
\begin{align*}
\Lneu{a}&=\Z\text{-span of the functions }g\tp x_a,\\
\Latt{a,c}=\Latt{c,a}&=\Z\text{-span of the functions }x_a\tp
Mx_c\text{ and }x_c\tp Mx_a\qquad(a\neq c),\\
\Latt{a,a}&=\Z\text{-span of the functions }x_a\tp Sx_a .
\end{align*}
We say these groups are the \emph{blocks} of
\[\Lambda:=\sum_a\Lneu{a}+\sum_{a\leq c}\Latt{a,c}.\]

\begin{figure}[htpb]
  \centering
  \includegraphics{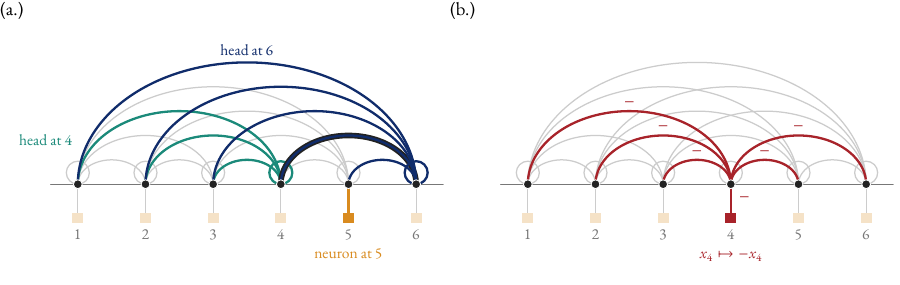}
  \caption{The blocks of the torus for six positions: an arc for each
  pair of positions, a loop for each self-score, and a stub for the
  gates at each position. \textup{(a.)} A head uses the arcs and the
  loop at its position, and heads at different positions share no
  block.
  \textup{(b.)} Changing the sign of one token changes the sign of
  exactly the blocks that touch it, which is why the blocks are
  independent.}\label{fig:blockgraph}
\end{figure}

\begin{lemma}[Blocks are independent]\label{lem:blocks}
The sum defining $\Lambda$ is direct, and $\Lambda\cap\C=0$.
Additionally, a function $g\tp x_a$, $x_a\tp Mx_c$ with $a\neq c$, or
$x_a\tp Sx_a$ with $S$ symmetric \textup{(}and traceless if\/
$\cT=\Qc$\textup{)} vanishes on $Y$ only if $g=0$, $M=0$, $S=0$
respectively.
\end{lemma}
\begin{proof}
Consider the action of the group $\{\pm1\}^n$ on $Y$ by changing the
signs of the $x_a$. We note the following:
\begin{itemize}
\item a function in $\Lneu{a}$ is odd in $x_a$ and even in the other
variables,
\item a function in $\Latt{a,c}$, $a\neq c$, is odd in $x_a$ and in
$x_c$, and
\item a function in $\Latt{a,a}$ is even in all variables and only
depends on $x_a$.
\end{itemize}
Now consider a relation $\sum_B\lambda_B=\text{const}$, with
$\lambda_B$ in the block $B$. Each isotypic component of this relation
vanishes, so we have that $\lambda_B=0$ for the odd blocks, and that
$\sum_a\lambda_{(a,a)}$ is constant. Since the summands depend on
different variables, each of them is constant. However a quadratic
form $x\tp Sx$ that is constant on $\cT$ is zero when
$\cT=\mathbb A^d$, and has $S\in\C I$ when $\cT=\Qc$. The last
statement follows as $\cT$ spans $\C^d$.
\end{proof}
Thus $K[\Lambda]$ is the tensor product over $K$ of the Laurent rings
of the blocks. In other words, exponentials that belong to different
pairs of positions, or to a neuron and a head at the same position,
are independent variables (see Figure~\ref{fig:blockgraph}). This is
the reason different positions (and
likewise heads and neurons) never interfere in our arguments.

\subsection{Partition functions and their
divisors}\label{sec:partition}
\begin{definition}[Score systems]\label{def:scoresystem}
We define a \emph{score system at position $a$} as a set $C\ni a$ of
positions (the positions a head can see from $a$), together with a
matrix $M_c$ for each $c\in C$. We define its \emph{partition
function} and \emph{numerator} as
\[Z=\sum_{c\in C}e(c)\in K[\Lambda],\qquad N=\sum_{c\in C}e(c)\,x_c\in
K[\Lambda]^d,\qquad
e(c)=\exp\!\big(x_a\tp M_cx_c\big),\]
respectively. A head with this score system and value map $V$ returns
$V\,N/Z$ at position $a$. We say the score system is
\emph{non-degenerate} if at least two of the matrices $M_c$, $c\neq
a$,
are non-zero.
\end{definition}
Here, $e(c)$ is the monomial $\chi_\lambda$ of
$\lambda=x_a\tp M_cx_c\in\Latt{a,c}$ for $c\neq a$, and
$e(a)=e^{\tau}\chi_\lambda$ with $\lambda=x_a\tp Sx_a\in\Latt{a,a}$.
For a plain attention layer, $C$ is all positions and $M_c=M$
\citep{konda2026identifiability}. For a causal layer with rotary
positions, $C=\{c\leq a\}$ and $M_c$ depends on $c-a$
(\S\ref{sec:decoder}). We note that $Z$ is the partition function of
the Gibbs distribution that the head places on the positions in $C$.
Then $N/Z$ is the expectation of the token under this distribution,
which is the derivative of $\log Z$ in the direction that multiplies
$e(c)$ by $x_c$.

A gated neuron has the same shape. Indeed, we have
$\silu(z)=z/(1+e^{-z})=z\,\tfrac{d}{dz}\log(1+e^z)$, so a neuron with
gate $g$ at position $a$ has
\[Z=1+\chi_{\gamma},\quad\gamma=g\tp x_a\in\Lneu{a},\qquad
\silu(g\tp x_a)=(g\tp x_a)\Big(1-\frac1{Z}\Big).\]
\begin{definition}\label{def:ly}
We define the \emph{divisor} of a head or neuron at position $a$ as
the zero divisor of its partition function on the torus $T_\Lambda$.
In analogy with the zeros of partition functions in statistical
mechanics \citep{leeyang1952}, we call it the \emph{Lee--Yang
divisor}.
\end{definition}
Note that heads and neurons have at most simple poles along their
divisors, and no other poles. Our arguments read off coefficients
along these divisors, so we require a criterion of when a divisor is
prime, and when two divisors coincide.

We say that a non-zero element of a Laurent ring $k[\Lambda]$ is
\emph{block-diagonal} if it has the form
$\sum_{t}\kappa_t\chi_{\mu_t}$ with non-zero coefficients
$\kappa_t\in k$, where the exponents $\mu_t$ are pairwise different,
each non-zero $\mu_t$ lies in a single block, and no two of them lie
in
the same block. Note that every partition function is block-diagonal
after collecting its constant terms.

\begin{proposition}[Lee--Yang primes]\label{prop:primes}
Let $k$ be any field of characteristic zero, and let $\Lambda$ be a
direct sum of blocks. In $k[\Lambda]$, we have the following:
\begin{enumerate}[label=\textup{(\alph*)}]
\item A block-diagonal element with at least three terms is prime.
\item Suppose $Z$ and $Z'$ are block-diagonal, $Z$ has at least three
terms, and $Z$ divides $Z'$. Then $Z'=\kappa Z$ with
$\kappa\in k^\times$.
\item Fix $\gamma\neq0$ in a block, and write $\gamma=m\psi$ with
$\psi$
primitive in $\Lambda$ and $m\geq1$. Suppose additionally that
$k\supseteq\C$. Then $\fp_\gamma:=\chi_\psi-e^{\ii\pi/m}$ is prime, it
divides $1+\chi_\gamma$ exactly once, and for $\gamma'\in\Lambda$ it
divides $1+\chi_{\gamma'}$ if and only if $\gamma'$ is an odd integer
multiple of $\gamma$.
\end{enumerate}
\end{proposition}
\begin{proof}
(a) We write each non-zero exponent as $\mu_t=m_t\psi_t$, with
$\psi_t$
primitive in its block and $m_t\geq1$. The $\psi_t$ belong to
different
direct summands, so they are part of a basis of $\Lambda$. Thus, with
$x_t=\chi_{\psi_t}$, the element is a polynomial
\[f=\kappa_0+\sum_{t=1}^r\kappa_tx_t^{m_t}\]
in independent variables, with $\kappa_t\neq0$ for $t\geq1$, and
either
$r\geq3$, or $r=2$ and $\kappa_0\neq0$. We consider
$f=\kappa_1x_1^{m_1}+h$ as a polynomial in $x_1$ over
$A=k[x_2,\dots,x_r]$, where
\[h=\kappa_0+\sum_{t\geq2}\kappa_tx_t^{m_t}\]
is not a unit.

We first claim that $h$ is squarefree. To see this, suppose that $\pi$
is a prime with $\pi^2\mid h$. Then $\pi$ divides
$\partial h/\partial x_2=m_2\kappa_2x_2^{m_2-1}$, so $\pi=x_2$ up to a
unit. But then we have
\[h(x_2=0)=\kappa_0+\sum_{t\geq3}\kappa_tx_t^{m_t}=0,\]
which is excluded. This proves the claim.

Now choose a prime $\pi\mid h$. By Eisenstein's criterion at $\pi$,
$f$ is irreducible in $A[x_1]$. An irreducible polynomial with more
than one term is not associated to a variable, so it remains prime in
the Laurent ring.

(b) Recall that Newton polytopes add under multiplication. The
exponents of a block-diagonal element with $r+1$ terms are affinely
independent, so its polytope is a simplex of dimension $r$. Suppose
$Z'=Zq$. Then $\Newt(Z')$ contains a translate of $\Newt(Z)$, and thus
has dimension at least two. This implies $Z'$ has at least three
terms, and it is prime by (a). Thus $q=\kappa\chi_\mu$ is a unit, and
we have that $\supp Z'=\mu+\supp Z$.

Now suppose for contradiction that $\mu\neq0$. Every element of
$\mu+\supp Z$ must be zero or lie in a single block. We consider three
cases:
\begin{itemize}
\item Suppose $\mu$ lies in a single block $B$. This forces each
exponent of $Z$ to be zero or to lie in $B$, which allows at most two
terms.
\item Suppose $\mu$ has non-zero components in exactly two blocks.
Then each exponent of $Z$ must cancel one of the two components,
which again allows at most two terms.
\item Suppose $\mu$ has three or more non-zero components. Then no
exponent of $Z$ qualifies.
\end{itemize}
Each case contradicts the fact that $Z$ has at least three terms, so
$\mu=0$.

(c) We extend $\psi$ to a basis of $\Lambda$, and put $x=\chi_\psi$
and $\zeta=e^{\ii\pi/m}$. Then the element $x-\zeta$ is prime, and
$1+x^m$ has the simple root $\zeta$. The Laurent monomial
$\chi_{\gamma'}$ becomes $-1$ after the substitution $x=\zeta$ only if
it involves no other variable (that is, $\gamma'=b\psi$), and
additionally $\zeta^b=e^{\ii\pi b/m}=-1$. This holds exactly when
$b/m$ is an odd integer.
\end{proof}

\begin{figure}[htpb]
  \centering
  \includegraphics{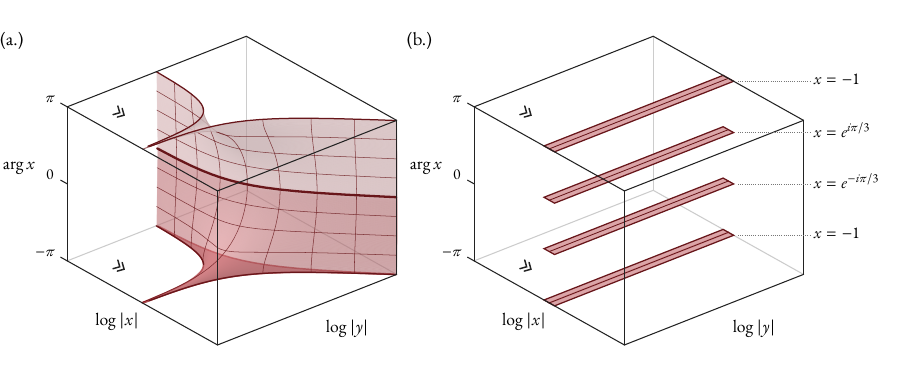}
  \caption{Two divisors in the coordinates $(\log|x|,\log|y|,\arg x)$,
  where the top and bottom faces are identified. \textup{(a.)}
  $1+x+y=0$, the divisor of a head that sees three positions. Its two
  sheets meet along the dark curve, and along the top and bottom
  faces: one connected surface, and the polynomial is prime.
  \textup{(b.)} $1+x^3=0$: three pieces, one for each prime
  factor.}\label{fig:prime}
\end{figure}

\begin{corollary}[Partition functions of heads]\label{cor:headprime}
Let $(M_c)_{c\in C}$ be a non-degenerate score system at position $a$.
Then its partition function $Z$ is prime in $k[\Lambda]$ for every
field $k\supseteq K$. Additionally, suppose $(M'_c)_{c\in C}$ is a
score system at $a$ on the same set of positions, and that $Z$
divides its partition function $Z'$. Then $Z'=Z$, and
\[M'_c=M_c\ \ (c\in C,\ c\neq a),\qquad\sym M'_a=\sym M_a,\qquad
N'=N.\]
\end{corollary}
\begin{proof}
We note the following about the terms of $Z$. The terms $e(c)$ with
$c\neq a$ and $M_c\neq0$ are monomials in different blocks, and the
terms with $M_c=0$ are equal to $1$. Additionally, $e(a)$ is a
monomial in a further block, or a positive constant. Thus $Z$ is
block-diagonal with at least three terms, and it is prime by
Proposition~\ref{prop:primes}(a).

Now suppose $Z$ divides $Z'$. By Proposition~\ref{prop:primes}(b), we
have that $Z'=\kappa Z$, and $\kappa=1$ as both have coefficient $1$
on a monomial $e(c)$ with $c\neq a$. Comparing the monomials of each
block $\Latt{a,c}$ gives $x_a\tp M'_cx_c=x_a\tp M_cx_c$, and thus
$M'_c=M_c$ by Lemma~\ref{lem:blocks} (this also holds when both
vanish). What remains on each side is $e(a)$ plus the same number of
terms equal to $1$, so $e'(a)=e(a)$. In other words, the quadratic
forms of $M'_a$ and $M_a$ agree on $\cT$ up to an additive constant in
$2\pi\ii\Z$, and this constant is zero as both are real on real
points. Thus all terms agree, which implies the numerators agree.
\end{proof}
Now suppose that only one $M_c$ with $c\neq a$ is non-zero (in
particular, this is the case if the head sees two positions). Then the
partition function is a unit times a binomial $1+\kappa\chi_\mu$. In
general a binomial is not prime, and it is associated to the binomial
of the opposite scores. \emph{The requirement that a head must see at
least three positions, which recurs in our arguments, is exactly the
threshold at which its divisor becomes prime} (see
Figure~\ref{fig:prime}). For a neuron the
partition function is always a binomial, and
Proposition~\ref{prop:primes}(c) describes its primes. Note that
$1+\chi_\gamma$ and
$1+\chi_{-\gamma}=\chi_{-\gamma}(1+\chi_\gamma)$ are associated, which
is the source of the sign classes of gates, and additionally that
gates that are odd multiples of one another share the prime
$\fp_\gamma$ of the shortest one.

\subsection{Residues}
Let $R$ be a unique factorization domain with fraction field $F$, and
let $\pi\in R$ be a prime element with valuation $v_\pi$ and residue
field $\kappa(\pi)=\Frac(R/\pi)$. For $f\in F$ with $v_\pi(f)\geq-k$,
we
define
\[\res^k_\pi f=\big(\pi^kf\bmod\pi\big)\in\kappa(\pi).\]
We note that it has the following three properties: it is additive in
$f$, it satisfies $\res^k_\pi(gf)=\bar g\,\res^k_\pi f$ when
$v_\pi(g)\geq0$, and $\res^k_\pi f\neq0$ exactly when $v_\pi(f)=-k$.
We
write $\res_\pi=\res^1_\pi$. These three properties are all that we
require.

\begin{lemma}[Residue fields are again coefficient
fields]\label{lem:scalars}
Let $\Lambda=\Lambda'\oplus\Lambda''$, and let $\pi\in K[\Lambda']$ be
prime. Then $\pi$ is prime in $K[\Lambda]$, and with
$K_\pi=\Frac(K[\Lambda']/\pi)$ we have inclusions
\[K\subset K_\pi,\qquad K_\pi[\Lambda'']\subset\kappa(\pi)=\Frac
K_\pi[\Lambda''].\]
\end{lemma}
\begin{proof}
We have that $K[\Lambda]/\pi=(K[\Lambda']/\pi)[\Lambda'']$, which is a
Laurent ring over a domain.
\end{proof}
Thus after taking a residue along a divisor that involves some of the
blocks, what remains is a Laurent ring in the other blocks over a
larger field of characteristic zero. In particular, statements about
primes that hold over every such field can then be applied again. This
is the mechanism behind the iterated residue in
Appendix~\ref{sec:second}.

\begin{lemma}[Numerators]\label{lem:numerator}
Let $Z=\sum_{c\in C}e(c)$ be the partition function of a score system
at position $a$, let $k\supseteq K$ be a field, and let $w_c\in k$ for
$c\in C$. Suppose $Z$ divides $\sum_{c\in C}e(c)\,w_c$ in
$k[\Lambda]$. Then $w_c$ has the same value for all $c\neq a$ with
$M_c\neq0$.
\end{lemma}
\begin{proof}
Let $F=\sum_ce(c)w_c=qZ$, and first suppose that $F\neq0$. The
exponents of $F$ are among those of $Z$, so
$\Newt(F)\subseteq\Newt(Z)$. On the other hand, we have that
$\Newt(F)=\Newt(q)+\Newt(Z)$. Thus $\Newt(q)$ is a point $\mu$ with
$\mu+\Newt(Z)\subseteq\Newt(Z)$, which implies $\mu=0$ and $q\in k$.
Now each monomial $e(c)$ with $c\neq a$ and $M_c\neq0$ occurs once on
each side of $F=qZ$, and comparing coefficients gives $w_c=q$. When
$F=0$, the same comparison gives $w_c=0$.
\end{proof}
We use the lemma as follows. Suppose the score system is
non-degenerate, so that there are two positions $c\neq c'$ other than
$a$ with $M_c,M_{c'}\neq0$. Let $A$ be a matrix with entries in $K$
that only depend on the query token $x_a$, and suppose that $Z$
divides every coordinate of\/ $AN=\sum_ce(c)\,Ax_c$ in $k[\Lambda]$.
Then by the lemma we have that $Ax_c=Ax_{c'}$ in $k$, and thus in
$K$. In particular $Ax_c$ does not depend on $x_c$, so $A=0$, as a
linear form that is constant on $\cT$ vanishes. In other words,
\emph{the numerator of a head is not divisible by its partition
function, even after multiplication by a matrix.}

%% file: appendix/B-first-order.tex
In this appendix, we first expand the decoder at inputs of large norm
(\S\ref{sec:expansion}). The first-order term of this expansion, read
through the unembedding, is the tangential part $P_{u_n}G_\theta(U)_n$
of the sum of all atoms at the last position. When $\eps>0$, the
argument in Appendix~\ref{sec:proof} additionally has the sum
$G_\theta(U)_n$ itself. We then recover from it what a sum of atoms
can show: specifically, for each attention pattern and each gate, the
sum of the atoms that have it. This consists of the first residue
theorem in its two forms (with and without the projection), the
description of a sublayer by its measures, and the consequence for
generic stacks. We state all results for arbitrary real combinations
of atoms, so that they apply to the difference of two decoders.

\subsection{The expansion at infinity}\label{sec:expansion}
In the case of a plain stack, every layer is trivial on consensus
inputs, and \citet{konda2026identifiability} expands around them. In a
decoder each sublayer reads the stream only through $N_\eps$ and adds
a bounded vector to it. Thus when the input is large, the normalized
stream barely moves from sublayer to sublayer. In other words, the
sublayers are trivial at infinity, and we can expand the network in
the inverse of the input norm.

Consider a sequence $U\in\Sph^n$ and an atom $\alpha$. We write
$\alpha(U)$ for the sequence of its outputs (\S\ref{sec:decoder}), and
$D\alpha(U)[\Delta]$ for the derivative of that formula, as a function
on $(\R^d)^n$, in the direction $\Delta$. We additionally write
$P_U\Delta=(P_{u_1}\delta_1,\dots,P_{u_n}\delta_n)$, and we let
$s(\alpha)\in\{1,\dots,2D\}$ be the sublayer of the atom $\alpha$.

\begin{proposition}[Expansion]\label{prop:expansion}
Let $U\in\Sph^n$ and $t=1/\rho$. Then the output $X^{(D)}$ of the
stack on the input $\rho U$ is real-analytic in $t$ near $t=0$, and we
have that
\begin{equation}\label{eq:expansion}
X^{(D)}(\rho U)=\rho\,U+G_\theta(U)+t\,C_\theta(U)+O(t^2),\qquad
G_\theta=\sum_{\alpha}\alpha,\qquad
C_\theta=\sum_{s(\alpha)<s(\beta)}D\beta\,[P_U\alpha].
\end{equation}
Additionally, with $u=u_n$, $G=G_\theta(U)_n$, $C=C_\theta(U)_n$ and
$q_u(G)=-\tfrac1d(u\tp G)\,P_uG-\tfrac1{2d}|P_uG|^2u$, we have that
\begin{equation}\label{eq:readout}
N_\eps\big(x^{(D)}_n\big)=u+t\,P_uG+t^2\big(P_uC+q_u(G)-\tfrac\eps2\,u
  \big)+O(t^3).
\end{equation}
\end{proposition}
\begin{proof}
For $a\in\R^d$, we have that
\[N_\eps(\rho u+a)=(u+ta)\big(|u+ta|^2/d+\eps t^2\big)^{-1/2}.\]
This is analytic in $(t,a)$ near $t=0$, and it equals
$u+t\,P_ua+O(t^2)$. Note that the parameter $\eps$ only enters at
order $t^2$.

Now let $f_r=\sum_{s(\alpha)=r}\alpha$ be the $r$-th sublayer. We show
by induction on $r$ that the stream after $r$ sublayers is
$\rho U+A_r$, where $A_r$ is analytic in $t$ and
\[A_r=\sum_{r'\leq r}f_{r'}(U)+O(t).\]
Indeed, by the expansion of $N_\eps$ above, sublayer $r+1$ adds
\[f_{r+1}\big(N_\eps(\rho
U+A_r)\big)=f_{r+1}(U)+t\,Df_{r+1}(U)[P_UA_r]+O(t^2).\]
Summing over $r$ gives \eqref{eq:expansion}. For \eqref{eq:readout},
we put $a=G+tC+O(t^2)$ in
\[N_\eps(\rho u+a)=(u+ta)(1+x)^{-1/2},\qquad x=\tfrac{2t}{d}u\tp
a+t^2\big(|a|^2/d+\eps\big),\]
and collect the terms of order $t^2$.
\end{proof}
We note that the depth is invisible to the first-order term: at
leading order, all atoms of the stack act in parallel on the same
normalized input. The order of the sublayers only appears at second
order, as the set of ordered pairs
$\{(\alpha,\beta):s(\alpha)<s(\beta)\}$. This is the structure of a
time-ordered product $\prod_r(\mathrm{id}+t f_r)$, and it is the only
place where depth enters the argument.

We additionally note that the causal mask is invisible in
$G_\theta(U)_n$, as the last position sees every position. It is
visible in $C_\theta(U)_n$, through the values $\alpha(U)_c$ at
earlier positions $c<n$.

\paragraph{Notation on the torus.} In
Appendices~\ref{sec:first}--\ref{sec:generic}, the tokens are
normalized. Thus the token variety is $\Qc$ with $d\geq3$, the
coordinates on $\Qc^n$ are $U=(u_1,\dots,u_n)$, $K=\C(\Qc^n)$, and
$\Lambda$ is built as in \S\ref{sec:blocks} from the gates and score
matrices of the decoders being compared. For a head $h$ and a position
$a$, we write $e_h(a,c)$, $Z_{h,a}$ and $N_{h,a}$ for the terms, the
partition function and the numerator of its score system at $a$
respectively, so that
\[\mathrm{head}_h(U)_a=V_hN_{h,a}/Z_{h,a}.\]
This score system is non-degenerate as soon as two of the matrices
$M_h^{(\delta)}$, $-(a-1)\leq\delta\leq-1$, are non-zero. Under
\textup{(A2)} all of them are non-zero, and $Z_{h,a}$ is prime for
$a\geq3$ (Corollary~\ref{cor:headprime}). Without \textup{(A2)},
Lemma~\ref{lem:long} gives the same for every attentive head at the
positions $a\geq2d_k+1$. For a neuron $j$, the partition function at
$a$ is $1+\chi_\gamma$ with $\gamma=g_j\tp u_a\in\Lneu{a}$.

\subsection{Score functions in long contexts}
For a score function $s$ and a position $a$, we write $Z_{s,a}$ and
$N_{s,a}$ for the partition function and the numerator of the score
system $(M_s^{(c-a)})_{c\leq a}$ at $a$. For a head $h$ with score
function $s$, these are $Z_{h,a}$ and $N_{h,a}$.
\begin{lemma}[Score functions and long contexts]\label{lem:long}
We have the following:
\begin{enumerate}[label=\textup{(\alph*)}]
\item If two score functions agree at $d_k$ consecutive offsets, then
they are equal. In particular, an attentive score function is non-zero
at one of any $d_k$ consecutive offsets.
\item A head is uniform if and only if for every $i$, either the two
columns of\/ $Q$ of the $i$-th plane vanish or those of\/ $K$ do. Two
heads $h,h'$ of one group $g$ have the same score function if and only
if for every $i$, either the $i$-th plane of\/ $K_g$ vanishes or the
$i$-th planes of\/ $Q_h$ and $Q_{h'}$ are equal.
\item Let $a\geq2d_k+1$, and let $s$ be attentive. Then
$M_s^{(c-a)}\neq0$ for at least two positions $c<a$, and for at least
three if $a\geq3d_k+1$. Additionally, the partition function $Z_{s,a}$
is prime in $k[\Lambda]$ for every field $k\supseteq K$, and it
divides $Z_{s',a}$ for a score function $s'$ only if $s'=s$.
\end{enumerate}
\end{lemma}
\begin{proof}
(a) By \eqref{eq:score}, every entry of $\delta\mapsto M^{(\delta)}$
is a combination of the $d_k$ geometric sequences
$e^{\pm\ii\delta\omega_i}$, and their ratios are pairwise different by
\textup{(F)}. By a Vandermonde determinant, such a combination
vanishes at $d_k$ consecutive integers only if all of its coefficients
vanish. We apply this to the difference of the two score functions.

(b) Note that $s=0$ means $\Xi_i=q_ik_i^{*}=0$ for all $i$, and the
complex vector $q_i$ or $k_i$ vanishes exactly when the two real
columns do. The second statement is the identity
$q_{h,i}k_{g,i}^{*}=q_{h',i}k_{g,i}^{*}$ for all $i$.

(c) The offsets $c-a$ with $c<a$ are $a-1\geq2d_k$ consecutive
integers. Thus by (a) at least two of the matrices are non-zero, and
at
least three if $a-1\geq3d_k$. Then primality is
Corollary~\ref{cor:headprime}. Now suppose that $Z_{s,a}$ divides
$Z_{s',a}$. By the same corollary, we have that
$M_{s'}^{(c-a)}=M_s^{(c-a)}$ for all $c<a$, and thus $s'=s$ by (a).
\end{proof}
Thus in a long context a head is either uniform, or it has a prime
divisor at every late position, and this divisor determines the score
function. This is the only way the length of the context enters
Theorem~\ref{thm:sublayers}\textup{(i)}. Under \textup{(A2)} we do not
require such a length: all score matrices of a head are non-zero, and
by Lemma~\ref{lem:realization} two of them determine its score
function.

\subsection{The first residue theorem}
\begin{figure}[htpb]
  \centering
  \includegraphics{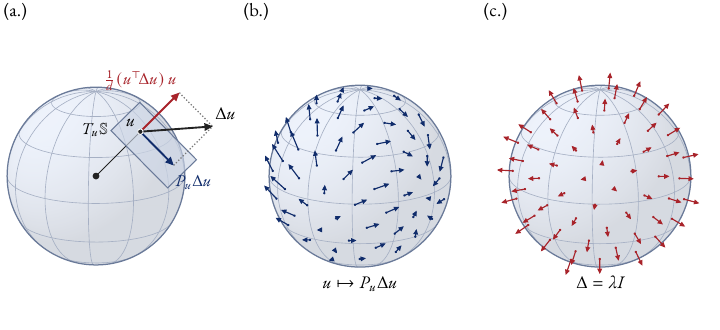}
  \caption{\textup{(a.)} The vector $\Delta u$ and its tangential and
  radial parts, $P_u\Delta u$ and $\tfrac1d(u\tp\Delta u)\,u$.
  \textup{(b.)} The tangential field $u\mapsto P_u\Delta u$ of a
  generic matrix, for $d=3$. \textup{(c.)} For a multiple of the
  identity the field is radial, and its tangential part vanishes. For
  $\eps=0$ the first order only shows tangential parts, so class sums
  are determined modulo multiples of the identity
  (Theorem~\ref{thm:first}\textup{(b)}).}\label{fig:radial}
\end{figure}

\begin{theorem}[First residue theorem]\label{thm:first}
Let $d\geq2$ and $n\geq3$. Let $(\mathsf M_i)_{i\in I}$ be finitely
many
score systems at position $n$ on the positions $c\leq n$, with
matrices
$W_i\in\R^{d\times d}$, and let $\Gamma\subset\R^d\setminus\{0\}$ be a
finite set with matrices $\Delta_\gamma\in\R^{d\times d}$. We put
$\Delta_{-\gamma}=0$ if $-\gamma\notin\Gamma$. Suppose that for all
$U\in\Sph^n$, with $u=u_n$,
\begin{equation}\label{eq:first}
P_u\Big[\sum_{i\in
I}W_i\,\frac{N_{i,n}}{Z_{i,n}}+\sum_{\gamma\in\Gamma}\silu(\gamma\tp
u)\,\Delta_\gamma
u\Big]=0 .
\end{equation}
Then we have that
\begin{enumerate}[label=\textup{(\alph*)}]
\item for every $i_0$ whose score system is non-degenerate,
$\sum_{i:\,Z_{i,n}=Z_{i_0,n}}W_i=0$.
\item for every $\gamma\in\Gamma$, $\Delta_\gamma+\Delta_{-\gamma}$ is
a multiple of the identity.
\item if the sum over $I$ in \eqref{eq:first} vanishes identically,
then $P_u\sum_{\gamma\in\Gamma}(\gamma\tp u)\,\Delta_\gamma u=0$ for
all $u\in\Sph$.
\end{enumerate}
\end{theorem}
\begin{proof}
By Corollary~\ref{cor:torus} and Lemma~\ref{lem:blocks},
\eqref{eq:first} is an identity in $K(\Lambda)^d$.

(a) We put $Z=Z_{i_0,n}$ and $I_0=\{i:Z_{i,n}=Z\}$. By
Corollary~\ref{cor:headprime}, $Z$ is prime, it divides no $Z_{i,n}$
with $i\notin I_0$, and the heads in $I_0$ have the same numerator
$N$. Note additionally that $Z$ does not divide any $1+\chi_\gamma$,
as that lies in the Laurent ring of the block $\Lneu{n}$. Thus the
residue of \eqref{eq:first} along $Z$ states that $Z$ divides every
coordinate of $P_uWN$, where $W=\sum_{i\in I_0}W_i$. The entries of
$P_uW$ only depend on $u=u_n$, so $P_uW=0$ by
Lemma~\ref{lem:numerator}. This holds for all $u$, so the image of $W$
lies in every line $\C u$, and thus $W=0$.

(b) We put $z_\gamma=\gamma\tp u$, $c_\gamma=P_u\Delta_\gamma u\in
K^d$
and $w_\gamma=1/(1+\chi_\gamma)$. Then
$\silu(z_\gamma)=z_\gamma(1-w_\gamma)$ and $w_{-\gamma}=1-w_\gamma$.
We now choose one element of each pair $\{\gamma,-\gamma\}$, and let
$\Gamma_+$ be the set of chosen elements. Then we have
\begin{equation}\label{eq:pairs}
\sum_{\gamma\in\Gamma}\silu(z_\gamma)\,c_\gamma=
  \sum_{\gamma\in\Gamma_+}z_\gamma
c_\gamma
-\sum_{\gamma\in\Gamma_+}a_\gamma w_\gamma,\qquad
a_\gamma=z_\gamma\,(c_\gamma+c_{-\gamma})\in K^d .
\end{equation}
Suppose for contradiction that some $a_\gamma\neq0$, and choose
$\gamma_0$ of largest Euclidean norm among those. Let
$\fp=\fp_{\gamma_0}$ be the prime of
Proposition~\ref{prop:primes}(c). Consider $\gamma\in\Gamma_+$ with
$\gamma\neq\gamma_0$ and $a_\gamma\neq0$. Then
$|\gamma|\leq|\gamma_0|$
and $\gamma\neq\pm\gamma_0$, so $\gamma$ is not an odd multiple of
$\gamma_0$, and thus $w_\gamma$ has no pole along $\fp$. The same
holds
for the head terms, whose denominators involve other blocks. Thus
taking $\res_\fp$ of \eqref{eq:first} gives
$a_{\gamma_0}\res_\fp(w_{\gamma_0})=0$ with
$\res_\fp(w_{\gamma_0})\neq0$, which is a contradiction. This implies
that every $a_\gamma$ vanishes, that is,
$P_u(\Delta_\gamma+\Delta_{-\gamma})u=0$ on $\Sph$. Then every vector
is an eigenvector of $\Delta_\gamma+\Delta_{-\gamma}$, so it is a
multiple of the identity (see Figure~\ref{fig:radial}).

(c) By (b) we have that $c_{-\gamma}=-c_\gamma$, so \eqref{eq:pairs}
reduces to
\[\sum_{\Gamma_+}z_\gamma c_\gamma=\tfrac12\sum_\Gamma z_\gamma
c_\gamma .\qedhere\]
\end{proof}

\subsection{Without the projection}
When the identity holds without $P_u$, part (b) gives the class sums
themselves, and in a long context part (a) applies to every attentive
head. Then the uniform heads (which have no divisor) are the only ones
left, and we can treat them directly.
\begin{proposition}[Independence at one position]\label{prop:indep}
Let $d\geq2$ and $a\geq2d_k+1$. Let $s_1,\dots,s_r$ be pairwise
different attentive score functions with matrices
$W_1,\dots,W_r\in\R^{d\times d}$, let $W_0$ be a matrix, and let\/
$\Gamma\subset\R^d\setminus\{0\}$ be finite with matrices
$\Delta_\gamma$. We put $\Delta_{-\gamma}=0$ if
$-\gamma\notin\Gamma$. Suppose that for all $U\in\Sph^a$, with
$u=u_a$,
\begin{equation}\label{eq:indep}
\sum_{i=1}^rW_i\,\frac{N_{s_i,a}}{Z_{s_i,a}}+W_0\,\frac1a\sum_{c\leq
a}u_c+\sum_{\gamma\in\Gamma}\silu(\gamma\tp
u)\,\Delta_\gamma u=0.
\end{equation}
Then $W_i=0$ for $0\leq i\leq r$, $\Delta_\gamma+\Delta_{-\gamma}=0$
for
all $\gamma$, and $\sum_{\gamma\in\Gamma}(\gamma\tp v)\Delta_\gamma
v=0$ for all $v\in\R^d$. If there are no head terms, then the
statements about the $\Delta_\gamma$ hold for every $a\geq1$.
\end{proposition}
\begin{proof}
By Corollary~\ref{cor:torus} and Lemma~\ref{lem:blocks},
\eqref{eq:indep} is an identity in $K(\Lambda)^d$. We treat the three
kinds of terms in turn.

We first consider the attentive heads. Fix $i\geq1$, and let
$Z=Z_{s_i,a}$. By Lemma~\ref{lem:long}(c), $Z$ is prime and divides no
other $Z_{s_j,a}$. It does not divide any $1+\chi_\gamma$, which lies
in the Laurent ring of the block $\Lneu{a}$, and the uniform term has
no denominator. Thus the residue of \eqref{eq:indep} along $Z$ states
that $Z$ divides every coordinate of $W_iN_{s_i,a}$. Then $W_i=0$ by
Lemma~\ref{lem:numerator} and the discussion after it.

We now consider the uniform term. What remains is
$\tfrac1aW_0\sum_cu_c$ plus a function of $u_a$ alone. We replace
$u_1$ by $-u_1$ and subtract, which gives $W_0u_1=0$ on $\Sph$. Thus
$W_0=0$.

Finally, we consider the neurons. We repeat the proof of
Theorem~\ref{thm:first}(b), (c), with $c_\gamma=\Delta_\gamma u$ in
place of $P_u\Delta_\gamma u$. Equation \eqref{eq:pairs} holds as it
stands, and the residue along $\fp_{\gamma_0}$ shows that every
$a_\gamma=(\gamma\tp u)(\Delta_\gamma+\Delta_{-\gamma})u$ vanishes on
$\Qc$. This implies that $(\Delta_\gamma+\Delta_{-\gamma})u=0$ on
$\Qc$, and thus $\Delta_\gamma+\Delta_{-\gamma}=0$. Then
\eqref{eq:pairs} reduces to
\[\tfrac12\sum_\Gamma(\gamma\tp u)\Delta_\gamma u=0\qquad\text{on
}\Sph,\]
and a quadratic map that vanishes on the sphere vanishes on $\R^d$.
Note that this part uses no heads and no assumption on $a$.
\end{proof}

\begin{figure}[htpb]
  \centering
  \includegraphics{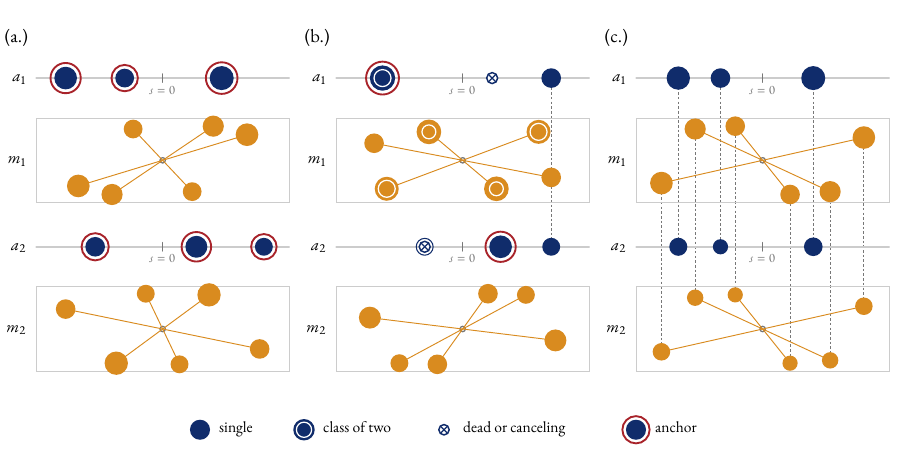}
  \caption{Three decoders with $D=2$, each sublayer drawn as its
  measure. Attention sublayers: head classes on a schematic axis of
  score functions, with area $|\sW_s|$. Feed-forward sublayers: gate
  classes $\{\gamma,-\gamma\}$ in the plane of gates, with area
  $|\sT^+_\gamma|$. Red rings are anchors, and dashed lines join a
  class that occurs in both blocks. \textup{(a.)} A generic decoder.
  \textup{(b.)} Merged, dead and canceling atoms, and two anchors
  remain. \textup{(c.)} Proportional blocks, no
  anchor.}\label{fig:measures}
\end{figure}

\subsection{Sublayers and their invariants}
\begin{figure}[htpb]
  \centering
  \includegraphics{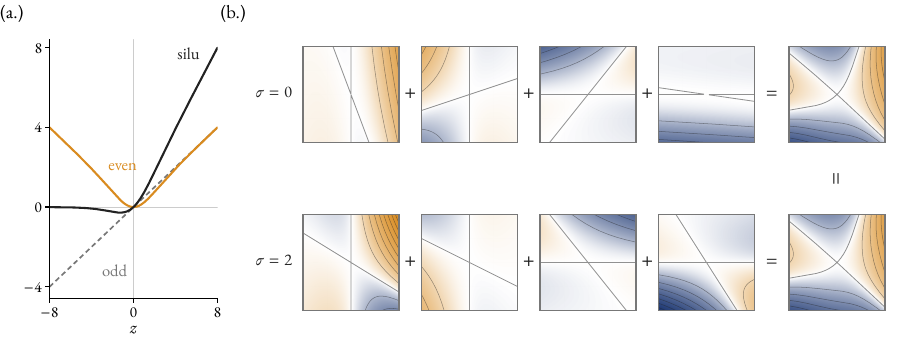}
  \caption{\textup{(a.)} The activation $\silu$ is the sum of the odd
  function $z/2$ and an even function. \textup{(b.)} Four neurons on
  $v\in\R^2$ with gates $\pm g_1$, $\pm g_2$, for two values of the
  parameter $\sigma$ of Example~\ref{ex:four}. The four terms change
  and their sum is invariant: the function determines the even part of
  the gate measure atom by atom, and the odd part only through one
  quadratic map.}\label{fig:odd}
\end{figure}

\begin{proposition}[Invariants of sublayers]\label{prop:sublayers}
We have the following:
\begin{enumerate}[label=\textup{(\alph*)}]
\item Let $n\geq2d_k+1$. For two attention sublayers $a,a'$ of any
widths, the following are equivalent: \textup{(i.)} $a=a'$ at every
position of every sequence of at most $n$ vectors of\/ $\R^d$,
\textup{(ii.)} $a(U)_n=a'(U)_n$ for all $U\in\Sph^n$, and
\textup{(iii.)} $\sW=\sW'$.
\item For two feed-forward sublayers $m,m'$ with any numbers of
neurons, the following are equivalent: \textup{(i.)} $m=m'$ on
$\R^d$, \textup{(ii.)} $m=m'$ on\/ $\Sph$, and \textup{(iii.)}
$\sT^+=\sT'^+$ and $q=q'$.
\end{enumerate}
\end{proposition}
\begin{proof}
(a) Heads with the same score function have the same weights
$e_h(a,c)/Z_{h,a}$ at every position of every sequence, so $a$ is a
function of $\sW$. Now suppose that $a(U)_n=a'(U)_n$ on $\Sph^n$. We
apply Proposition~\ref{prop:indep} at position $n$ to the score
functions of both sublayers, with $W_s=\sW_s-\sW'_s$, which gives
$\sW=\sW'$.

(b) Recall that $\silu(z)=\tfrac12z+\tfrac12z\tanh(z/2)$, and note
that $z\tanh(z/2)$ is even. Thus we have
\begin{equation}\label{eq:tanh}
m(v)=\tfrac12\,q(v)+\tfrac12\sum_{\{\gamma,-\gamma\}}(\gamma\tp
v)\tanh\!\big(\tfrac12\gamma\tp v\big)\,
\sT^+_\gamma\,v ,
\end{equation}
which implies $m$ is a function of $(\sT^+,q)$. Now suppose that
$m=m'$ on $\Sph$. We apply Proposition~\ref{prop:indep} without head
terms and with $\Delta_\gamma=\sT_\gamma-\sT'_\gamma$, which gives
$\sT^+=\sT'^+$ and $q=q'$.
\end{proof}
\begin{remark}[The odd part]\label{rem:odd}
We note that the feed-forward sublayer sees the even part of its gate
measure atom by atom, and the odd part $\sT_\gamma-\sT_{-\gamma}$
only through the single quadratic map $q$. The reason is the identity
$\silu(z)-\silu(-z)=z$. Because of it, a pair of neurons with opposite
gates and matrices $T,-T$ is the bilinear unit
$v\mapsto(\gamma\tp v)\,Tv$ with no gate, and bilinear units with
different $\gamma$ are not independent. In the formalism of
\S\ref{sec:partition}, $1+\chi_\gamma$ and $1+\chi_{-\gamma}$ are
associated.
\end{remark}
\begin{example}[Four neurons that trade a bilinear
term]\label{ex:four}
Consider neurons with gates $g_1,-g_1,g_2,-g_2$, the same output
direction $c$, and input directions
$\ell_1,\ell_1',\ell_2,\ell_2'$. For every $\sigma\in\R$, the neurons
with input directions
\[\ell_1+\tfrac\sigma2g_2,\qquad\ell_1'-\tfrac\sigma2g_2,\qquad\ell_2-
  \tfrac\sigma2g_1,\qquad
\ell_2'+\tfrac\sigma2g_1\]
compute the same function (see Figure~\ref{fig:odd}). Indeed, the
change is
\[\tfrac\sigma2\big[(g_2\tp v)\,(g_1\tp v)-(g_1\tp v)\,(g_2\tp
v)\big]c=0 .\]
The even parts and $q$ are left invariant, but the four matrices
$\sT_{\pm g_i}$ are not. Note that this family is not in the gauge
group.
\end{example}

\subsection{The atoms of a generic stack}
For a generic stack, every class is a single atom. Then the first
residue theorem returns the atoms, also when only the tangential part
is known, and for any value of $\eps$.
\begin{corollary}[The atoms of a generic stack]\label{cor:atoms}
Let $d\geq3$ and $n\geq3$. Let $\theta$ satisfy \textup{(A2)--(A4)},
and
let $\theta''$ be any stack with the same numbers of heads and
neurons. Suppose that
$P_{u_n}\big(G_\theta-G_{\theta''}\big)(U)_n=0$ on $\Sph^n$. Then
there are bijections between the heads of $\theta$ and of $\theta''$,
and between their neurons, such that corresponding heads have the same
$V$, the same $M^{(\delta)}$ for $-(n-1)\leq\delta\leq-1$ and the same
$\sym M^{(0)}$, and corresponding neurons have the same $g$ and the
same $T$.
\end{corollary}
\begin{proof}
We apply Theorem~\ref{thm:first} with $I$ the heads of both stacks,
$W_i=V_i$ for $\theta$ and $W_i=-V_i$ for $\theta''$, $\Gamma$ the set
of non-zero gates of both stacks, and
\[\Delta_\gamma=\sum_{g_j=\gamma}T_j-\sum_{g''_k=\gamma}T''_k .\]
Note that neurons with zero gate contribute nothing.

We first consider the heads. By (A2) the score system of every head
$h$ of $\theta$ at position $n$ is non-degenerate, and by (A3) and
Corollary~\ref{cor:headprime} no other head of $\theta$ has the same
partition function. Thus part (a) gives $V_h=\sum V''_{h''}$, where
the sum is over the heads of $\theta''$ with $Z_{h'',n}=Z_{h,n}$. As
$V_h\neq0$, there is at least one such $h''$. These sets are disjoint
for different $h$, and the two stacks have equally many heads, so each
set is a single head, with $V''_{h''}=V_h$. Then
Corollary~\ref{cor:headprime} gives the equality of scores. In
particular every head of $\theta''$ is matched, and the head terms of
\eqref{eq:first} cancel identically.

We now consider the neurons. By (A4) the classes $\{\pm g_j\}$ of the
neurons of $\theta$ are pairwise different, and part (b) reads
\[T_j-\sum_{g''_k=\pm g_j}T''_k=s_jI .\]
If the sum were empty, then the rank-one matrix $T_j$ would be a
multiple of the identity. Thus every class contains a neuron of
$\theta''$. By counting, it contains exactly one, and no neuron of
$\theta''$ is left over. Then $T_j-T''_k=s_jI$ has rank at most two,
so $s_j=0$ as $d\geq3$. Thus we have that $T''_k=T_j$ and
$g''_k=\sigma_jg_j$ with $\sigma_j=\pm1$.

It remains to show that all $\sigma_j=1$. Let $F$ be the set of $j$
with $\sigma_j=-1$. For $j\in F$ we have
$\Delta_{g_j}=T_j=-\Delta_{-g_j}$, and all other $\Delta_\gamma$
vanish. Thus part (c) reads
\[P_u\sum_{j\in F}(g_j\tp u)\,T_ju=0 .\]
However a quadratic map $q$ with $q(u)$ parallel to $u$ for all $u$ is
of the form $(w\tp u)u$, so $F$ is empty by (A4).
\end{proof}

%% file: appendix/C-second-order.tex
\begin{figure}[htpb]
  \centering
  \includegraphics{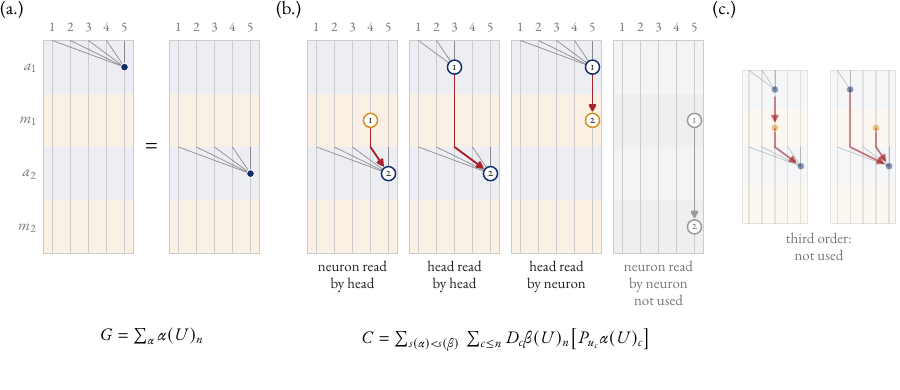}
  \caption{The expansion at infinity as a sum of diagrams, for $n=5$
  and $D=2$. Columns are positions, rows are sublayers, and grey lines
  show the positions a head attends to. \textup{(a.)} First order: one
  atom at the last position. The term is the same whichever sublayer
  the atom lies in. \textup{(b.)} Second order: an atom (marked~2) at
  the last position reads the output of an atom (marked~1) in an
  earlier sublayer. These are the four kinds of pairs, and the last is
  not used (Remark~\ref{rem:NN}). \textup{(c.)} Third order adds
  chains and forks.}\label{fig:diagrams}
\end{figure}

We note that the first-order term does not see the sublayers. The
second-order term $C_\theta$ of \eqref{eq:expansion} is a sum over
ordered pairs of atoms $(\alpha,\beta)$, with $\alpha$ in an earlier
sublayer than $\beta$, in which the atom $\beta$ reads the output of
$\alpha$. There are four kinds of pairs (see
Figure~\ref{fig:diagrams}). They differ in whether the
divisors of the two atoms lie in different blocks of the torus, which
is what an iterated residue requires:
\begin{center}\small
\begin{tabularx}{\textwidth}{@{}p{0.2\textwidth}p{0.3\textwidth}X@{}}
\toprule
Pair & Divisors & Used in\\
\midrule
a neuron read by a head & $\Lneu{c}$ and $\Latt{n,\cdot}$, through a
position $c<n$ & Theorem~\ref{thm:second}
(the generic case, with counting)\\[2pt]
a head read by a head & $\Latt{c,\cdot}$ and $\Latt{n,\cdot}$, through
a position $c<n$ & Lemma~\ref{lem:HH},
which places the head classes\\[2pt]
a head read by a neuron & $\Latt{n,\cdot}$ and $\Lneu{n}$, at the last
position &
Proposition~\ref{prop:mlps}, which places the feed-forward
sublayers\\[2pt]
a neuron read by a neuron & both in $\Lneu{n}$ & not used\\
\bottomrule
\end{tabularx}
\end{center}
For two stacks of the same shape whose atoms are single, the first
kind suffices, as the number of heads after a neuron determines its
block (\S\ref{sec:NH}). When we place no assumptions on the second
stack, there is nothing to count, and we use the second and third
kinds (\S\S\ref{sec:HH}--\ref{sec:HN}). These require one anchor in
each block.

\subsection{A neuron read by a head}\label{sec:NH}
After Corollary~\ref{cor:atoms}, two stacks have the same atoms,
possibly distributed differently over the sublayers. Then the
difference of their second-order terms is a sum over ordered pairs
with coefficients in $\{-1,0,1\}$.

\begin{theorem}[Second residue theorem]\label{thm:second}
Let $d\geq2$ and $n\geq3$. Consider finitely many head atoms and
neuron
atoms such that
\begin{itemize}
\item the score systems of the heads at position $n$ are
non-degenerate, their partition functions $Z_{h,n}$ are pairwise
different, and every head has $V_h\neq0$ and $M_h^{(-1)}\neq0$, and
\item the neurons have $g_j\neq0$, $T_j\neq0$, and $g_j\neq\pm g_{j'}$
for $j\neq j'$.
\end{itemize}
Let $\lambda_{\alpha\beta}\in\R$ be given for all ordered pairs of
different atoms, and suppose that on $\Sph^n$
\begin{equation}\label{eq:second}
\Psi:=P_{u_n}\sum_{\alpha\neq\beta}\lambda_{\alpha\beta}\,D\beta(U)_n
  \big[P_U\alpha(U)\big]=0
.
\end{equation}
Then $\lambda_{j\beta}=0$ for every neuron $j$ and every head $\beta$.
\end{theorem}
\begin{proof}
Suppose for contradiction that this is not the case. Then we fix a
head $\beta$ with some $\lambda_{j\beta}\neq0$, and among the neurons
with $\lambda_{j\beta}\neq0$ we choose $j$ with $|g_j|$ largest. We
take two residues of the identity $\Psi=0$ in $K(\Lambda)^d$.

We first take the residue along the divisor of the neuron at position
$n-1$. Let $\fp=\fp_\gamma$ for
$\gamma=g_j\tp u_{n-1}\in\Lneu{n-1}$. The term of $\Psi$ indexed by
$(\alpha,\beta')$ is built from the partition function of $\beta'$ at
position $n$ and from the values $\alpha(U)_c$, $c\leq n$. We note the
following:
\begin{itemize}
\item Only the values at $c=n-1$ of neurons involve the block
$\Lneu{n-1}$.
\item Only heads $\beta'$ depend on the stream at position $n-1$.
\item The derivative $D\beta'(U)_n[\,\cdot\,]$ is linear, with
coefficients that have no pole along $\fp$.
\end{itemize}
Thus we have
\[\res_\fp\Psi=P_{u_n}\sum_{\beta'\text{
head}}D\beta'(U)_n\big[\iota\,\bar\delta_{\beta'}\big],\qquad
\bar\delta_{\beta'}=\sum_{j'}\lambda_{j'\beta'}\,P_{u_{n-1}}\res_\fp
  \big(\mathrm{neuron}_{j'}(U)_{n-1}\big),\]
where $\iota\,\delta$ denotes the perturbation equal to $\delta$ at
position $n-1$ and zero elsewhere. Now write
$\gamma'=g_{j'}\tp u_{n-1}$ and $w_{\gamma'}=1/(1+\chi_{\gamma'})$.
Then
\[\mathrm{neuron}_{j'}(U)_{n-1}=
  \gamma'\,(1-w_{\gamma'})\,T_{j'}u_{n-1},\]
and its residue vanishes unless $g_{j'}$ is an odd multiple of $g_j$
(Proposition~\ref{prop:primes}(c)). Among the neurons with
$\lambda_{j'\beta}\neq0$, none has a longer gate than $j$, and no
other
has gate $\pm g_j$. Thus for the head $\beta$ only $j'=j$ contributes,
and we have
\begin{equation}\label{eq:deltabar}
\bar\delta_\beta=-\lambda_{j\beta}\,\res_\fp(w_\gamma)\,(g_j\tp
u_{n-1})\,P_{u_{n-1}}T_ju_{n-1},\qquad
\res_\fp(w_\gamma)\neq0 .
\end{equation}
By Lemma~\ref{lem:scalars}, the identity $\res_\fp\Psi=0$ holds in
$k(\Latt{n})^d$, where $k=K_\fp\supset K$ and
$\Latt{n}=\bigoplus_{c\leq n}\Latt{n,c}$.

We now compute the derivative of a head. Consider a head $\beta'$, and
write $Z=Z_{\beta',n}$, $N=N_{\beta',n}$ and $e=e_{\beta'}(n,n-1)$.
For a perturbation $\delta$ of $u_{n-1}$ alone, we put
$\sigma=u_n\tp M_{\beta'}^{(-1)}\delta$. Then $de=e\,\sigma$,
$dN=e\,(\sigma u_{n-1}+\delta)$ and $dZ=e\,\sigma$, so we have
\begin{equation}\label{eq:dhead}
D\beta'(U)_n[\iota\,\delta]=V_{\beta'}\Big[\frac{e\,(\delta+\sigma
u_{n-1})}{Z}-\frac{e\,\sigma\,N}{Z^2}\Big].
\end{equation}

We then take the second residue, which is at a double pole along the
divisor of the head at position $n$. By Corollary~\ref{cor:headprime}
over the field $k$, $Z_{\beta,n}$ is prime in $k[\Latt{n}]$ and does
not divide $Z_{\beta',n}$ for $\beta'\neq\beta$. Thus by
\eqref{eq:dhead}, $\res^2_{Z_{\beta,n}}$ of the identity
$\res_\fp\Psi=0$ is
\[-\,e\,\sigma_\beta\,P_{u_n}V_\beta
N_{\beta,n}\equiv0\pmod{Z_{\beta,n}},\qquad
\sigma_\beta=u_n\tp M_\beta^{(-1)}\bar\delta_\beta\in k .\]
The monomial $e$ is a unit. We claim that the vector
$P_{u_n}V_\beta N_{\beta,n}$ is non-zero modulo $Z_{\beta,n}$. To see
this, note that otherwise Lemma~\ref{lem:numerator}, applied over $k$
to the matrix $P_{u_n}V_\beta$, would give $P_{u_n}V_\beta=0$ for all
$u_n$, and thus $V_\beta=0$. The quotient $k[\Latt{n}]/Z_{\beta,n}$ is
a domain containing $k$, so $\sigma_\beta=0$ in $k$. By
\eqref{eq:deltabar}, this means
\[\lambda_{j\beta}\;(g_j\tp u_{n-1})\,(\ell_j\tp u_{n-1})\;u_n\tp
M_\beta^{(-1)}P_{u_{n-1}}c_j=0 .\]
The left side is a polynomial function on $\Qc^n$ (that is, an
element of $K$), and $K\to k$ is injective. As
$\lambda_{j\beta}\neq0$, we have that $M_\beta^{(-1)}P_uc_j=0$ for all
$u\in\Sph$. Taking $u\perp c_j$ gives $M_\beta^{(-1)}c_j=0$. Then
$(u\tp c_j)\,M_\beta^{(-1)}u=0$ for all $u$, which gives
$M_\beta^{(-1)}=0$. This is a contradiction.
\end{proof}
In other words, the iterated residue of the second-order term, first
along the divisor of a neuron at the second-to-last position and then
to second order along the divisor of a head at the last position, is
$\lambda_{j\beta}$ times a non-zero function. No other pair of atoms
contributes, as every other atom or position lives in a different
block of the torus or has a different prime.

\begin{corollary}[Order of the sublayers]\label{cor:order}
Let $\cA$ be a set of $DH$ head atoms and $DJ$ neuron atoms satisfying
the assumptions of Theorem~\ref{thm:second}, with $H,J\geq1$. Let
$s,s'':\cA\to\{1,\dots,2D\}$ be two assignments that put $H$ heads in
each odd sublayer and $J$ neurons in each even one. Suppose the
tangential second-order terms
$P_{u_n}\sum_{s(\alpha)<s(\beta)}D\beta[P_U\alpha]_n$ of $s$ and of
$s''$ agree on $\Sph^n$. Then $s=s''$.
\end{corollary}
\begin{proof}
We apply Theorem~\ref{thm:second} with
\[\lambda_{\alpha\beta}=[s(\alpha)<s(\beta)]-[s''(\alpha)<s''(
  \beta)].\]
This shows that for every neuron $j$ and head $h$, $s(j)<s(h)$ if and
only if $s''(j)<s''(h)$. Now note that a neuron in block $b$ has
exactly $(D-b)H$ heads after it, and a head in block $b$ has exactly
$(b-1)J$ neurons before it. Both numbers are the same for $s$ and
$s''$, so every atom is in the same block for both.
\end{proof}

\subsection{A head read by a head}\label{sec:HH}
In the rest of this appendix, we let $n\geq3d_k+1$, and we let
$\theta$, $\theta''$ be two stacks of $D$ blocks, of any widths, such
that
\begin{equation}\label{eq:E0}
G_{\theta''}(U)_n=G_\theta(U)_n\qquad\text{and}\qquad
C_{\theta''}(U)_n=C_\theta(U)_n\qquad\text{for all }U\in\Sph^n .
\end{equation}
This is what equality of the streams of two decoders gives
(\S\ref{sec:prooflong}). We write $\sW''^{(b)}$, $a''_b$, $m''_b$ and
so on for $\theta''$. Since $G_\theta(U)_n$ is the sum of all atoms at
position $n$, Proposition~\ref{prop:indep} (applied at position $n$ to
the score functions and gates of both stacks) gives for all $s$ and
$\gamma$
\begin{equation}\label{eq:totals}
\sum_b\sW^{(b)}_s=\sum_b\sW''^{(b)}_s,\qquad\sum_b\sT^{(b)+}_\gamma=
  \sum_b\sT''^{(b)+}_\gamma,\qquad
\sum_bq^{(b)}=\sum_bq''^{(b)},
\end{equation}
and thus $\sum_bm_b=\sum_bm''_b$ on $\R^d$ by \eqref{eq:tanh}. In
particular, the first order gives the sums over the blocks, and
nothing more.

\begin{figure}[htpb]
  \centering
  \includegraphics{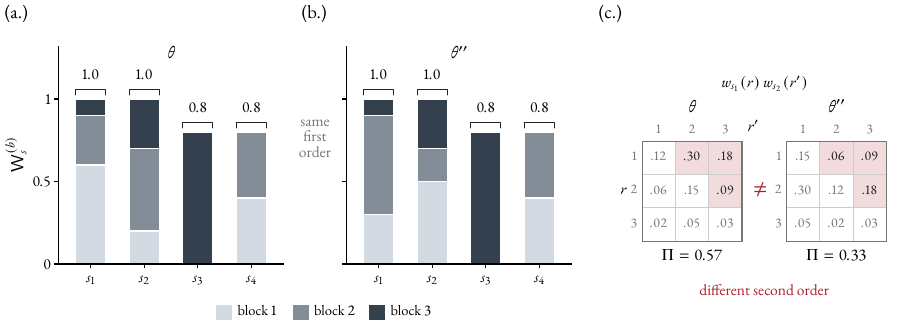}
  \caption{\textup{(a.)}, \textup{(b.)} Two stacks $\theta$,
  $\theta''$ with $D=3$ that differ by an exchange of two blocks, with
  scalars in place of the matrices $\sW^{(b)}_s$. Each bar is a class,
  split by block. The first order determines the height of each bar
  and nothing else \eqref{eq:totals}. \textup{(c.)} The second order
  determines, for each pair of classes, how much of one precedes how
  much of the other (Lemma~\ref{lem:HH}). For the pair $(s_1,s_2)$,
  $\Pi$ is the sum of the shaded cells, and it separates the two
  stacks.}\label{fig:orders}
\end{figure}

For matrices $A,B\in\R^{d\times d}$, we write
$A\otimes B\in\R^{d\times d}\otimes\R^{d\times d}$. For two score
functions $s,s'$, we define
\[\Pi_\theta(s,s')=\sum_{r<r'}\sW^{(r)}_s\otimes\sW^{(r')}_{s'},\]
where the sum is over pairs of blocks. It records how much of the
class $s$ precedes how much of the class $s'$ (see
Figure~\ref{fig:orders}). For a head $\beta$ and
a position $c$, we write $D_c\beta(U)_n[\delta]$ for the derivative of
$\beta(U)_n$ in the token at position $c$. In the notation of the
proof of Theorem~\ref{thm:second}, we have
$D_{n-1}\beta(U)_n[\delta]=D\beta(U)_n[\iota\,\delta]$.

\begin{lemma}[A head read by a head]\label{lem:HH}
Under \eqref{eq:E0}, we have that
$\Pi_\theta(s,s')=\Pi_{\theta''}(s,s')$ for all attentive score
functions $s$ and $s'$, including $s=s'$.
\end{lemma}
\begin{proof}
By Lemma~\ref{lem:long}(a), there is an offset
$\delta^*\in\{-1,\dots,-d_k\}$ with $M:=M_{s'}^{(\delta^*)}\neq0$. We
put $c^*=n+\delta^*$, so that $2d_k+1\leq c^*<n$. We take two residues
of the identity $C_\theta(U)_n-C_{\theta''}(U)_n=0$ in
$K(\Lambda)^d$.

We first take the residue along the divisor of the class $s$ at
position $c^*$. Let $\pi=Z_{s,c^*}$. It is prime by
Lemma~\ref{lem:long}(c), and it lies in the Laurent ring of
$\Lambda'=\bigoplus_{c\leq c^*}\Latt{c^*,c}$. Now consider
\[C_\theta(U)_n=\sum_{s(\alpha)<s(\beta)}\sum_{c\leq
n}D_c\beta(U)_n\big[P_{u_c}\alpha(U)_c\big].\]
In this sum, the blocks of $\Lambda'$ only occur in the values
$\alpha(U)_{c^*}$ of heads $\alpha$ at position $c^*$. Indeed, the
derivative $D_c\beta(U)_n$ involves the partition function of $\beta$
at position $n$, whose monomials lie in the blocks $\Latt{n,c}$, and
values at other positions involve other blocks. Additionally, only
heads $\beta$ read position $c^*$ from position $n$. Among the heads
at position $c^*$, exactly those with score function $s$ have a pole
along $\pi$ (Lemma~\ref{lem:long}(c)). This pole is simple, with
residue $V_\alpha\bar N$, where $\bar N$ is the class of $N_{s,c^*}$
modulo $\pi$. A head $\alpha$ of block $r$ precedes a head $\beta$ of
block $r'$ exactly when $r<r'$. Thus we have
\[\res_\pi C_\theta(U)_n=\sum_{\beta\text{
head}}D_{c^*}\beta(U)_n\big[\bar\delta_\beta\big],\qquad
\bar\delta_\beta=P_{u_{c^*}}\Big(\sum_{r<r(\beta)}\sW^{(r)}_s\Big)\bar
N,\]
where $r(\beta)$ is the block of $\beta$, and the same holds for
$\theta''$. By Lemma~\ref{lem:scalars}, this is an identity in
$k(\Lambda'')^d$, where $k=\Frac(K[\Lambda']/\pi)$ and $\Lambda''$ is
the sum of the other blocks.

We now compute the derivative of a head. Consider a head $\beta$ with
score function $s'$, and write $Z=Z_{s',n}$, $N=N_{s',n}$ and
$e=e(n,c^*)$. For a perturbation $\delta$ of $u_{c^*}$ alone, we put
$\sigma=u_n\tp M\delta$. As in \eqref{eq:dhead}, we have
\[D_{c^*}\beta(U)_n[\delta]=V_\beta\Big[\frac{e\,(\delta+\sigma
u_{c^*})}{Z}-\frac{e\,\sigma\,N}{Z^2}\Big].\]

We then take the second residue, which is of order two along the
divisor of the class $s'$ at position $n$. By
Lemma~\ref{lem:long}(c) over the field $k$, $Z$ is prime in
$k[\Lambda'']$. Heads with other score functions have no pole along
it, and uniform heads have no pole at all. Thus $\res^2_Z$ of the
difference of the two first residues is $-e\,A\,N$ modulo $Z$, where
$e$ is a unit and
\[A=\sum_{r'}\Big[\sigma^{\theta}_{r'}\,\sW^{(r')}_{s'}-
  \sigma^{\theta''}_{r'}\,\sW''^{(r')}_{s'}\Big]\in
k^{d\times d},\qquad\sigma^\theta_{r'}=u_n\tp
MP_{u_{c^*}}\Big(\sum_{r<r'}\sW^{(r)}_s\Big)\bar N .\]
We write the difference of the two tensors as
\[\Pi_\theta(s,s')-\Pi_{\theta''}(s,s')=\sum_{i=1}^m\Theta_i\otimes
B_i,\]
with $B_1,\dots,B_m\in\R^{d\times d}$ linearly independent. Then we
have
\[A=\sum_i\big(u_n\tp MP_{u_{c^*}}\Theta_i\bar N\big)B_i,\]
and $Z$ divides every coordinate of $AN=\sum_{c\leq n}e(n,c)\,Au_c$ in
$k[\Lambda'']$.

We now apply Lemma~\ref{lem:numerator} twice. By
Lemma~\ref{lem:long}(c), the class $s'$ has non-zero score matrices at
three positions below $n$, and the class $s$ at two positions below
$c^*$. We choose a position $c'<c^*$ with $M_s^{(c'-c^*)}\neq0$. Then
we choose two positions $c\neq c''$ below $n$, both different from
$c'$, with non-zero score matrices of $s'$, and we name them so that
$c''\neq c^*$. By Lemma~\ref{lem:numerator} over $k$, we have that
$A(u_c-u_{c''})=0$ in $k^d$. Now let $y=u_c-u_{c''}\in K^d$, and
recall
that $\bar N=\sum_{c_1\leq c^*}\bar e(c_1)\,u_{c_1}$. Then this reads
\[\sum_{c_1\leq c^*}\bar e(c_1)\,F_{c_1}=0\ \text{ in }k^d,\qquad
F_{c_1}=\sum_i\big(u_n\tp MP_{u_{c^*}}\Theta_iu_{c_1}\big)B_iy\in
K^d.\]
In other words, $\pi=Z_{s,c^*}$ divides every coordinate of
$\sum_{c_1}e(c^*,c_1)F_{c_1}$ in $K[\Lambda']$. By
Lemma~\ref{lem:numerator} over $K$, we have that $F_{c'}=F_{c_1}$ for
a second position $c_1\neq c'$ below $c^*$. Note that the function
$F_{c'}$ is linear in $u_{c'}$, as neither $y$ nor $P_{u_{c^*}}$
involves $u_{c'}$, and that $F_{c_1}$ does not involve $u_{c'}$. A
linear function of $u_{c'}\in\Qc$ that is constant is zero, so
\[\sum_i\big(u_n\tp
MP_{u_{c^*}}\Theta_ix\big)\,B_i\,(u_c-u_{c''})=0\qquad\text{for all
}x\in\R^d\text{ and all
tokens.}\]
The token $u_{c''}$ occurs nowhere else. Replacing it by its negative
and subtracting gives
\[\sum_i\big(u_n\tp MP_u\Theta_ix\big)\,B_i=0\qquad\text{for all
}u_n,u\in\Sph\text{ and }x\in\R^d.\]
As the $B_i$ are linearly independent, we have that $MP_u\Theta_i=0$
for all $u\in\Sph$ and each $i$.

We now conclude. Let $\Theta=\Theta_i$. For every unit vector $e$, we
have $M\Theta=Mee\tp\Theta$. Summing over an orthonormal basis gives
$dM\Theta=M\Theta$, so $M\Theta=0$, and then
$(Me)(\Theta\tp e)\tp=0$ for all $e$. Thus the kernels of $M$ and of\/
$\Theta\tp$ cover $\R^d$, so one of the two matrices is zero. However
$M\neq0$, and thus all $\Theta_i$ vanish.
\end{proof}
In other words, the iterated residue, first along the divisor of the
class $s$ at an earlier position and then to second order along the
divisor of the class $s'$ at the last position, is a non-zero linear
function of the tensor that counts how much of $s$ lies in earlier
blocks than how much of $s'$. We note that Theorem~\ref{thm:second} is
the same computation for single atoms, with a neuron in place of the
first head.

\begin{figure}[htpb]
  \centering
  \includegraphics{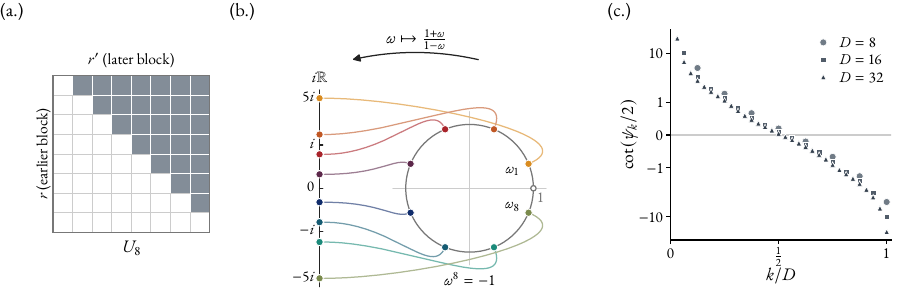}
  \caption{\textup{(a.)} The matrix $U_D$ records which block precedes
  which. \textup{(b.)} The eigenvalues $\ii\cot(\psi_k/2)$ of
  $U_D-U_D\tp$ are the images of the $D$-th roots of $-1$ under
  $\omega\mapsto(1+\omega)/(1-\omega)$, here for $D=8$. They are
  pairwise different. \textup{(c.)} The same for
  $D=8,16,32$.}\label{fig:blockorder}
\end{figure}

\begin{lemma}\label{lem:linalg}
Let $U_D$ be the $D\times D$ matrix with entries $1$ above the
diagonal and $0$ elsewhere, and let $O$ be an orthogonal matrix with
$O\tp U_DO=U_D$ and $O\one=\one$. Then $O=I$.
\end{lemma}
\begin{proof}
Note that $O$ commutes with the skew matrix $A=U_D-U_D\tp$. For
$\omega^D=-1$, the vector $v_\omega=(\omega^r)_{r=1}^D$ satisfies
\[(Av_\omega)_r=\sum_{r'>r}\omega^{r'}-\sum_{r'<r}\omega^{r'}=
  \sum_{r'=r+1}^{r+D-1}\omega^{r'}=
\tfrac{1+\omega}{1-\omega}\,\omega^r,\]
where we have used $\omega^{r'+D}=-\omega^{r'}$. The $D$ values
\[\tfrac{1+\omega}{1-\omega}=\ii\cot(\psi/2),\qquad\omega=e^{\ii\psi},
  \quad\psi=\pi(2k-1)/D,\]
are pairwise different (see Figure~\ref{fig:blockorder}). Thus $A$
has simple spectrum, and $O$
preserves each line $\C v_\omega$. The component of $\one$ along
$v_\omega$ is
\[\tfrac1D\sum_r\bar\omega^r=\tfrac{2\bar\omega}{D(1-\bar\omega)}\neq0
.\]
As $O\one=\one$, every eigenvalue of $O$ is $1$, and thus $O=I$.
\end{proof}

\begin{proposition}[Head classes are in their
blocks]\label{prop:heads}
Assume \eqref{eq:E0}, and suppose every block of\/ $\theta$ has an
anchor. Then $\sW''^{(b)}=\sW^{(b)}$ for every block $b$, that is,
$a''_b=a_b$.
\end{proposition}
\begin{proof}
We proceed in three steps: the anchors, the other attentive classes,
and the uniform class.

We first show that anchors keep their block. For $b=1,\dots,D$, let
$s_b$ be an anchor of block $b$ of $\theta$, and let
$W_b=\sW^{(b)}_{s_b}\neq0$. In $\theta$ the class $s_b$ has the value
$W_b$ in block $b$ and $0$ elsewhere, so
\[\Pi_\theta(s_b,s_{b'})=[b<b']\,W_b\otimes W_{b'} .\]
Now put $A_r=\sW''^{(r)}_{s_b}$. By \eqref{eq:totals} we have that
$\sum_rA_r=W_b$, and by Lemma~\ref{lem:HH} with $s=s'=s_b$ we have
that $\sum_{r<r'}A_r\otimes A_{r'}=0$. Exchanging the two factors
gives
$\sum_{r>r'}A_r\otimes A_{r'}=0$, and thus
\[W_b\otimes W_b=\sum_{r,r'}A_r\otimes A_{r'}=\sum_rA_r\otimes A_r .\]
For a linear functional $\phi$ on $\R^{d\times d}$ with $\phi(W_b)=0$,
this gives $\sum_r\phi(A_r)^2=0$. This implies $A_r=\mu_b(r)\,W_b$,
where $\mu_b\in\R^D$ satisfies
\[\sum_r\mu_b(r)=1,\qquad\sum_r\mu_b(r)^2=1.\]
For $b\neq b'$, Lemma~\ref{lem:HH} gives
$\sum_{r<r'}\mu_b(r)\mu_{b'}(r')=[b<b']$. Adding the same identity
with
$b,b'$ exchanged gives $1-\langle\mu_b,\mu_{b'}\rangle=1$. Thus the
matrix $O$ with columns $\mu_1,\dots,\mu_D$ is orthogonal,
$O\tp U_DO=U_D$, and $O\tp\one=\one$, which implies $O\one=\one$. By
Lemma~\ref{lem:linalg} we have that $O=I$, that is,
\begin{equation}\label{eq:anchors}
\sW''^{(r)}_{s_b}=[r=b]\,W_b .
\end{equation}
In other words, the anchors of $\theta$ are anchors of $\theta''$, in
the same blocks and with the same values.

We now consider the attentive classes. Let $s'$ be any attentive score
function and $1\leq b<D$. By \eqref{eq:anchors}, we have
\[\Pi_\theta(s_b,s')=W_b\otimes\sum_{r'>b}\sW^{(r')}_{s'},\]
and the same holds for $\theta''$. Thus by Lemma~\ref{lem:HH} and
$W_b\neq0$, we have that
\[\sum_{r'>b}\sW^{(r')}_{s'}=\sum_{r'>b}\sW''^{(r')}_{s'}\qquad(1\leq
b<D).\]
Together with \eqref{eq:totals}, this gives
$\sW^{(r)}_{s'}=\sW''^{(r)}_{s'}$ for all $r$.

Finally, we consider the uniform class. We take the first residue of
$C_\theta-C_{\theta''}$ along $\pi=Z_{s_b,n-1}$, as in the proof of
Lemma~\ref{lem:HH}. The contribution of an attentive class $s'$ to it
is a linear function of
$\Pi_\theta(s_b,s')-\Pi_{\theta''}(s_b,s')=0$. A uniform head has
$D_{n-1}\beta(U)_n[\delta]=\tfrac1nV_\beta\delta$. Thus what remains
is
\[\tfrac1nB\,P_{u_{n-1}}W_b\bar N=0,\qquad
B=\sum_{r'>b}\big(\sW^{(r')}_0-\sW''^{(r')}_0\big).\]
Then $\pi$ divides every coordinate of
$BP_{u_{n-1}}W_bN_{s_b,n-1}$. By Lemma~\ref{lem:numerator},
$BP_uW_bu_c$ does not depend on $u_c$, so $BP_uW_b=0$ for all
$u\in\Sph$, and $B=0$ as at the end of the proof of
Lemma~\ref{lem:HH}. This holds for $1\leq b<D$, and with
\eqref{eq:totals} the uniform class has the same value in every block
of the two stacks.

Thus we have that $\sW^{(r)}=\sW''^{(r)}$ for all $r$, and
$a_r=a''_r$ by Proposition~\ref{prop:sublayers}(a).
\end{proof}

\subsection{A head read by a neuron}\label{sec:HN}
\begin{proposition}[Feed-forward sublayers are in their
blocks]\label{prop:mlps}
Assume \eqref{eq:E0}, and suppose every block of\/ $\theta$ has an
anchor. Then $m''_b=m_b$ on $\R^d$ for every block $b$.
\end{proposition}
\begin{proof}
We put $\mu_b=\sum_{r\geq b}(m_r-m''_r)$. This is a function on $\R^d$
of the form $\sum_{\gamma\in\Gamma}\silu(\gamma\tp v)\Delta_\gamma v$,
with
\[\Delta_\gamma=\sum_{r\geq
b}\big(\sT^{(r)}_\gamma-\sT''^{(r)}_\gamma\big).\]
By \eqref{eq:totals}, we have that $\mu_1=0$. Now fix $b\geq2$. We
show that $\mu_b=0$. Let $s_b$ be an anchor of block $b$, and let
$W=W_b$
be its value. By Proposition~\ref{prop:heads} and \eqref{eq:anchors},
$a_r=a''_r$ for all $r$, and in both stacks the class $s_b$ only
occurs in block $b$, with value $W$.

We first derive an identity. We split $C_\theta$ according to the
kinds of the two atoms. The pairs of heads give
$\sum_{r<r'}Da_{r'}[P_Ua_r]$, which is the same for both stacks. The
pairs of neurons give a function of $u_n$ and of the exponentials of
the gates at position $n$. A head of block $r$ precedes the neurons of
the blocks $r'\geq r$, and the neurons of the blocks $r<r'$ precede a
head of block $r'$. Thus, using $\sum_{r<r'}(m_r-m''_r)=-\mu_{r'}$, we
have
\begin{equation}\label{eq:Cdiff}
0=C_\theta(U)_n-C_{\theta''}(U)_n=\sum_rD\mu_r(u_n)
  \big[P_{u_n}a_r(U)_n\big]-\sum_{r'}Da_{r'}(U)_n\big[P_U\mu_{r'}
(U)\big]+\phi(u_n),
\end{equation}
where $\mu_{r'}(U)$ is $\mu_{r'}$ applied at each position, and $\phi$
comes from the pairs of neurons. Now let $Z=Z_{s_b,n}$, $N=N_{s_b,n}$
and $M_c=M_{s_b}^{(c-n)}$, and let $k'$ be the field of fractions of
$K[\bigoplus_a\Lneu{a}]$. Then \eqref{eq:Cdiff} is an identity in
$k'(\Lambda^{\mathrm{att}})^d$, where $\Lambda^{\mathrm{att}}$ is the
sum of the attention blocks, and $Z$ is prime in
$k'[\Lambda^{\mathrm{att}}]$ (Lemma~\ref{lem:long}(c)). The terms of
\eqref{eq:Cdiff} with a pole along $Z$ are
\[\frac{D\mu_b(u_n)\big[P_{u_n}WN\big]}{Z}\qquad\text{and}\qquad-W\,D
  \Big(\frac
NZ\Big)[\Delta],\quad\Delta_c=P_{u_c}\mu_b(u_c)\ \ (c\leq n).\]

We now consider the two poles. We have $de(c)=e(c)\lambda_c$, where
\[\lambda_c=u_n\tp M_c\Delta_c+\Delta_n\tp
M_cu_c\quad(c<n),\qquad\lambda_n=\Delta_n\tp(M_n+M_n\tp)u_n,\]
all in $k'$. Thus we have
\[D(N/Z)[\Delta]=\Big(\sum_ce(c)(\lambda_cu_c+\Delta_c)\Big)\Big/Z-N
  \Big(\sum_ce(c)\lambda_c\Big)\Big/Z^2
.\]
The sum of the two terms has no pole along $Z$. We first consider the
pole of order two. It states that $Z$ divides
$\big(\sum_ce(c)\lambda_c\big)WN$. By Lemma~\ref{lem:numerator}, $WN$
is not divisible by $Z$, so $\sum_ce(c)\lambda_c=\lambda Z$ with
$\lambda\in k'$, as in the proof of that lemma. Comparing
coefficients, we have that $\lambda_c=\lambda$ for every $c$ whose
monomial $e(c)$ is not constant. If some $e(c)$ is constant, then
$\lambda_c=0$ for these $c$: for $c<n$ this follows as $M_c=0$, and
for $c=n$ as the form $u\tp M_nu$ is then a multiple of $|u|^2$ and
$\Delta_n\perp u_n$. In that case $\lambda=0$. In both cases we have
that $\sum_ce(c)\lambda_cu_c=\lambda N$. Now the pole of order one
states that $Z$ divides
\[\sum_{c\leq n}e(c)\,w_c,\qquad
w_c=D\mu_b(u_n)\big[P_{u_n}Wu_c\big]-W\,P_{u_c}\mu_b(u_c).\]
By Lemma~\ref{lem:numerator}, $w_c=w_{c'}$ for two positions
$c\neq c'$ below $n$. As $w_c$ only depends on the tokens $u_n$ and
$u_c$, it does not depend on $u_c$. Thus there is a function $\omega$
with
\begin{equation}\label{eq:E}
D\mu_b(v)\big[P_vWu\big]-W\,P_u\mu_b(u)=\omega(v)\qquad\text{for all
}u,v\in\Sph .
\end{equation}

We now derive the consequences of \eqref{eq:E}. We write
$\Phi(v)=D\mu_b(v)P_vW$ and $\psi(u)=WP_u\mu_b(u)$, so that
$\Phi(v)u-\psi(u)=\omega(v)$. Subtracting the equation at $v_0$ gives
\[(\Phi(v)-\Phi(v_0))u=\omega(v)-\omega(v_0)\qquad\text{for all
}u\in\Sph .\]
The left side is odd in $u$, so both sides vanish. Thus there are a
constant matrix $A$ and a constant vector $a$ with
\begin{equation}\label{eq:E12}
D\mu_b(v)\,P_vW=A,\qquad W\,P_u\mu_b(u)=Au+a\qquad(u,v\in\Sph).
\end{equation}

We now consider the gates. As in \eqref{eq:pairs}, with
$z_\gamma=\gamma\tp v$ and $w_\gamma=1/(1+\chi_\gamma)$, we have
\[\mu_b(v)=p(v)-\sum_{\gamma\in\Gamma_+}z_\gamma w_\gamma\Theta_\gamma
v,\qquad
\Theta_\gamma=\Delta_\gamma+\Delta_{-\gamma},\qquad
p(v)=\sum_{\Gamma_+}z_\gamma\Delta_\gamma v .\]
Since $Dw_\gamma[y]=-(\gamma\tp y)(w_\gamma-w_\gamma^2)$, this gives
\[D\mu_b(v)[y]=Dp(v)[y]-\sum_{\gamma\in\Gamma_+}\Big[(\gamma\tp
y)(1-z_\gamma)w_\gamma\Theta_\gamma v+z_\gamma
(\gamma\tp y)\,w_\gamma^2\,\Theta_\gamma v+z_\gamma
w_\gamma\Theta_\gamma y\Big].\]
Suppose for contradiction that some $\Theta_\gamma\neq0$, and choose
$\gamma_0$ of largest norm among those. The residue of order two of
the first equation of \eqref{eq:E12} along $\fp_{\gamma_0}$ is
\[(\gamma_0\tp v)\,(\gamma_0\tp
P_vWx)\,\Theta_{\gamma_0}v=0\qquad\text{for all }x,\]
as functions of $v\in\Qc$. The variety $\Qc$ is irreducible, so either
$\Theta_{\gamma_0}v=0$ on $\Qc$, which is excluded, or
$W\tp P_v\gamma_0=0$ on $\Qc$. The latter states that
$d\,W\tp\gamma_0=(\gamma_0\tp v)W\tp v$. At $v\perp\gamma_0$ it gives
$W\tp\gamma_0=0$, and then $W\tp v=0$ wherever $\gamma_0\tp v\neq0$,
so
$W=0$, which is also excluded. Thus all $\Theta_\gamma$ vanish, and
$\mu_b=p$ is a quadratic map on $\R^d$.

Finally, we consider the quadratic part. We write
$\mu_b(v)=\beta(v,v)$ with $\beta$ symmetric and bilinear. Then the
first equation of \eqref{eq:E12} reads $2\beta(v,P_vWx)=Ax$. The left
side is odd in $v$, so $A=0$, and $\beta(v,P_vy)=0$ for $y$ in the
image of $W$. For such $y\neq0$, this means
\[|v|^2\beta(v,y)=(v\tp y)\beta(v,v)\qquad\text{on }\R^d .\]
The linear form $v\tp y$ does not divide $|v|^2$, so it divides
$\beta(v,y)$. Thus $\beta(v,y)=(v\tp y)\,b$, and then
$\beta(v,v)=|v|^2b$, for a vector $b$. Now the second equation of
\eqref{eq:E12} reads
\[d\,Wb-(u\tp b)Wu=a\qquad\text{on }\Sph .\]
Suppose for contradiction that $b\neq0$. Then the left side at
$u\perp b$ shows that $a=d\,Wb$, so $(u\tp b)Wu=0$ on $\Sph$, and
$W=0$. This is excluded, so $b=0$ and $\mu_b=0$.

Thus we have that $\mu_b=0$ for all $b$, that is, $m_r=m''_r$ for
$1\leq r\leq D$.
\end{proof}
\begin{remark}[The pair that is not used]\label{rem:NN}
We note that in each pair above, the two atoms have divisors in
different blocks of the torus, which is what makes the iterated
residue possible. For two neurons both divisors lie in the block
$\Lneu{n}$, and the method does not apply. This is the reason a block
requires a head (in the form of an anchor) to be separated from its
neighbors (\S\ref{sec:noanchor}).
\end{remark}

%% file: appendix/D-part-one.tex
In this appendix, we prove Theorem~\ref{thm:sublayers}. The first
three steps find the frame of the stream, and are common to the two
cases. After them, the two cases use the first-order and second-order
results of Appendices~\ref{sec:first} and~\ref{sec:second} in
different ways.

\subsection{The frame}\label{sec:frame}
We write $\Phi_{\theta,L,\eps}(X)=L\,N_\eps(x^{(D)}_n)$ for the stack
and read-out on $X\in\R^{d\times n}$, so that
$f_p(Z)_n=\Phi_{\theta,L,\eps}(EZ)$. For probabilities, we compose
everything with the projection $\R^v\to\R^v/\R\one$, which is
injective on $L(\R^d)$ by \textup{(A1)} (we do not repeat this in what
follows).

\emph{Step 1: $E'=TE$.} Let $z_0\in\ker E$ and $w=E'z_0$. Adding
$\tau z_0$ to the last column of $Z$ leaves $f_p(Z)_n$ invariant. In
the decoder $p'$, it adds $\tau w$ to the stream at the last position.
Note that every sublayer adds a vector that is bounded independently
of $\tau$, as normalized vectors have norm at most $\sqrt d$. Suppose
for contradiction that $w\neq0$. Then the output of $p'$ on the
modified input tends to $L'N_0(w)$ as $\tau\to\infty$, so $f_p(Z)_n$
would not depend on $Z$. However
\[f_p(\rho Z)_n\to L\,N_0(Ez_n)\qquad\text{as }\rho\to\infty,\]
which is not constant. Thus we have that $\ker E\subset\ker E'$, and
since $E$ is onto, $E'=TE$ for some $T\in\R^{d\times d}$. This implies
$\Phi_{\theta',L',\eps}(TX)=\Phi_{\theta,L,\eps}(X)$ for all $X$.

\emph{Step 2: order zero.} We let the norm of the input tend to
infinity, as in \eqref{eq:readout} at $t=0$. This gives
\[L'N_0(Tx)=L\,N_0(x)\qquad\text{whenever }Tx\neq0.\]
Here $T\neq0$, as $f_p$ is not constant. The right side determines $x$
up to a positive factor, while the left side takes the same value at
$x$ and at $x+k$ for $k\in\ker T$. Thus $T$ is injective. Then $L'T$
and $L$ have the same image, and we have
\[L^+L'T\,x=\tfrac{|Tx|}{|x|}\,x,\]
where $L^+$ is a left inverse of $L$. A linear map for which every
vector is an eigenvector is a multiple of the identity, so
$|Tx|=\alpha|x|$. Thus $T=\alpha R$ with $\alpha>0$ and $R\in O(d)$,
and $L'=LR\tp$ (for probabilities, $L'=LR\tp+\one c\tp$).

\emph{Step 3: conjugation.} Let $\theta''$ be obtained from $\theta'$
by
\[Q,K,g,\ell\mapsto R\tp Q,R\tp K,R\tp g,R\tp\ell,\qquad P\mapsto
PR,\qquad O,c\mapsto\alpha^{-1}R\tp
O,\alpha^{-1}R\tp c .\]
Since $N_\eps(\alpha Rx)=R\,N_{\eps/\alpha^2}(x)$, induction over the
sublayers gives
$\Phi_{\theta',L',\eps}(\alpha RX)=\Phi_{\theta'',L,\eps''}(X)$ with
$\eps''=\eps/\alpha^2$. Thus we have
\[\Phi_{\theta'',L,\eps''}=\Phi_{\theta,L,\eps}\quad\text{on
}\R^{d\times n}.\]

We note that these three steps only use \textup{(A1)} for $p$, and
place no assumptions on $p'$ (which may be of any widths). Now suppose
that both decoders are tied, so that $L=E\tp$ and $L'=E'^{\top}$. Then
Step~2 gives $\alpha E\tp R\tp=E\tp R\tp+\one c\tp$. If $\alpha\neq1$,
then $LR\tp=(\alpha-1)^{-1}\one c\tp$ has rank at most one, which is
impossible. Thus $\alpha=1$ and $c=0$.

The stack $\theta''$ is the conjugate of $\theta'$: specifically, its
sublayers are
\[a''_b(U)=\alpha^{-1}R\tp a'_b(RU),\qquad m''_b(v)=\alpha^{-1}R\tp
m'_b(Rv).\]
Thus \eqref{eq:conj} states that $\theta''$ and $\theta$ have the same
sublayers. This, together with $\alpha=1$ when $\eps>0$, is what
remains to be shown.

\subsection{Generic decoders: case
\textup{(ii)}}\label{sec:proofgeneric}
Here $p$ satisfies \textup{(A2)--(A4)}, $\theta''$ has the numbers of
heads and neurons of $\theta$, $n\geq3$ and $\eps\geq0$.

\emph{Step 4: first order.} Both sides are analytic in $t$ on inputs
$\rho U$, so the coefficients of \eqref{eq:readout} agree. As $L$ is
injective, the coefficient of $t$ gives
\[P_{u_n}G_{\theta''}(U)_n=P_{u_n}G_\theta(U)_n .\]
By Corollary~\ref{cor:atoms}, $\theta''$ has the same atoms as
$\theta$. For the heads, this means the same $V$, the same
$M^{(\delta)}$ for $-(n-1)\leq\delta\leq-1$, and the same
$\sym M^{(0)}$. The value of a head at any position of a sequence of
length $n$ (and its derivative there) depends on no other data. Thus
the atoms of the two stacks are the same functions, and in particular
$G_{\theta''}=G_\theta$.

\emph{Step 5: second order.} Now the coefficient of $t^2$ gives
\[P_{u_n}\big(C_\theta-C_{\theta''}\big)_n=\tfrac12(\eps-\eps'')\,u_n
.\]
The left side is orthogonal to $u_n$, so both sides vanish. When
$\eps>0$, this gives $\alpha=1$. By Corollary~\ref{cor:order} (whose
assumptions follow from \textup{(A2)--(A4)} and
Corollary~\ref{cor:headprime}), every atom lies in the same block of
$\theta$ and of $\theta''$.

Thus $\theta''$ has the atoms of $\theta$, as functions, in the same
blocks. Then we have that $a''_b=a_b$ and $m''_b=m_b$ for every $b$,
which is \eqref{eq:conj}. \qed

\subsection{Long contexts: case \textup{(i)}}\label{sec:prooflong}
Here $\eps>0$, $n\geq3d_k+1$, every block of $\theta$ has an anchor,
and $\theta''$ is of any widths.

We first show equality of the streams. After Step~3 we have
\[L\,N_{\eps''}\big(x^{(D)}_{\theta'',n}(X)\big)=L\,N_\eps
  \big(x^{(D)}_{\theta,n}(X)\big)\qquad\text{for
all }X,\]
with $\eps''=\eps/\alpha^2$. We may drop $L$ as it is injective
(modulo $\one$, for probabilities). Both sides are analytic in
$t=1/\rho$ on inputs $\rho U$, so the coefficients in
\eqref{eq:readout} agree. The coefficient of $t$ gives
$P_uG_{\theta''}(U)_n=P_uG_\theta(U)_n$. Now consider the inner
product of the coefficient of $t^2$ with $u$. Since $u\tp P_uC=0$ and
$u\tp P_uG=0$, it is
\[-\tfrac12|P_uG|^2-\tfrac12\eps d .\]
This only depends on the stack through $P_uG$, so $\eps''=\eps$ and
$\alpha=1$. Since $N_\eps$ is injective for $\eps>0$, we have that
\begin{equation}\label{eq:streams}
x^{(D)}_{\theta'',n}(X)=x^{(D)}_{\theta,n}(X)\qquad\text{for all
}X\in\R^{d\times n},
\end{equation}
and by \eqref{eq:expansion} the coefficients $G$ and $C$ of the two
streams agree at position $n$. This is exactly \eqref{eq:E0}.

We now consider the sublayers. By Proposition~\ref{prop:heads} we have
that $a''_b=a_b$ for every block, and by
Proposition~\ref{prop:mlps} that $m''_b=m_b$. This is \eqref{eq:conj}
with $\alpha=1$. \qed

\begin{figure}[htpb]
  \centering
  \includegraphics{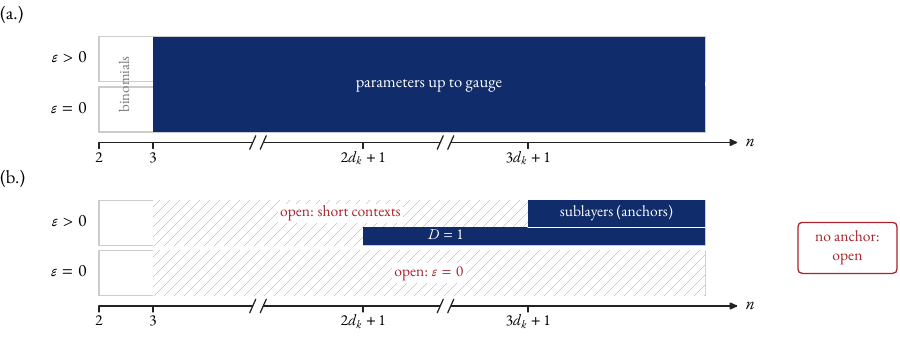}
  \caption{What the theorems cover, by context length $n$ and $\eps$.
  Cases: \textup{(a.)} First decoder generic, second of the same
  architecture (Theorem~\ref{thm:main}). \textup{(b.)} First decoder
  satisfying \textup{(A1)}, second of any widths
  (Theorem~\ref{thm:sublayers}\textup{(i)} and
  Corollary~\ref{cor:oneblock}). Without an anchor in every block, the
  question is open (Open problem~\ref{op:anchor}). Solid: proved.
  Hatched: open problems (\ref{op:short}
  and~\ref{op:eps0}).}\label{fig:map}
\end{figure}

\begin{proof}[Proof of Corollary~\ref{cor:oneblock}]
For $D=1$, the argument stops after \eqref{eq:totals}. Indeed, the
sums over the blocks are then the measures of the single block, and
Proposition~\ref{prop:sublayers} gives $a''_1=a_1$ and $m''_1=m_1$.
Note that Proposition~\ref{prop:indep} only requires $n\geq2d_k+1$,
and
that no anchor is used.
\end{proof}
\begin{remark}[What the two arguments use]\label{rem:twoproofs}
Case \textup{(ii)} uses the projected first-order term, one kind of
pair at second order, and two counting arguments: equally many atoms
in the two stacks (Corollary~\ref{cor:atoms}), and equally many in
each sublayer (Corollary~\ref{cor:order}). It works for $\eps=0$ and
from $n=3$ on. Case \textup{(i)} uses the streams themselves (which
requires $\eps>0$), two further kinds of pairs, and no counting. It
works at non-generic points and for a second network of any widths,
and it requires a long context as we place no assumptions on the heads
of that network. We note that a proof of \textup{(i)} for $\eps=0$, or
of \textup{(ii)} without counting, would unify them (this is Open
problem~\ref{op:eps0}). We summarize what the two cases cover in
Figure~\ref{fig:map}.
\end{remark}

%% file: appendix/D-without-anchors.tex
\begin{figure}[htpb]
  \centering
  \includegraphics{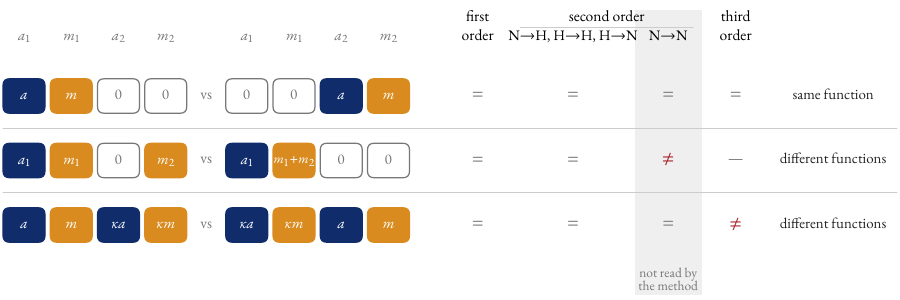}
  \caption{Three pairs of decoders in which some block has no anchor:
  a dead block, a block without heads, and proportional blocks. For
  each pair, the table marks the first order of the expansion at which
  the two decoders differ. In the first pair they compute the same
  function, so the sublayers are not determined. In the other two the
  functions differ, but only in a term that the residues of
  Appendix~\ref{sec:second} do not read.}\label{fig:noanchor}
\end{figure}

We note that Theorem~\ref{thm:sublayers}\textup{(i)} requires an
anchor in every block. The following three examples illustrate what
this assumption is for (see Figure~\ref{fig:noanchor}). In the first, the conclusion fails. In the
other two it very probably holds, but our argument does not reach it.

\paragraph{A dead block.} Suppose that all atoms of block $b$ are dead
(that is, each computes the zero function). Then the block is the
identity, and the decoder $(\dots,\mathrm{id},\theta_{b+1},\dots)$
computes the same function as $(\dots,\theta_{b+1},\mathrm{id},\dots)$
when the widths allow it. Thus the sublayers are not determined by the
function. This is the only failure of the conclusion that we know of.
If a single sublayer is identically zero, then its two neighbors are
sublayers of the same kind in a row. They are composed, not added, and
the next example shows what is then missing from the argument.

\paragraph{A block without heads.} Let $D=2$, and suppose block $2$
has no live head. The stacks with sublayers $(a_1,m_1,0,m_2)$ and
$(a_1,m_1+m_2,0,0)$ have the same first-order term and the same pairs
(head, head), (head, neuron) and (neuron, head). They differ in the
pair (neuron, neuron): the first has the term $Dm_2[P_Um_1]$ at second
order, and the second does not. Thus they are different functions,
but the residues of Appendix~\ref{sec:second} cannot tell them apart
(Remark~\ref{rem:NN}).

\paragraph{Proportional blocks.} Let $D=2$, and suppose block $2$ is
$\kappa$ times block $1$ (that is, the same score functions and gates,
with $O_h$ and $c_j$ multiplied by $\kappa\neq1$). The sublayers are
$(a,m,\kappa a,\kappa m)$, and exchanging the blocks gives
$(\kappa a,\kappa m,a,m)$. The first-order terms are both
$(1+\kappa)(a+m)$, and by \eqref{eq:expansion} we have
\[C=(1+\kappa+\kappa^2)\,Dm[P_Ua]+\kappa\big(Da[P_Ua]+Da[P_Um]
  +Dm[P_Um]\big)\]
for both orders. Thus the two streams agree up to $O(t^2)$, and the
two outputs up to $O(t^3)$, although the two functions differ (see
Appendix~\ref{sec:numerics}, part A: slope $-3$ in $\rho$ against $-2$
for unrelated blocks, and a difference of order one at $\rho=1$).
Every score function of this stack occurs in both blocks, so it has no
anchor. In particular, an argument that only uses the expansion to
second order cannot place the sublayers of this stack, while the
third order would.

\medskip
\noindent We remark that whether the conclusion holds for all decoders
in which no sublayer is identically zero is Open
problem~\ref{op:anchor}.

%% file: appendix/E-part-two.tex
By Part I, the function of a decoder determines its sublayers, and by
Proposition~\ref{prop:sublayers} a sublayer is the same as its
measures. What remains is a question about one sublayer at a time:
which parameters have a given head measure, or a given even part and
quadratic moment? At generic sublayers, the answer is one orbit of the
gauge transformations of that sublayer, which completes the proof of
Theorem~\ref{thm:main}. We then prove the consequences stated in
\S\ref{sec:statements}.

\subsection{Proofs of Theorems~\ref{thm:params} and~\ref{thm:main}}
\begin{lemma}[Realization of rotary heads with shared keys and
values]\label{lem:realization}
Assume \textup{(F)}. Let $(Q_h,O_h)_{h\leq H}$, $(K_g,P_g)_{g\leq G}$
satisfy the rank conditions of \textup{(A2)} and, if $H/G\geq2$, its
condition on column spaces. Let $(Q'_h,O'_h)$, $(K'_g,P'_g)$ be
parameters of the same shape, and let $\pi$ be a permutation of the
heads with
\[Q'_{\pi(h)}\cR_\delta K'^{\top}_{g(\pi(h))}=Q_h\cR_\delta
K_{g(h)}\tp\ \ (\delta=-1,-2),\qquad
O'_{\pi(h)}P'_{g(\pi(h))}=O_hP_{g(h)} .\]
Then $\pi$ maps groups to groups, and the primed parameters are
obtained from the others by \textup{(g1)} and \textup{(g3)}.
\end{lemma}
\begin{proof}
The row space of $M_h^{(-1)}=Q_h\cR_{-1}K_g\tp$ is the column space of
$K_g$, which has dimension $d_k$. It is contained in the column space
of $K'_{g(\pi(h))}$, so the two are equal. Thus if two heads lie in
different groups, their images under $\pi$ lie in different groups.
Both partitions have $G$ classes of the same size, so $\pi$ maps
groups to groups.

Now fix $h$, and write $g=g(h)$ and $g'=g(\pi(h))$. Equality of column
and row spaces gives $Q'_{\pi(h)}=Q_hA\tp$ and $K'_{g'}=K_gB$, with
$A$ and $B$ invertible, and
\[A\tp\cR_\delta B\tp=\cR_\delta\qquad(\delta=-1,-2).\]
Eliminating $B$ gives $A\tp\cR_{-1}=\cR_{-1}A\tp$. By \textup{(F)},
the eigenvalues of $\cR_{-1}$ are distinct and non-real, so its
commutant is $\cC^\times$, and $B=A^{-1}$. As $K_g$ is injective, $A$
only depends on the group. Finally, the row space of $V_h=O_hP_g$ is
that of $P_g$, and it lies in that of $P'_{g'}$. Thus
$P'_{g'}=B_gP_g$ with $B_g$ invertible, and then
$O'_{\pi(h)}=O_hB_g^{-1}$ as $P_g$ is onto.
\end{proof}
The content of the lemma is that $(\cR_{-1},K\tp,Q)$ is a minimal
realization of the sequence $\delta\mapsto M^{(\delta)}$ with
prescribed dynamics, such that it is unique up to the commutant of the
dynamics. Two offsets suffice, which is the second reason for
$n\geq3$. We note that it is the rotary counterpart of the
factorization gauge of a score matrix $M=QK\tp$ of a plain attention
layer \citep{konda2026identifiability}.

\begin{proof}[Proof of Theorem~\ref{thm:params}]
(a) The assumption implies \eqref{eq:first} for the heads of both
sublayers, with $W=V_h$ for the heads of $a$, $W=-V'_{h'}$ for those
of $a'$, and no neurons. By \textup{(A2)}, every score matrix of a
head $h$ of $a$ is non-zero, so its score system at position $n$ is
non-degenerate, and $V_h\neq0$. Now suppose for contradiction that two
heads of $a$ had the same partition function at $n$. Then they would
have the same $M^{(-1)}$ and $M^{(-2)}$ by
Corollary~\ref{cor:headprime} (as $n\geq3$), which is excluded. Thus
Theorem~\ref{thm:first}(a) gives $V_h=\sum V'_{h'}$, where the sum is
over the heads of $a'$ with $Z_{h',n}=Z_{h,n}$. These sets are
non-empty and disjoint for different $h$, and the two sublayers have
equally many heads. Thus each set is a single head $\pi(h)$, with
$V'_{\pi(h)}=V_h$ and, by Corollary~\ref{cor:headprime}, the same
$M^{(-1)}$ and $M^{(-2)}$. Then Lemma~\ref{lem:realization} gives
\textup{(g1)} and \textup{(g3)}.

(b) By Proposition~\ref{prop:sublayers}(b), we have that
$\sT'^+=\sT^+$ and $q'=q$. The even part of $m$ has the atoms
$(\{\pm g_j\},T_j)$, with pairwise different classes and $T_j\neq0$.
Thus each class contains a neuron of $m'$, and as $m'$ has the same
number of neurons, it contains exactly one. In other words, the
neurons of $m'$ are $(\sigma_jg_j,T_j)$ with signs $\sigma_j$. Then
\[q'-q=-2\sum_{\sigma_j=-1}(g_j\tp v)T_jv\]
vanishes, so by the assumption on quadratic maps no sign is negative.
Finally, $c'_j\ell'^{\top}_j=c_j\ell_j\tp$ with non-zero factors gives
\textup{(g2)}, up to the permutation \textup{(g3)}.
\end{proof}
\begin{proof}[Proof of Theorem~\ref{thm:main}]
Let $R$, $\alpha$, $c$ be as in
Theorem~\ref{thm:sublayers}\textup{(ii)}. We apply to $p'$ the inverse
of \textup{(g4)} with $R$, the inverse of \textup{(g5)} with $c$ and,
if $\alpha\neq1$, the inverse of \textup{(g6)} with $\alpha$. In the
last case $\eps=0$ and the decoders are untied, so \textup{(g6)} is
available. The result has $E'=E$, $L'=L$, $a'_b=a_b$ and $m'_b=m_b$
for every block. By \textup{(A2)} and \textup{(A3)},
Theorem~\ref{thm:params}(a) applies to each attention sublayer. Note
that \textup{(A4)} contains the assumption of
Theorem~\ref{thm:params}(b), as the zero map is of the form
$(w\tp v)v$. Thus the blocks of $p'$ are obtained from those of $p$ by
\textup{(g1)--(g3)}, and $p'\in\cG\,p$. If both decoders are tied,
then $\alpha=1$ and $c=0$.
\end{proof}
\begin{proof}[Proof of Corollary~\ref{cor:generic}]
(a) Theorem~\ref{thm:sublayers}\textup{(i)} gives \eqref{eq:conj}
with $\alpha=1$, and we apply the inverse of \textup{(g4)} and
\textup{(g5)} as above. Then Theorem~\ref{thm:params}(a) applies by
\textup{(A2)} and \textup{(A3$'$)}, and Theorem~\ref{thm:params}(b)
applies by \textup{(A4$'$)}.

(b) This is Theorem~\ref{thm:sublayers}\textup{(i)} in the form
\eqref{eq:conjmeasures}. By \textup{(A3$'$)} and \textup{(A4$'$)}, the
measures of $p$ have one atom for each head and each neuron. Thus in
$p'$ every class has the value of an atom of $p$ or the value zero.
\end{proof}

\subsection{The parameter map factors through atoms}
Recall the space $\cP$, the open subset $\cP^\circ$ and the data
$\mathrm{at}(p)$ of \S\ref{sec:statements}. We prove
Corollary~\ref{cor:atomspace} through the following lemma.

\begin{lemma}[The differential where the fibers are
orbits]\label{lem:constrank}
Let $\Theta\subset\R^P$ be open. For $\theta\in\Theta$ and $X$ in a
set of inputs, let $\Phi_\theta(X)\in\R^m$ be continuously
differentiable in $\theta$. Let a Lie group $\Gamma$ act smoothly on
$\Theta$, and let $\Theta_0\subset\Theta$ be a non-empty open set such
that for every $\theta\in\Theta_0$, the orbit $\Gamma\theta$ has
dimension $\gamma$ and
$\{\theta'\in\Theta:\Phi_{\theta'}=\Phi_\theta\}=\Gamma\theta$. Then
there is a dense open subset $\Theta_1\subset\Theta_0$ such that for
every $\theta\in\Theta_1$
\[\{\tau\in\R^P:\ D_\theta\Phi_\theta(X)[\tau]=0\ \text{for all
}X\}=T_\theta(\Gamma\theta),\]
and there are finitely many inputs $X_1,\dots,X_r$ at which the
Jacobian of $\theta\mapsto(\Phi_\theta(X_i))_{i\leq r}$ has rank
$P-\gamma$.
\end{lemma}
\begin{proof}
For a finite set $\mathcal X$ of inputs, let $J_{\mathcal X}(\theta)$
be the Jacobian of $\theta\mapsto(\Phi_\theta(X))_{X\in\mathcal X}$.
On $\Theta_0$, the function $\Phi$ is constant along orbits. Thus the
kernel of $J_{\mathcal X}(\theta)$ contains $T_\theta(\Gamma\theta)$,
and its rank is at most $P-\gamma$.

Now let $W\subset\Theta_0$ be open and non-empty, and let $r$ be the
largest rank of $J_{\mathcal X}(\theta)$ over $\theta\in W$ and all
finite $\mathcal X$, attained at $(\theta_1,\mathcal X^*)$. Let
$W_1\subset W$ be the open set where $J_{\mathcal X^*}$ has rank $r$.
On $W_1$, adding a further input $X$ does not raise the rank, so we
have
\[\ker J_{\mathcal X^*}(\theta)\subset\ker
D_\theta\Phi_\theta(X)\qquad\text{for all }\theta\in W_1\text{ and all
}X.\]
By the constant rank theorem, the fiber of
$\theta\mapsto(\Phi_\theta(X))_{X\in\mathcal X^*}$ through $\theta_1$
is, near $\theta_1$, a connected submanifold $S$ of dimension $P-r$
whose tangent spaces are the kernels of $J_{\mathcal X^*}$. Along $S$
every $\Phi_\theta(X)$ has zero derivative, so $S$ lies in
\[\{\theta':\Phi_{\theta'}=\Phi_{\theta_1}\}=\Gamma\theta_1 .\]
The orbit is the image of a manifold of dimension $\gamma$ with
countably many components under a smooth map, so it contains no
submanifold of larger dimension. Thus $P-r\leq\gamma$, which implies
$r=P-\gamma$. Then on $W_1$ the kernel of $J_{\mathcal X^*}$ has
dimension $\gamma$, and thus it equals $T_\theta(\Gamma\theta)$. As it
is contained in the kernel of every $D_\theta\Phi_\theta(X)$, and
contains the common kernel, the displayed equality holds on $W_1$.

Finally, the set of $\theta\in\Theta_0$ at which some
$J_{\mathcal X}$ has rank $P-\gamma$ is open, and by the above it
meets every $W$.
\end{proof}

\begin{figure}[htpb]
  \centering
  \includegraphics{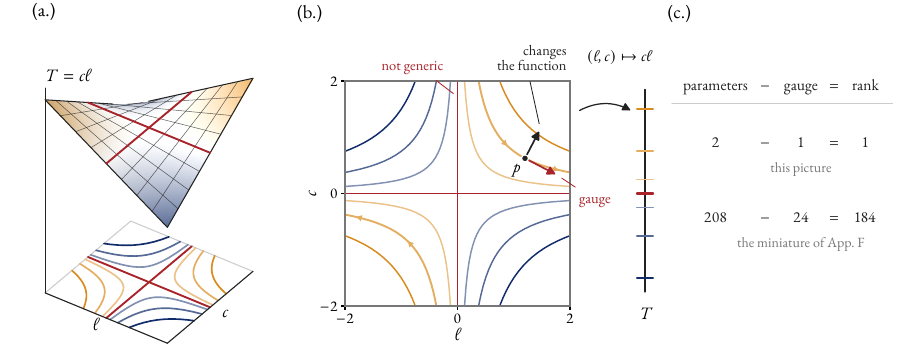}
  \caption{The smallest gauge orbit: one neuron in dimension one, with
  input weight $\ell$ and output weight $c$. \textup{(a.)},
  \textup{(b.)} The function only depends on $T=c\ell$. Each fiber
  with $T\neq0$ is one orbit of the scaling
  $(\ell,c)\mapsto(\lambda\ell,\lambda^{-1}c)$, and the kernel of the
  differential is its tangent. The fiber $T=0$ is larger and singular.
  \textup{(c.)} The same count for the full decoder, on the miniature
  of \S\ref{sec:numfibers}.}\label{fig:orbits}
\end{figure}

\begin{proof}[Proof of Corollary~\ref{cor:atomspace}]
(a) This is Theorem~\ref{thm:main}.

(b) Suppose that $\gamma\in\cG$ fixes $p$. Then $R=I$ as $E$ is onto.
The permutation is trivial, as the atoms of a block are pairwise
different by \textup{(A3)} and \textup{(A4)}. Then $A$, $B$ and
$\lambda$ are trivial, as $Q_h$ and $P_g$ are of full rank and
$\ell_j\neq0$. The fibers are orbits by Theorem~\ref{thm:main}.

(c) We apply Lemma~\ref{lem:constrank} with $\Theta=\cP$,
$\Theta_0=\cP^\circ$, the group $\cG$, and $\Phi_p(Z)=f_p(Z)_n$ for
$Z\in\R^{v\times n}$, which is smooth in $p$ as $\eps>0$. By (b), the
orbits have dimension $\dim\cG$. A block has
$(H+G)(dd_k+dd_v)+3dJ$ parameters, and
\[\dim\cG=D\big(G(d_k+d_v^2)+J\big)+\tbinom d2,\]
which gives the formula (see Figure~\ref{fig:orbits} for the case of
one neuron, and for the same count on the miniature).
\end{proof}

\subsection{Tied embeddings pin the frame of the stream}
\begin{figure}[htpb]
  \centering
  \includegraphics{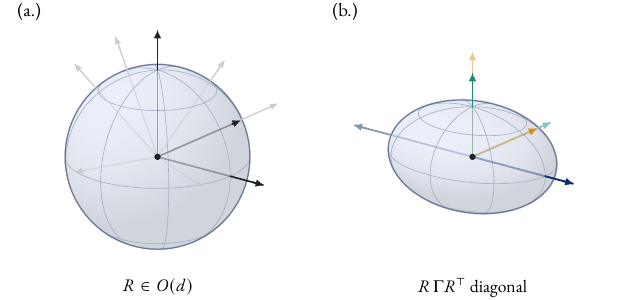}
  \caption{\textup{(a.)} Untied: every orthogonal change of frame
  $R\in O(d)$ of the residual stream is a gauge transformation.
  \textup{(b.)} Tied with a gain $\Gamma$ whose entries are pairwise
  different, drawn as the ellipsoid $x\tp\Gamma x=1$ for
  $\Gamma=\mathrm{diag}(1,1.8,3)$. The frame is fixed up to the order
  and the signs of its axes, and the pale axes are its image under one
  signed permutation.}\label{fig:tied}
\end{figure}

\begin{proof}[Proof of Proposition~\ref{prop:tiedgain}]
By Theorem~\ref{thm:main}, we have that $E'=RE$ and
$E'^{\top}\Gamma'=E\tp\Gamma R\tp+\one c\tp$, with $c=0$ for logits.
Thus
\[E\tp(R\tp\Gamma'-\Gamma R\tp)=\one c\tp .\]
If $c\neq0$, this puts $\one$ in the image of $E\tp$, and thus of $L$,
which contradicts \textup{(A1)}. As $E\tp$ is injective, we have that
$R\tp\Gamma'=\Gamma R\tp$. Finally, an orthogonal matrix that
conjugates a diagonal matrix with distinct entries to a diagonal
matrix permutes the coordinate axes (see Figure~\ref{fig:tied}).
\end{proof}

%% file: appendix/F-experiments.tex
\providecommand{\sn}[2]{#1\cdot10^{#2}}

This appendix has two parts. In \S\ref{sec:numrandom} and
\S\ref{sec:numfibers} we check the model and the statements at random
parameters of small decoders. In \S\ref{sec:num-audit} to
\S\ref{sec:num-rank} we give the protocols and the full results of the
four experiments of \S\ref{sec:checks}. For the experiments, the code,
the instructions it was run from and the raw output of every run are
in the folder \texttt{experiments/} that accompanies this paper. We
fixed the thresholds, the models and the settings of each experiment
in those instructions before the run, and we report every departure
from them. All runs are in double precision on one NVIDIA A100 with
80~GB, with \texttt{torch}~2.8.0 and \texttt{transformers}~5.24.1.

\subsection{Checks at random points}\label{sec:numrandom}

The scripts we refer to are in the folder \texttt{checks/} that
accompanies this paper, each with the output of the run reported
here. The script \texttt{arch.py} is the reference implementation of
the model, and \texttt{canon.py} and \texttt{token\_rank.py} are
helpers. All five scripts were rerun on 30 November 2026, and
reproduced their stored outputs exactly. Ranks are numerical ranks of
Jacobians, which we compute with complex-step derivatives or automatic
differentiation in double precision, with relative threshold
$10^{-9}$. We note that in every Jacobian rank reported, the gap
between the last retained and the first discarded singular value
exceeds $10^{10}$.
\begin{center}\small
\begin{tabularx}{\textwidth}{@{}p{0.27\textwidth}X@{}}
\toprule
Script & Result\\
\midrule
\texttt{leeyang\_checks.py} & Factorizations: $3+X^a+Y^b$ and
$2+X^2+Y^2+W^4$ are irreducible over $\mathbb Q(\ii)$
for the exponents tried, and $X-e^{\ii\pi/a}$ divides $1+X^b$ exactly
when
$b/a$ is an odd integer, for $a\leq12$,
$|b|\leq12$. Tangential relations among gated neurons with gates $\pm
g_1$, $\pm g_2$, $2g_1$, $3g_1$, $g_3$: the
number found equals the dimension of the solution space described by
Theorem~\ref{thm:first}(b),(c), namely
$9$, $10$, $11$ for $d=2,3,4$ (for $d=2$ the system is ill-conditioned
and the count was confirmed with
$50$ digits).\\[3pt]
\texttt{weak\_hypotheses.py} & Ranks for $n=2,3,4$ on the miniature of
\S\ref{sec:numfibers}: $184$ at generic points, and $184$ at the
rational coincidences $g_{j'}=2g_j$, $M_{h'}=2M_h$, $M_{h'}=-M_h$,
$M_{h''}=M_h+M_{h'}$, which satisfy \textup{(A1)--(A4)}.\\[3pt]
\texttt{nongeneric\_fibers.py} & Appendices~\ref{sec:second}
and~\ref{sec:proof}: parts A to C of \S\ref{sec:numfibers} (parts C
to E of the script).\\[3pt]
\texttt{arch\_checks.py} & Rank $=\dim\cP-\dim\cG$ for rotary,
grouped, tied, $\eps>0$ and combined
variants, including a two-block LLaMA-style miniature (rank
$188=216-28$).\\[3pt]
\texttt{hf\_llama\_gauge.py} & The model of \S\ref{sec:model} equals
\texttt{LlamaForCausalLM} to $8\cdot10^{-14}$ in
logits on three small configurations. Ten random elements of $\cG$,
combined with changes of the gains, change
the logits by at most $3\cdot10^{-13}$. Rank with respect to stored
parameters: untied $738=856-118$, tied $678=760-82$, two seeds each,
as predicted by
Theorem~\ref{thm:main} with \S\ref{sec:effective}, and by
Proposition~\ref{prop:tiedgain}.\\
\bottomrule
\end{tabularx}
\end{center}
We note that the stock \texttt{transformers} code computes the
normalization and the rotary angles in single precision, regardless of
the precision of the model. With that code, the first two results of
\texttt{hf\_llama\_gauge.py} hold to $5\cdot10^{-6}$ and
$2\cdot10^{-5}$. The figures above are with the same formulas
evaluated in double precision.

\subsection{Second-order checks on a miniature}\label{sec:numfibers}
The script \texttt{nongeneric\_fibers.py} uses the reference
implementation \texttt{arch.py} with the following configuration:
$d=4$, $v=5$, two blocks, two heads in one key-value group,
$d_k=d_v=2$, three neurons per block, rotary positions with one
frequency, a causal mask, and $\eps=10^{-2}$. Then $P=208$,
$\dim\cG=24$, and the generic rank is $184$. For this model, we have
$3d_k+1=7$.

\paragraph{A. Exchange of two blocks.} We compare the logits of the
two orders on inputs $\rho Z$, for two unrelated blocks and for two
proportional blocks ($\kappa=0.6$):
\begin{center}\small
\begin{tabular}{@{}rcc@{}}
\toprule
$\rho$ & unrelated blocks & proportional blocks\\
\midrule
$10$ & $5.5\cdot10^{-1}$ & $3.2\cdot10^{-1}$\\
$100$ & $8.8\cdot10^{-3}$ & $2.7\cdot10^{-4}$\\
$1000$ & $1.0\cdot10^{-4}$ & $6.1\cdot10^{-7}$\\
$10000$ & $1.0\cdot10^{-6}$ & $6.4\cdot10^{-10}$\\
\midrule
slope between the last two rows of the script & $-2.00$ & $-2.99$\\
\bottomrule
\end{tabular}
\end{center}
An exchange of blocks leaves the sums \eqref{eq:totals} invariant.
Thus the streams agree at first order and the outputs differ at order
$t^2$, and for proportional blocks they differ at order $t^3$
(\S\ref{sec:noanchor}). At $\rho=1$, the proportional pair differs by
$5.8$ in the logits.

\paragraph{B. The pairs (head, head) and (head, neuron).} We built two
pairs of decoders with the same first-order term, such that their
second-order terms only differ in the pairs of atoms used in
\S\S\ref{sec:HH}--\ref{sec:HN}, and not in \S\ref{sec:NH}. In the
first pair, block $1$ has no live neurons, and a fraction of every
head class of block $2$ is moved to block $1$. Then the sums
\eqref{eq:totals} and all pairs (neuron, head) and (head, neuron) are
left invariant, and only the tensors $\Pi(s,s')$ of
Lemma~\ref{lem:HH} differ. In the second pair, a quadratic map
$|v|^2b$ is added to the feed-forward sublayer of block $1$ and
subtracted in block $2$, written with $2d$ neurons in each block. On
inputs $\rho Z$ the logits differ with slopes $-1.99$ and $-2.03$ in
$\rho$ (that is, at second order), as Lemma~\ref{lem:HH} and
Proposition~\ref{prop:mlps} require. We note that a slope of $-3$
would have contradicted them.

\paragraph{C. Lemma~\ref{lem:linalg}.} For $D=2,\dots,32$, the
eigenvalues of $U_D-U_D\tp$ agree with $\ii\cot(\pi(2k-1)/2D)$ to
$10^{-13}$ and are simple, and the vector $\one$ has a non-zero
component on every eigenvector.

\subsection{Audits of released checkpoints}\label{sec:num-audit}

\paragraph{Checkpoints.} We audited the six checkpoints of
Table~\ref{tab:audit-shapes}. We chose them before the run as released
decoders of the architecture of \S\ref{sec:decoder} without biases,
over a range of sizes, with one tied checkpoint and with both grouped
and ungrouped heads. We note that two of them (Phi-3-mini-4k and
Mistral-7B) are evaluated by recent versions of the library with a
sliding attention window. Inside the window they compute the function
of \S\ref{sec:decoder}, so we take the window as their context length.

\begin{table}[htpb]\centering\small
\begin{tabular}{@{}lrrrrrrrr@{}}
\toprule
Checkpoint & $D$ & $d$ & $H$ & $G$ & $d_k$ & $J$ & $n$ & $3d_k+1$ \\
\midrule
\texttt{HuggingFaceTB/SmolLM2-135M} (tied) & $30$ & $576$ & $9$ & $3$ & $64$ & $1536$ & $8192$ & $193$ \\
\texttt{TinyLlama/TinyLlama-1.1B-Chat-v1.0} & $22$ & $2048$ & $32$ & $4$ & $64$ & $5632$ & $2048$ & $193$ \\
\texttt{deepseek-ai/deepseek-coder-1.3b-base} & $24$ & $2048$ & $16$ & $16$ & $128$ & $5504$ & $16384$ & $385$ \\
\texttt{microsoft/Phi-3-mini-4k-instruct} & $32$ & $3072$ & $32$ & $32$ & $96$ & $8192$ & $2047$ & $289$ \\
\texttt{01-ai/Yi-6B} & $32$ & $4096$ & $32$ & $4$ & $128$ & $11008$ & $4096$ & $385$ \\
\texttt{mistralai/Mistral-7B-v0.1} & $32$ & $4096$ & $32$ & $8$ & $128$ & $14336$ & $4096$ & $385$ \\
\bottomrule
\end{tabular}
\caption{The six audited checkpoints, in the notation of
\S\ref{sec:decoder}. All have $\eps>0$ ($10^{-5}$, and $10^{-6}$ for
deepseek-coder), and $n\geq 3d_k+1$.}\label{tab:audit-shapes}
\end{table}

\paragraph{Margins.} The audit only reads the weights, and requires no
forward pass. We compute all quantities on effective parameters (see
\S\ref{sec:effective}), such that a margin of $0$ is an exact
violation. Specifically, the margins are the following:
\begin{itemize}
\item[\textup{(F)}] The smallest distance between two of the $d_k$
numbers $e^{\pm\ii\omega_i}$.
\item[\textup{(A1)}] The ratio $s_{\min}/s_{\max}$ of the singular
values of $E$ and of $L$, and the relative distance of $\one$ from
$L(\R^d)$.
\item[\textup{(A2)}] The ratio $s_{\min}/s_{\max}$ of every $Q_h$,
$K_g$, $O_h$, $P_g$, and the smallest sine of the largest principal
angle between the column spaces of two $K_g$ of one block.
\item[\textup{(A3)}] The smallest relative distance between the pairs
$\big(M_h^{(-1)},M_h^{(-2)}\big)$ of two heads of the decoder.
\item[\textup{(A4)}] Three margins: the smallest norm of a $g_j$,
$\ell_j$, $c_j$ over the median norm, the smallest value of
$\min(|g_j-g_{j'}|,|g_j+g_{j'}|)/\max(|g_j|,|g_{j'}|)$ over all pairs
of neurons of the decoder, and (for the condition on quadratic maps)
the smallest eigenvalue of the normalized Gram matrix of the tensors
$c_j\otimes\sym(g_j\ell_j\tp)$ together with the $d$ tensors of the
maps $v\mapsto v_a v$. We note that if this eigenvalue is positive,
then the tensors are linearly independent, which implies that no sum
over a set of the neurons is of the form $v\mapsto(w\tp v)\,v$.
\end{itemize}
The verdict for a margin is \textsc{fail} below $10^{-10}$,
\textsc{near} below $10^{-3}$, and \textsc{pass} otherwise. The
exceptions are \textup{(F)} and the context length, which are
properties of the architecture and only pass or fail. Note that the
assumptions concern the stored numbers in exact arithmetic. Thus two
atoms that coincide only up to the rounding of the stored weights are
not a violation, and the audit flags the closest pairs of heads and of
gates whose margin is at most ten times the relative spacing of the
stored number format.

\paragraph{Results.} We find that no margin fails, and that
\textup{(F)} and the context length pass for all six checkpoints. The
overall verdict of every checkpoint is \textsc{near}, which in every
case comes from the rank conditions of Table~\ref{tab:audit-rank}:
from \textup{(A2)} in all six, and additionally from the rank of $L$
in Yi-6B and Mistral-7B. In these two checkpoints the spectrum of $L$
has one singular value at $\sn{4.5}{-7}$ and $\sn{1.3}{-8}$ of the
largest respectively, where the next smallest is $\sn{1.4}{-2}$ and
$\sn{5.0}{-3}$. The sines between the column spaces of the $K_g$ are
at least $0.9996$. The margins that exclude coincidences (see
Table~\ref{tab:audit-coinc}) all pass, and no closest pair is flagged
as within the resolution of the stored weights. Additionally, no
$g_j$, $\ell_j$ or $c_j$ is zero or below $10^{-3}$ of the median
norm.

\begin{table}[htpb]\centering\small
\setlength{\tabcolsep}{2.3pt}
\begin{tabular}{@{}l>{$}c<{$}>{$}c<{$}>{$}c<{$}>{$}c<{$}>{$}c<{$}>{$}c<{$}>{$}c<{$}rr@{}}
\toprule
 & \multicolumn{3}{c}{\textup{(A1)}} & \multicolumn{4}{c}{\textup{(A2)}: smallest $s_{\min}/s_{\max}$} & \multicolumn{2}{c}{below $10^{-3}$} \\
\cmidrule(lr){2-4}\cmidrule(lr){5-8}\cmidrule(l){9-10}
Checkpoint & \text{$E$} & \text{$L$} & \one & Q_h & K_g & O_h & P_g & $Q_h$ & $K_g$ \\
\midrule
SmolLM2 & \sn{9.1}{-3} & \sn{1.1}{-2} & \sn{2.8}{-2} & \sn{6.2}{-4} & \sn{3.5}{-3} & \sn{7.4}{-2} & \sn{1.1}{-1} & $3/270$ & $0/90$ \\
TinyLlama & \sn{8.3}{-2} & \sn{1.9}{-2} & \sn{2.0}{-1} & \sn{2.7}{-5} & \sn{2.3}{-5} & \sn{7.4}{-2} & \sn{6.5}{-2} & $36/704$ & $5/88$ \\
deepseek-coder & \sn{5.3}{-2} & \sn{5.8}{-3} & \sn{3.6}{-3} & \sn{1.4}{-4} & \sn{1.5}{-4} & \sn{2.0}{-4} & \sn{7.3}{-4} & $6/384$ & $8/384$ \\
Phi-3-mini & \sn{6.8}{-2} & \sn{1.4}{-3} & \sn{1.5}{-2} & \sn{5.6}{-5} & \sn{5.9}{-5} & \sn{1.8}{-3} & \sn{5.8}{-3} & $52/1024$ & $57/1024$ \\
Yi-6B & \sn{4.3}{-2} & \sn{4.5}{-7} & \sn{1.3}{-1} & \sn{6.0}{-5} & \sn{1.0}{-4} & \sn{2.3}{-2} & \sn{7.5}{-2} & $62/1024$ & $8/128$ \\
Mistral-7B & \sn{3.3}{-2} & \sn{1.3}{-8} & \sn{1.8}{-1} & \sn{3.2}{-5} & \sn{5.2}{-5} & \sn{1.8}{-3} & \sn{7.1}{-3} & $58/1024$ & $14/256$ \\
\bottomrule
\end{tabular}
\caption{The rank conditions on the six checkpoints. Columns $E$ and
$L$ are ratios $s_{\min}/s_{\max}$, and column $\one$ is the relative
distance of $\one$ from $L(\R^d)$. The last two columns count the
$Q_h$ and the $K_g$ whose ratio is below $10^{-3}$ (among the $O_h$
and $P_g$ only one of each, in deepseek-coder, is below). The median
ratio of the $Q_h$ is between $0.10$ and $0.18$ in every checkpoint,
and that of the $K_g$ between $0.085$ and
$0.16$.}\label{tab:audit-rank}
\end{table}

\begin{table}[htpb]\centering\small
\begin{tabular}{@{}l>{$}c<{$}>{$}c<{$}>{$}c<{$}>{$}c<{$}>{$}c<{$}@{}}
\toprule
 & & \text{\textup{(A3)}} & \multicolumn{3}{c}{\textup{(A4)}} \\
\cmidrule(l){4-6}
Checkpoint & \text{\textup{(F)}} & \text{closest heads} & \text{norms} & \text{closest gates} & \text{quadratic maps, per block} \\
\midrule
SmolLM2-135M & \sn{6.2}{-6} & 0.43 & 0.24 & 0.18 & 0.25 \\
TinyLlama-1.1B & \sn{4.4}{-5} & 0.36 & 0.19 & 0.34 & 0.41 \\
deepseek-coder-1.3b & \sn{5.9}{-7} & 0.68 & 0.36 & 0.28 & 0.27 \\
Phi-3-mini-4k & \sn{2.6}{-5} & 0.49 & 0.080 & 0.31 & 0.018 \\
Yi-6B & \sn{6.9}{-8} & 0.28 & 0.11 & 0.35 & 0.50 \\
Mistral-7B-v0.1 & \sn{1.8}{-5} & 0.35 & 0.13 & 0.37 & 0.23 \\
\bottomrule
\end{tabular}
\caption{The margins that exclude coincidences: the margin of
\textup{(F)} is small because the smallest rotary frequencies are
close to each other in absolute terms, and the frequencies are
pairwise different in every checkpoint. The last column is the
smallest
eigenvalue of the Gram matrix of one block, minimized over the
blocks.}\label{tab:audit-coinc}
\end{table}

\paragraph{The condition on quadratic maps.} Recall that \textup{(A4)}
quantifies over sets of neurons of the whole decoder. We computed the
certificate above block by block for every checkpoint, which gives the
condition for sets of neurons of one block. This is what
\textup{(A4$'$)} of Corollary~\ref{cor:generic} requires, and the
corollary applies to all six checkpoints as they have $\eps>0$ and
$n\geq 3d_k+1$. Over the whole decoder the Gram matrix has size
$DJ+d$, which is $46{,}656$ for SmolLM2-135M and larger for the other
five. The instructions asked for it on SmolLM2-135M only. That
computation fell back to the CPU, was still running after eight hours,
and we stopped it. Thus we report no certificate over the whole
decoder.

\subsection{Gauge elements on released
checkpoints}\label{sec:num-gauge}

\paragraph{Protocol.} For each checkpoint we hold the weights in
double precision, and recompute the function from the weights alone by
the model of \S\ref{sec:model}. We first compare it with the
unmodified library model in single precision on $512$ tokens of a
fixed text (this is ``Gate 0'' in Table~\ref{tab:gauge-exp}), and
require a relative difference of at most $10^{-3}$. We then draw
random elements of the group: an orthogonal change of frame of the
residual stream (a signed permutation if the checkpoint is tied), new
gains for every RMSNorm, an element of $\cC^\times$ and an invertible
matrix for each key-value group, a scalar for each neuron, and
permutations. We compare the logits before and after at all $512$
positions on the text, and on $512$ soft tokens (random combinations
of $8$ embedding vectors). We make five draws per checkpoint, and
three for the two largest. Here a relative change is the largest
change of a logit divided by the largest logit.

The controls are one draw each of three transformations that are not
in $\cG$. In the first, the element of $\cC^\times$ is replaced by a
general invertible matrix. In the second, the change of frame is not
orthogonal (for a tied checkpoint, it is a rotation that is not a
signed permutation). In the third, the change of frame is applied to
all blocks but one. The rule we fixed before the run is that every
draw from the group must change the logits by at most $10^{-9}$, and
every control by at least $10^{-3}$. Finally, we cast a transformed
copy to single precision and load it into the unmodified library model
(the ``round trip'').

\begin{table}[htpb]\centering\small
\setlength{\tabcolsep}{4.5pt}
\begin{tabular}{@{}l>{$}c<{$}>{$}c<{$}>{$}c<{$}>{$}c<{$}>{$}c<{$}>{$}c<{$}>{$}c<{$}@{}}
\toprule
 & & \multicolumn{2}{c}{Elements of $\cG$} & \multicolumn{3}{c}{Controls: change of the logits} & \\
\cmidrule(lr){3-4}\cmidrule(lr){5-7}
Checkpoint & \text{Gate 0} & \text{weights} & \text{logits} & \text{$A\notin\cC^\times$} & \text{frame} & \text{one block} & \text{round trip} \\
\midrule
SmolLM2-135M & \sn{6.6}{-6} & 1.29 & \sn{4.9}{-14} & 1.2 & 2.1 & 0.98 & \sn{4.9}{-6} \\
TinyLlama-1.1B & \sn{3.1}{-6} & 1.50 & \sn{4.6}{-14} & 0.90 & 0.082 & 0.63 & \sn{5.1}{-6} \\
deepseek-coder-1.3b & \sn{4.4}{-6} & 1.26 & \sn{2.5}{-14} & 1.1 & 0.087 & 0.66 & \sn{9.1}{-6} \\
Phi-3-mini-4k & \sn{2.5}{-5} & 1.36 & \sn{4.8}{-13} & 0.68 & 0.71 & 0.64 & \sn{4.6}{-5} \\
Yi-6B & \sn{3.4}{-6} & 1.67 & \sn{2.2}{-14} & 0.46 & 0.053 & 0.33 & \sn{5.2}{-6} \\
Mistral-7B-v0.1 & \sn{1.0}{-5} & 1.28 & \sn{1.3}{-13} & 0.86 & 0.064 & 0.27 & \sn{1.6}{-5} \\
\bottomrule
\end{tabular}
\caption{Random elements of $\cG$ and three controls on the six
checkpoints. ``Weights'' is the relative distance between the
transformed and the original weights (the smallest over the draws),
and ``logits'' the largest relative change of the logits over the
draws, on the text and on soft tokens. Each control entry is the
smaller of its changes on the text and on soft tokens. For
SmolLM2-135M, which is tied, the frame control is a rotation that is
not a signed permutation.}\label{tab:gauge-exp}
\end{table}

\paragraph{Results.} All six checkpoints satisfy the rule, with a
separation of at least eleven orders of magnitude between the draws
from $\cG$ and the controls (see Table~\ref{tab:gauge-exp}). We note
that the difference at Gate 0 and in the round trip is the rounding of
single precision, as in \S\ref{sec:numrandom}.

\subsection{Teacher--student recovery}\label{sec:num-recovery}

\paragraph{Setups.} All decoders have $d=4$, $v=5$, two heads in one
key-value group, $d_k=d_v=2$, three neurons per block, one rotary
frequency and $n=7$, and return logits. The setups are those of
Table~\ref{tab:recovery-arms}. We draw the parameters of teachers and
of students from $N(0,0.9^2)$, and redraw a teacher until every margin
of \S\ref{sec:num-audit} is at least $0.02$ (the smallest margin of
the twenty teachers used is $0.040$).

\begin{table}[htpb]\centering\small
\begin{tabularx}{\linewidth}{@{}lYYrrl@{}}
\toprule
Setup & Teacher & Student & $\dim\cP$ & $\dim\cG$ & Distance \\
\midrule
S1 & one block, $\eps=10^{-2}$ & the widths of the teacher & $124$ & $15$ & atoms \\
S2 & two blocks, $\eps=10^{-2}$ (the miniature of \S\ref{sec:numfibers}) & the widths of the teacher & $208$ & $24$ & atoms \\
S3 & S2 with a tied unembedding and a final gain & the widths of the teacher & $192$ & $18$ & atoms \\
S2e0 & S2 with $\eps=0$ & the widths of the teacher & $208$ & $25$ & atoms \\
W2 & S2 & one more head and two more neurons in each block ($288$ parameters) & $208$ & $24$ & sublayers \\
\bottomrule
\end{tabularx}
\caption{The setups of the recovery experiment, here the dimensions
are those of the teacher.}\label{tab:recovery-arms}
\end{table}

\paragraph{Starts and fit.} A \emph{cold} start is an independent
random student. A \emph{warm} start is a random element of the orbit
of the teacher (for W2, inside the wider architecture, with additional
heads and neurons that write nothing), plus a Gaussian perturbation of
relative size
$\delta\in\{10^{-3},3\cdot10^{-3},10^{-2},3\cdot10^{-2},0.1,0.3,0.6,1\}$.
There are eight warm starts for each $\delta$ and teacher. We first
train cold starts by Adam on fresh soft sequences at every step
($20{,}000$ steps, batches of $256$, each sequence with its own input
scale between $0.03$ and $3$). We then fit all starts by
Levenberg--Marquardt on $400$ fixed sequences (that is, $2000$
residuals) for at most $300$ iterations. The residual that decides
convergence is the root mean square of the difference of the logits on
$2000$ other sequences, divided by that of the teacher's logits.

\paragraph{Distances.} All distances are relative, such that $0$ means
equal and a distance of order $1$ means unrelated. We define the
\emph{frame} as the least-squares map $T$ with $E'=TE$, and we record
how far it is from an orthogonal matrix (from a multiple of one if
$\eps=0$, and from a signed permutation if the decoders are tied).
With the frame undone, the \emph{atom distance} matches the heads and
the neurons of the student to those of the teacher by an assignment.
Here a head is its score matrices at all offsets together with its
value map, and a neuron is its gate together with $T_j$. The
\emph{sublayer distance} compares each of the $2D$ sublayers with that
of the teacher as a function on random sequences of vectors, which is
\eqref{eq:conj}. We say a student is \emph{on the orbit} if its
distance (atoms for equal widths, sublayers for W2) is below
$10^{-6}$, and \emph{off the orbit} if it is above $10^{-3}$. In
between, it is polished once and is otherwise \emph{unresolved}. A
converged student off the orbit would have been evaluated again on
$10{,}000$ fresh inputs over six decades of input norm and in
$40$-digit arithmetic, and we would have reported it whatever the
outcome.

\paragraph{Controls.} The run starts with seven controls of the
measurement, all of which behaved as required. Exact elements of the
orbit of the teacher (one for each setup) have residual and distances
below $\sn{4}{-14}$. Two neurons with one gate, moved inside their
fiber, give residual $\sn{4.5}{-16}$, atom distance $0.58$ and
sublayer distance $\sn{1.5}{-15}$. Thus the function and the sublayers
are those of the teacher, and the atoms are not. A dead block
exchanged with its neighbor gives residual $0$ and sublayer distance
$1.0$, which is the example of \S\ref{sec:noanchor}.

\paragraph{Pilots.} The instructions allow up to five pilots (one
teacher per setup, $64$ cold starts) to choose the settings of the
optimizer. The choice is by the number of converged cold starts only,
and is made before any distance is computed. In our first attempt only
the pilot with the default settings ran to completion, as the four
others were started together on one GPU and were stopped unfinished.
The run we report below uses the default settings. We then reran the
four other pilots, each alone (we note that this is a departure from
the instructions). The numbers of converged cold starts, summed over
the setups, are $10$ for the default settings and $10$, $10$, $12$ and
$8$ for the others.

\paragraph{Results.} The run has four teachers per setup (the smallest
number the instructions allow, which we chose to keep it under six
hours) and took $5.0$ hours. We give the outcome in
Table~\ref{tab:recovery}. No student needed the polishing pass, and
the run reported no candidate for a counterexample. The frame of every
converged student is within $\sn{2.1}{-11}$ of an orthogonal matrix
(of a signed permutation in S3, and of a multiple of an orthogonal
matrix in S2e0, where the fitted $\alpha$ ranges from $0.28$ to
$4.0$). In the four setups with equal widths, the largest residual of
a converged student is $\sn{1.4}{-12}$, and the smallest residual of
any other student is $\sn{5.9}{-3}$. In W2 the residuals are spread.
Specifically, eleven students that did not converge have residuals
between $10^{-10}$ and $10^{-6}$, and their sublayer distances are
between $0.7$ and $16$ times their residuals.

\begin{table}[htpb]\centering\small
\begin{tabular}{@{}llrrrrr>{$}c<{$}@{}}
\toprule
Setup & Start & Students & Converged & On orbit & Off orbit & Unresolved & \text{Largest distance} \\
\midrule
S1 & cold & $768$ & $59$ & $59$ & $0$ & $0$ & \sn{1.6}{-12} \\
S1 & warm & $256$ & $162$ & $162$ & $0$ & $0$ & \sn{1.4}{-12} \\
S2 & cold & $768$ & $5$ & $5$ & $0$ & $0$ & \sn{3.6}{-13} \\
S2 & warm & $256$ & $89$ & $89$ & $0$ & $0$ & \sn{2.6}{-12} \\
S3 & cold & $768$ & $0$ & $0$ & $0$ & $0$ & \text{--} \\
S3 & warm & $256$ & $88$ & $88$ & $0$ & $0$ & \sn{2.1}{-11} \\
S2e0 & cold & $768$ & $5$ & $5$ & $0$ & $0$ & \sn{1.4}{-12} \\
S2e0 & warm & $256$ & $77$ & $77$ & $0$ & $0$ & \sn{5.3}{-12} \\
W2 & cold & $768$ & $15$ & $15$ & $0$ & $0$ & \sn{2.1}{-10} \\
W2 & warm & $256$ & $80$ & $80$ & $0$ & $0$ & \sn{1.1}{-10} \\
\midrule
All & & $5120$ & $580$ & $580$ & $0$ & $0$ & \sn{2.1}{-10} \\
\bottomrule
\end{tabular}
\caption{Outcome of the recovery experiment (four teachers per setup).
The last column is the largest distance to the orbit among the
converged students of the row.}\label{tab:recovery}
\end{table}

\paragraph{The basin of the orbit.} Table~\ref{tab:recovery-basin}
gives the number of warm starts that converged, by the size $\delta$
of the perturbation. Every converged warm start is on the orbit of its
teacher. We note that we did not test whether it is near the element
of the orbit it was started from.

\begin{table}[htpb]\centering\small
\begin{tabular}{@{}lrrrrrrrr@{}}
\toprule
$\delta$ & $10^{-3}$ & $3\cdot10^{-3}$ & $10^{-2}$ & $3\cdot10^{-2}$ & $0.1$ & $0.3$ & $0.6$ & $1$ \\
\midrule
S1 & $32$ & $32$ & $32$ & $31$ & $22$ & $10$ & $3$ & $0$ \\
S2 & $32$ & $29$ & $16$ & $10$ & $2$ & $0$ & $0$ & $0$ \\
S3 & $32$ & $29$ & $19$ & $6$ & $2$ & $0$ & $0$ & $0$ \\
S2e0 & $30$ & $22$ & $16$ & $9$ & $0$ & $0$ & $0$ & $0$ \\
W2 & $31$ & $27$ & $15$ & $6$ & $1$ & $0$ & $0$ & $0$ \\
\bottomrule
\end{tabular}
\caption{Warm starts that converged, of $32$ for each setup and
$\delta$ (eight for each of four teachers).}\label{tab:recovery-basin}
\end{table}

\subsection{The differential at trained weights}\label{sec:num-rank}

\paragraph{Models and training.} The three decoders of
Table~\ref{tab:rank-models} are in effective parameters, with two
blocks, four heads in two key-value groups, $\eps=10^{-5}$, and the
$65$ characters of the text as vocabulary. We train them on the next
character with batches of $64$ and learning rate $3\cdot10^{-3}$ with
cosine decay, for $8000$ steps (width $16$) or $12{,}000$ steps (width
$32$), with Adam and with AdamW (weight decay $0.1$). The tied decoder
is trained with Adam only. The checkpoints are the initialization,
one-tenth of training (width $16$ only) and the end.

\begin{table}[htpb]\centering\small
\begin{tabular}{@{}lrrrrrrrrl@{}}
\toprule
Name & $d$ & $d_k=d_v$ & $J$ & $n$ & $\dim\cP$ & $\dim\cG$ & rank & $N$ & Held-out loss \\
\midrule
XS & $16$ & $4$ & $32$ & $32$ & $6688$ & $264$ & $6424$ & $1059$ & $4.54\to2.05$, $2.03$ \\
XS-tied & $16$ & $4$ & $32$ & $32$ & $5664$ & $144$ & $5520$ & $888$ & $4.65\to2.05$ \\
S & $32$ & $8$ & $64$ & $64$ & $22592$ & $912$ & $21680$ & $1290$ & $4.63\to1.78$, $1.74$ \\
\bottomrule
\end{tabular}
\caption{The trained decoders. ``Rank'' is $\dim\cP-\dim\cG$, and $N$
is the number of input sequences. The loss is the cross-entropy on
held-out text at initialization and at the end of training (Adam,
then AdamW).}\label{tab:rank-models}
\end{table}

\paragraph{Inputs.} Each set has $N$ sequences of the context length,
and we differentiate the logits at the last position. The four sets
are the following. \emph{Soft}: Gaussian soft tokens, each sequence
with its own scale between $10^{-3}$ and $3$. \emph{Uniform}:
sequences of uniformly random characters. \emph{Corpus}: random
windows of the text. \emph{Covering}: windows of the text chosen such
that every character occurs several times.

We note a bound that holds for every model. On $N$ sequences the
outputs are $L\phi_i$ with $\phi_i\in\R^d$, so each sequence
contributes at most $d$ numbers, which implies that the rank of the
differential is at most $vd+Nd-d^2$. We take $N$ as three times (width
$16$) or twice (width $32$) the smallest value at which this bound
reaches $\dim\cP-\dim\cG$, and for XS we also read the rank at smaller
$N$.

\paragraph{Measurement and rule.} We fold the rows of the Jacobian
(there are $65N$, up to $83{,}850$) into a triangular factor by
repeated QR factorizations, and scale its columns to norm $1$, which
leaves the rank invariant. Let $s_1\geq s_2\geq\dots$ be the singular
values, and let $r$ be the number of them above $10^{-13}s_1$. We say
the rank $r$ is resolved only if $s_r/s_{r+1}\geq10^{3}$. The verdict
is then ``kernel $=$ orbit tangent'' if $r=\dim\cP-\dim\cG$, and
``larger kernel'' if $r$ is smaller although the bound above allows
$\dim\cP-\dim\cG$. Without a gap the measurement is unresolved.
Separately, we build a basis of the tangent space of the orbit by
differentiating the action of $\cG$, and the Jacobian annihilates it
to $5\cdot10^{-17}$ in every measurement.

\paragraph{Controls.} We ran three controls at random weights. The
miniature of \S\ref{sec:numfibers} gives ``kernel $=$ orbit tangent''
on soft tokens and on hard tokens. A decoder with two equal rotary
frequencies (which violates \textup{(F)}) gives a larger kernel on
both, with $8$ additional dimensions. A decoder with $v=d$ gives
``kernel $=$ orbit tangent'' on soft tokens and a larger kernel on
hard tokens, with $2$ additional dimensions. All three are as
expected.

\paragraph{Results.} There are $44$ measurements: five checkpoints of
XS, three of XS-tied and three of S, on four sets of inputs each (see
Table~\ref{tab:rank-results}). Every measurement is resolved. On soft,
uniform and covering inputs, all $33$ measurements have rank
$\dim\cP-\dim\cG$. On corpus inputs the three measurements of XS-tied
have this rank, and the eight others have a larger kernel. In all
eight, the excess equals the number of columns of the Jacobian that
are identically zero, which is $d$ times the number of characters that
occur in no window. Specifically, it is $32$ (two characters) at the
initialization and at one-tenth of training of XS, $16$ (one
character) at the end of training of XS, and $64$ (two characters) at
all three checkpoints of S.

\begin{table}[htpb]\centering\small
\begin{tabular}{@{}lccc>{$}c<{$}@{}}
\toprule
Inputs & XS ($5$) & XS-tied ($3$) & S ($3$) & \text{Gap $s_r/s_{r+1}$} \\
\midrule
Soft & $5$ & $3$ & $3$ & \sn{4.3}{9}\text{ to }\sn{3.6}{12} \\
Uniform & $5$ & $3$ & $3$ & \sn{1.3}{7}\text{ to }\sn{5.0}{9} \\
Covering & $5$ & $3$ & $3$ & \sn{5.7}{6}\text{ to }\sn{4.1}{9} \\
Corpus & $0$ & $3$ & $0$ & \sn{1.3}{3}\text{ to }\sn{2.2}{9} \\
\bottomrule
\end{tabular}
\caption{Number of measurements with rank $\dim\cP-\dim\cG$, of the
number in parentheses, and the range of the gap behind the resolved
rank over the eleven measurements of the row.}\label{tab:rank-results}
\end{table}

We note the measurement with the smallest gap, which is XS at the end
of training with Adam on corpus inputs. There $s_r=\sn{2.2}{-13}s_1$
and the gap is $\sn{1.3}{3}$, so it passes the rule fixed before the
run with little to spare. The next smallest gap is $\sn{4.6}{5}$, also
on corpus inputs.

\begin{figure}[htpb]
  \centering
  \includegraphics{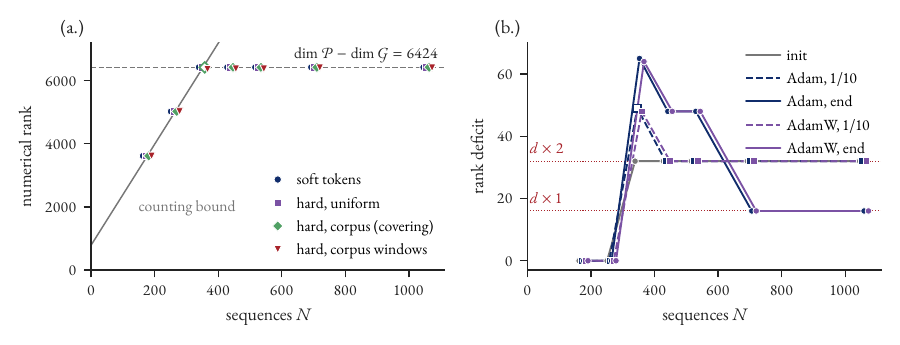}
  \caption{The numerical rank of the differential against the number
  $N$ of input sequences, for the decoder XS. \textup{(a.)} At the end
  of training with Adam, on the four sets of inputs. The rank follows
  the bound $vd+Nd-d^2$ and stops at $\dim\cP-\dim\cG$.
  \textup{(b.)} The difference between the smaller of the bound and
  $\dim\cP-\dim\cG$, and the rank, on random windows of the text, at
  the five checkpoints. It ends at $d$ times the number of characters
  that occur in no window (dotted). Hollow markers have no clear
  gap.}\label{fig:exp-rank}
\end{figure}

\paragraph{The rank against $N$.} Figure~\ref{fig:exp-rank} shows the
rank of XS as $N$ grows. For $N=177$ and $N=265$ the rank equals the
bound $vd+Nd-d^2$ on all four sets of inputs and at all five
checkpoints, so the differential is as large as any model allows. At
$N=353$ (the smallest $N$ for which the bound allows
$\dim\cP-\dim\cG$) the rank is $\dim\cP-\dim\cG$ on soft and on
uniform inputs at every checkpoint. On covering inputs it is
$\dim\cP-\dim\cG$ at two checkpoints, and $1$ to $3$ less at the three
others (two of these without a clear gap). From $N=442$ the rank is
$\dim\cP-\dim\cG$ on soft, uniform and covering inputs at every
checkpoint, with a clear gap. On corpus inputs the deficit is largest
at $N=353$ (up to $65$, and one point without a clear gap), and it
decreases to $d$ times the number of absent characters, as larger
samples of windows contain more characters.

For XS-tied we read the rank at two values of $N$. At $N=296$ (the
smallest value the bound allows) the four measurements at the
initialization have rank $\dim\cP-\dim\cG=5520$ with a clear gap, and
seven of the eight measurements at the two trained checkpoints are
unresolved (ranks between $5509$ and $5519$, without a clear gap). At
$N=888$ all twelve are resolved, with rank $5520$. Thus the smallest
number of sequences that the bound allows did not always suffice,
while the multiples of it which we used for the verdicts did in every
case.

\paragraph{Margins during training.} The smallest margin among
\textup{(A1)--(A4)}, computed as in \S\ref{sec:num-audit}, is $0.33$
at the initialization of XS and of XS-tied (where it is that of
\textup{(A2)}), and $0.21$ at that of S (where it is that of
\textup{(A1)}). At the end of training it is that of \textup{(A2)} in
all five trained decoders: $0.035$ (XS, Adam), $0.029$ (XS, AdamW),
$0.049$ (XS-tied), $0.080$ (S, Adam) and $0.063$ (S, AdamW). Thus all
checkpoints at which we measured the rank satisfy \textup{(A1)--(A4)},
with margins of at least $0.029$.

\subsection{Limitations}\label{sec:num-limits}

We note what the checks and the experiments do not show. The checks of
\S\ref{sec:numrandom} and \S\ref{sec:numfibers}, and the experiment of
\S\ref{sec:num-rank}, test the statements locally (through the rank of
the differential) and through the orders of the expansion at infinity.
The experiments of \S\ref{sec:num-audit} and \S\ref{sec:num-gauge}
concern the assumptions and the invariance under $\cG$. Only the
experiment of \S\ref{sec:num-recovery} tests that no other parameter
far from the point computes the same function, and it does so on
decoders of at most $288$ parameters, by the absence of a
counterexample. That statement is the content of
Theorems~\ref{thm:sublayers} and~\ref{thm:main}, for which the
evidence is the proof.

%% file: main.bbl
\begin{thebibliography}{72}
\providecommand{\natexlab}[1]{#1}
\providecommand{\url}[1]{\texttt{#1}}
\expandafter\ifx\csname urlstyle\endcsname\relax
  \providecommand{\doi}[1]{doi: #1}\else
  \providecommand{\doi}{doi: \begingroup \urlstyle{rm}\Url}\fi

\bibitem[Abdin et~al.(2024)]{abdin2024phi3}
Marah Abdin et~al.
\newblock Phi-3 technical report: A highly capable language model locally on
  your phone.
\newblock arXiv:2404.14219, 2024.

\bibitem[Ainslie et~al.(2023)Ainslie, Lee-Thorp, de~Jong, Zemlyanskiy,
  Lebr{\'o}n, and Sanghai]{ainslie2023gqa}
Joshua Ainslie, James Lee-Thorp, Michiel de~Jong, Yury Zemlyanskiy, Federico
  Lebr{\'o}n, and Sumit Sanghai.
\newblock {GQA}: Training generalized multi-query transformer models from
  multi-head checkpoints.
\newblock In \emph{Proceedings of the 2023 Conference on Empirical Methods in
  Natural Language Processing (EMNLP)}, 2023.

\bibitem[Ainsworth et~al.(2023)Ainsworth, Hayase, and
  Srinivasa]{ainsworth2023git}
Samuel~K. Ainsworth, Jonathan Hayase, and Siddhartha Srinivasa.
\newblock Git re-basin: Merging models modulo permutation symmetries.
\newblock In \emph{International Conference on Learning Representations
  (ICLR)}, 2023.

\bibitem[Albertini and Sontag(1993)]{albertini1993function}
Francesca Albertini and Eduardo~D. Sontag.
\newblock For neural networks, function determines form.
\newblock \emph{Neural Networks}, 6\penalty0 (7):\penalty0 975--990, 1993.

\bibitem[Amarel et~al.(2026)Amarel, Migliori, DeBardeleben, Casleton, Lawrence,
  and Kunde]{amarel2026identifiability}
James Amarel, Benjamin Migliori, Nathan~A. DeBardeleben, Emily Casleton, Earl
  Lawrence, and Gerd~J. Kunde.
\newblock Identifiability of deep normalized attention: Or, machine verified
  proofs for neuroalgebraic geometry.
\newblock Poster, NeurIPS 2026 Workshop on Symmetry and Geometry in Neural
  Representations (NeurReps), 2026.
\newblock URL \url{https://neurips.cc/virtual/2026/157458}.

\bibitem[Aoyagi and Watanabe(2005)]{aoyagi2005rrr}
Miki Aoyagi and Sumio Watanabe.
\newblock Stochastic complexities of reduced rank regression in {B}ayesian
  estimation.
\newblock \emph{Neural Networks}, 18\penalty0 (7):\penalty0 924--933, 2005.

\bibitem[Arora et~al.(2026)Arora, Wu, Steinhardt, and
  Schwettmann]{arora2026neurons}
Aryaman Arora, Zhengxuan Wu, Jacob Steinhardt, and Sarah Schwettmann.
\newblock Language model circuits are sparse in the neuron basis.
\newblock In \emph{Proceedings of the 43rd International Conference on Machine
  Learning}, volume 306 of \emph{Proceedings of Machine Learning Research},
  pages 3712--3753, 2026.

\bibitem[Ax(1971)]{ax1971schanuel}
James Ax.
\newblock On {S}chanuel's conjectures.
\newblock \emph{Annals of Mathematics}, 93\penalty0 (2):\penalty0 252--268,
  1971.

\bibitem[Ben~Allal et~al.(2025)Ben~Allal, Lozhkov, Bakouch,
  Mart{\'i}n~Bl{\'a}zquez, Penedo, Tunstall, Marafioti, Kydl{\'i}{\v{c}}ek,
  Piqueres~Lajar{\'i}n, Srivastav, Lochner, Fahlgren, Nguyen, Fourrier,
  Burtenshaw, Larcher, Zhao, Zakka, Morlon, Raffel, von Werra, and
  Wolf]{allal2025smollm2}
Loubna Ben~Allal, Anton Lozhkov, Elie Bakouch, Gabriel Mart{\'i}n~Bl{\'a}zquez,
  Guilherme Penedo, Lewis Tunstall, Andr{\'e}s Marafioti, Hynek
  Kydl{\'i}{\v{c}}ek, Agust{\'i}n Piqueres~Lajar{\'i}n, Vaibhav Srivastav,
  Joshua Lochner, Caleb Fahlgren, Xuan-Son Nguyen, Cl{\'e}mentine Fourrier, Ben
  Burtenshaw, Hugo Larcher, Haojun Zhao, Cyril Zakka, Mathieu Morlon, Colin
  Raffel, Leandro von Werra, and Thomas Wolf.
\newblock {SmolLM2}: When smol goes big -- data-centric training of a small
  language model.
\newblock arXiv:2502.02737, 2025.

\bibitem[Bhattamishra et~al.(2026)Bhattamishra, Shah, Hahn, and
  Kanade]{bhattamishra2026queries}
Satwik Bhattamishra, Kulin Shah, Michael Hahn, and Varun Kanade.
\newblock Provably learning attention with queries.
\newblock arXiv:2601.16873, 2026.

\bibitem[Bona-Pellissier et~al.(2023)Bona-Pellissier, Bachoc, and
  Malgouyres]{bonapellissier2023parameter}
Joachim Bona-Pellissier, Fran{\c c}ois Bachoc, and Fran{\c c}ois Malgouyres.
\newblock Parameter identifiability of a deep feedforward {ReLU} neural
  network.
\newblock \emph{Machine Learning}, 112:\penalty0 4431--4493, 2023.

\bibitem[Bricken et~al.(2023)Bricken, Templeton, Batson, Chen, Jermyn, Conerly,
  Turner, Anil, Denison, Askell, Lasenby, Wu, Kravec, Schiefer, Maxwell,
  Joseph, Tamkin, Nguyen, McLean, Burke, Hume, Carter, Henighan, and
  Olah]{bricken2023monosemanticity}
Trenton Bricken, Adly Templeton, Joshua Batson, Brian Chen, Adam Jermyn, Tom
  Conerly, Nicholas~L. Turner, Cem Anil, Carson Denison, Amanda Askell, Robert
  Lasenby, Yifan Wu, Shauna Kravec, Nicholas Schiefer, Tim Maxwell, Nicholas
  Joseph, Alex Tamkin, Karina Nguyen, Brayden McLean, Josiah~E. Burke, Tristan
  Hume, Shan Carter, Tom Henighan, and Chris Olah.
\newblock Towards monosemanticity: Decomposing language models with dictionary
  learning.
\newblock Transformer Circuits Thread, 2023.
\newblock URL
  \url{https://transformer-circuits.pub/2023/monosemantic-features/}.

\bibitem[Brunner et~al.(2020)Brunner, Liu, Pascual, Richter, Ciaramita, and
  Wattenhofer]{brunner2020identifiability}
Gino Brunner, Yang Liu, Dami{\'a}n Pascual, Oliver Richter, Massimiliano
  Ciaramita, and Roger Wattenhofer.
\newblock On identifiability in transformers.
\newblock In \emph{International Conference on Learning Representations
  (ICLR)}, 2020.

\bibitem[Carlini et~al.(2024)Carlini, Paleka, Dvijotham, Steinke, Hayase,
  Cooper, Lee, Jagielski, Nasr, Conmy, Wallace, Rolnick, and
  Tram{\`e}r]{carlini2024stealing}
Nicholas Carlini, Daniel Paleka, Krishnamurthy~Dj Dvijotham, Thomas Steinke,
  Jonathan Hayase, A.~Feder Cooper, Katherine Lee, Matthew Jagielski, Milad
  Nasr, Arthur Conmy, Eric Wallace, David Rolnick, and Florian Tram{\`e}r.
\newblock Stealing part of a production language model.
\newblock In \emph{Proceedings of the 41st International Conference on Machine
  Learning}, 2024.

\bibitem[de~Moura and Ullrich(2021)]{demoura2021lean}
Leonardo de~Moura and Sebastian Ullrich.
\newblock The {L}ean 4 theorem prover and programming language.
\newblock In \emph{Automated Deduction -- CADE 28}, 2021.

\bibitem[Dinh et~al.(2017)Dinh, Pascanu, Bengio, and Bengio]{dinh2017sharp}
Laurent Dinh, Razvan Pascanu, Samy Bengio, and Yoshua Bengio.
\newblock Sharp minima can generalize for deep nets.
\newblock In \emph{Proceedings of the 34th International Conference on Machine
  Learning}, 2017.

\bibitem[Dunefsky et~al.(2024)Dunefsky, Chlenski, and
  Nanda]{dunefsky2024transcoders}
Jacob Dunefsky, Philippe Chlenski, and Neel Nanda.
\newblock Transcoders find interpretable {LLM} feature circuits.
\newblock In \emph{Advances in Neural Information Processing Systems
  (NeurIPS)}, 2024.

\bibitem[Elfwing et~al.(2018)Elfwing, Uchibe, and Doya]{elfwing2018silu}
Stefan Elfwing, Eiji Uchibe, and Kenji Doya.
\newblock Sigmoid-weighted linear units for neural network function
  approximation in reinforcement learning.
\newblock \emph{Neural Networks}, 107:\penalty0 3--11, 2018.

\bibitem[Elhage et~al.(2021)Elhage, Nanda, Olsson, Henighan, Joseph, Mann,
  Askell, Bai, Chen, Conerly, DasSarma, Drain, Ganguli, Hatfield-Dodds,
  Hernandez, Jones, Kernion, Lovitt, Ndousse, Amodei, Brown, Clark, Kaplan,
  McCandlish, and Olah]{elhage2021framework}
Nelson Elhage, Neel Nanda, Catherine Olsson, Tom Henighan, Nicholas Joseph, Ben
  Mann, Amanda Askell, Yuntao Bai, Anna Chen, Tom Conerly, Nova DasSarma, Dawn
  Drain, Deep Ganguli, Zac Hatfield-Dodds, Danny Hernandez, Andy Jones, Jackson
  Kernion, Liane Lovitt, Kamal Ndousse, Dario Amodei, Tom Brown, Jack Clark,
  Jared Kaplan, Sam McCandlish, and Chris Olah.
\newblock A mathematical framework for transformer circuits.
\newblock Transformer Circuits Thread, 2021.
\newblock URL \url{https://transformer-circuits.pub/2021/framework/index.html}.

\bibitem[Elhage et~al.(2023)Elhage, Lasenby, and Olah]{elhage2023privileged}
Nelson Elhage, Robert Lasenby, and Christopher Olah.
\newblock Privileged bases in the transformer residual stream.
\newblock Transformer Circuits Thread, 2023.
\newblock URL
  \url{https://transformer-circuits.pub/2023/privileged-basis/index.html}.

\bibitem[Entezari et~al.(2022)Entezari, Sedghi, Saukh, and
  Neyshabur]{entezari2022role}
Rahim Entezari, Hanie Sedghi, Olga Saukh, and Behnam Neyshabur.
\newblock The role of permutation invariance in linear mode connectivity of
  neural networks.
\newblock In \emph{International Conference on Learning Representations
  (ICLR)}, 2022.

\bibitem[Fefferman(1994)]{fefferman1994reconstructing}
Charles Fefferman.
\newblock Reconstructing a neural net from its output.
\newblock \emph{Revista Matem{\'a}tica Iberoamericana}, 10\penalty0
  (3):\penalty0 507--555, 1994.

\bibitem[Finlayson et~al.(2024)Finlayson, Ren, and
  Swayamdipta]{finlayson2024logits}
Matthew Finlayson, Xiang Ren, and Swabha Swayamdipta.
\newblock Logits of {API}-protected {LLM}s leak proprietary information.
\newblock arXiv:2403.09539, 2024.

\bibitem[Fukumizu and Amari(2000)]{fukumizu2000local}
Kenji Fukumizu and Shun-ichi Amari.
\newblock Local minima and plateaus in hierarchical structures of multilayer
  perceptrons.
\newblock \emph{Neural Networks}, 13\penalty0 (3):\penalty0 317--327, 2000.

\bibitem[Godfrey et~al.(2022)Godfrey, Brown, Emerson, and
  Kvinge]{godfrey2022symmetries}
Charles Godfrey, Davis Brown, Tegan Emerson, and Henry Kvinge.
\newblock On the symmetries of deep learning models and their internal
  representations.
\newblock In \emph{Advances in Neural Information Processing Systems
  (NeurIPS)}, 2022.

\bibitem[Grigsby et~al.(2023)Grigsby, Lindsey, and Rolnick]{grigsby2023hidden}
J.~Elisenda Grigsby, Kathryn Lindsey, and David Rolnick.
\newblock Hidden symmetries of {ReLU} networks.
\newblock In \emph{Proceedings of the 40th International Conference on Machine
  Learning}, 2023.

\bibitem[Guo et~al.(2024)Guo, Zhu, Yang, Xie, Dong, Zhang, Chen, Bi, Wu, Li,
  Luo, Xiong, and Liang]{guo2024deepseekcoder}
Daya Guo, Qihao Zhu, Dejian Yang, Zhenda Xie, Kai Dong, Wentao Zhang, Guanting
  Chen, Xiao Bi, Y.~Wu, Y.~K. Li, Fuli Luo, Yingfei Xiong, and Wenfeng Liang.
\newblock {DeepSeek-Coder}: When the large language model meets programming --
  the rise of code intelligence.
\newblock arXiv:2401.14196, 2024.

\bibitem[Hendrycks and Gimpel(2016)]{hendrycks2016gelu}
Dan Hendrycks and Kevin Gimpel.
\newblock Gaussian error linear units ({GELU}s).
\newblock arXiv:1606.08415, 2016.

\bibitem[Henry(2026)]{henry2026generic}
Nathan~W. Henry.
\newblock Generic fibers and functional dimension of multi-head attention.
\newblock ICML 2026 Workshop on Weight-Space Symmetries: from Foundations to
  Practical Applications, 2026.
\newblock URL \url{https://openreview.net/forum?id=7vPmnHdAPl}.

\bibitem[Henry et~al.(2025)Henry, Marchetti, and Kohn]{henry2025lightning}
Nathan~W. Henry, Giovanni~Luca Marchetti, and Kathl{\'e}n Kohn.
\newblock Geometry of lightning self-attention: Identifiability and dimension.
\newblock In \emph{International Conference on Learning Representations
  (ICLR)}, 2025.

\bibitem[Imfeld et~al.(2024)Imfeld, Graldi, Giordano, Hofmann, Anagnostidis,
  and Singh]{imfeld2024fusion}
Moritz Imfeld, Jacopo Graldi, Marco Giordano, Thomas Hofmann, Sotiris
  Anagnostidis, and Sidak~Pal Singh.
\newblock Transformer fusion with optimal transport.
\newblock In \emph{International Conference on Learning Representations
  (ICLR)}, 2024.

\bibitem[Jiang et~al.(2023)Jiang, Sablayrolles, Mensch, Bamford, Chaplot,
  de~las Casas, Bressand, Lengyel, Lample, Saulnier, Renard~Lavaud, Lachaux,
  Stock, Le~Scao, Lavril, Wang, Lacroix, and El~Sayed]{jiang2023mistral}
Albert~Q. Jiang, Alexandre Sablayrolles, Arthur Mensch, Chris Bamford,
  Devendra~Singh Chaplot, Diego de~las Casas, Florian Bressand, Gianna Lengyel,
  Guillaume Lample, Lucile Saulnier, L{\'e}lio Renard~Lavaud, Marie-Anne
  Lachaux, Pierre Stock, Teven Le~Scao, Thibaut Lavril, Thomas Wang,
  Timoth{\'e}e Lacroix, and William El~Sayed.
\newblock Mistral {7B}.
\newblock arXiv:2310.06825, 2023.

\bibitem[Karpathy(2015)]{karpathy2015unreasonable}
Andrej Karpathy.
\newblock The unreasonable effectiveness of recurrent neural networks.
\newblock Blog post, 2015.
\newblock URL \url{https://karpathy.github.io/2015/05/21/rnn-effectiveness/}.
\newblock The TinyShakespeare text is distributed with the \texttt{char-rnn}
  repository.

\bibitem[Kileel et~al.(2019)Kileel, Trager, and Bruna]{kileel2019expressive}
Joe Kileel, Matthew Trager, and Joan Bruna.
\newblock On the expressive power of deep polynomial neural networks.
\newblock In \emph{Advances in Neural Information Processing Systems
  (NeurIPS)}, 2019.

\bibitem[Kim(2026)]{kim2026trajectory}
Bum~Jun Kim.
\newblock Same function, different trajectory: No standard optimizer is
  equivariant to transformer reparameterization.
\newblock arXiv:2610.18085, 2026.

\bibitem[Kim and Kim(2026)]{kimkim2026queries}
Sunyeop Kim and Insung Kim.
\newblock Provably learning multi-head attention with queries.
\newblock arXiv:2608.03294, 2026.

\bibitem[Konda(2026)]{konda2026identifiability}
Pranav~Venkata Konda.
\newblock The identifiability and observability of deep normalized attention.
\newblock arXiv:2610.09620, 2026.

\bibitem[Kunin et~al.(2021)Kunin, Sagastuy-Brena, Ganguli, Yamins, and
  Tanaka]{kunin2021neural}
Daniel Kunin, Javier Sagastuy-Brena, Surya Ganguli, Daniel L.~K. Yamins, and
  Hidenori Tanaka.
\newblock Neural mechanics: Symmetry and broken conservation laws in deep
  learning dynamics.
\newblock In \emph{International Conference on Learning Representations
  (ICLR)}, 2021.

\bibitem[K{\r u}rkov{\'a} and Kainen(1994)]{kurkova1994functionally}
V{\v e}ra K{\r u}rkov{\'a} and Paul~C. Kainen.
\newblock Functionally equivalent feedforward neural networks.
\newblock \emph{Neural Computation}, 6\penalty0 (3):\penalty0 543--558, 1994.

\bibitem[Lee and Yang(1952)]{leeyang1952}
T.~D. Lee and C.~N. Yang.
\newblock Statistical theory of equations of state and phase transitions. {II}.
  {L}attice gas and {I}sing model.
\newblock \emph{Physical Review}, 87\penalty0 (3):\penalty0 410--419, 1952.

\bibitem[Lester et~al.(2021)Lester, Al-Rfou, and Constant]{lester2021prompt}
Brian Lester, Rami Al-Rfou, and Noah Constant.
\newblock The power of scale for parameter-efficient prompt tuning.
\newblock In \emph{Proceedings of the 2021 Conference on Empirical Methods in
  Natural Language Processing (EMNLP)}, 2021.

\bibitem[Marchetti et~al.(2025)Marchetti, Shahverdi, Mereta, Trager, and
  Kohn]{marchetti2025position}
Giovanni~Luca Marchetti, Vahid Shahverdi, Stefano Mereta, Matthew Trager, and
  Kathl{\'e}n Kohn.
\newblock Position: Algebra unveils deep learning -- an invitation to
  neuroalgebraic geometry.
\newblock In \emph{International Conference on Machine Learning (ICML)}, 2025.

\bibitem[Marcotte et~al.(2025)Marcotte, Gribonval, and
  Peyr{\'e}]{marcotte2025conservation}
Sibylle Marcotte, R{\'e}mi Gribonval, and Gabriel Peyr{\'e}.
\newblock Transformative or conservative? {C}onservation laws for {R}es{N}ets
  and transformers.
\newblock In \emph{Proceedings of the 42nd International Conference on Machine
  Learning}, volume 267 of \emph{Proceedings of Machine Learning Research},
  pages 43140--43176, 2025.

\bibitem[Morrow(2026)]{morrow2026identification}
W.~Ross Morrow.
\newblock Multi-head self attention is a parameter identification mechanism.
\newblock arXiv:2609.01231, 2026.

\bibitem[Mumford(1970)]{mumford1970abelian}
David Mumford.
\newblock \emph{Abelian Varieties}.
\newblock Oxford University Press, 1970.

\bibitem[Navon et~al.(2023)Navon, Shamsian, Achituve, Fetaya, Chechik, and
  Maron]{navon2023dws}
Aviv Navon, Aviv Shamsian, Idan Achituve, Ethan Fetaya, Gal Chechik, and Haggai
  Maron.
\newblock Equivariant architectures for learning in deep weight spaces.
\newblock In \emph{Proceedings of the 40th International Conference on Machine
  Learning}, 2023.

\bibitem[Nguyen and Mont{\'u}far(2026)]{nguyen2026symmetries}
Khang Nguyen and Guido Mont{\'u}far.
\newblock On parameter symmetries and conservation laws in gradient flow.
\newblock arXiv:2609.34549, 2026.

\bibitem[Phuong and Lampert(2020)]{phuong2020functional}
Mary Phuong and Christoph~H. Lampert.
\newblock Functional vs. parametric equivalence of {ReLU} networks.
\newblock In \emph{International Conference on Learning Representations
  (ICLR)}, 2020.

\bibitem[Rolnick and Kording(2020)]{rolnick2020reverse}
David Rolnick and Konrad~P. Kording.
\newblock Reverse-engineering deep {ReLU} networks.
\newblock In \emph{Proceedings of the 37th International Conference on Machine
  Learning}, 2020.

\bibitem[Sarangi et~al.(2026)Sarangi, Sverdlov, Dayan, Maron, and
  Dym]{sarangi2026probes}
Soutrik Sarangi, Yonatan Sverdlov, Adir Dayan, Haggai Maron, and Nadav Dym.
\newblock Finite probes suffice: Identifiability and universality for
  weight-space learning.
\newblock arXiv:2609.33901, 2026.

\bibitem[Shabalin and Piotrowski(2026)]{transcoderneurons2026}
Stepan Shabalin and Mateusz Piotrowski.
\newblock Comparing sparsified {MLP}s and transcoders: Many transcoder features
  are neurons in disguise.
\newblock Poster, NeurIPS 2026 Workshop on Interpretability as a Science:
  Toward Rigorous Foundations for Understanding {LLM}s, 2026.
\newblock URL \url{https://neurips.cc/virtual/2026/165980}.

\bibitem[Shahverdi et~al.(2026)Shahverdi, Marchetti, B{\"o}kman, and
  Kohn]{shahverdi2026equivariant}
Vahid Shahverdi, Giovanni~Luca Marchetti, Georg B{\"o}kman, and Kathl{\'e}n
  Kohn.
\newblock Identifiable equivariant networks are layerwise equivariant.
\newblock In \emph{International Conference on Machine Learning (ICML)}, 2026.

\bibitem[Shazeer(2020)]{shazeer2020glu}
Noam Shazeer.
\newblock {GLU} variants improve transformer.
\newblock arXiv:2002.05202, 2020.

\bibitem[{\c S}im{\c s}ek et~al.(2021){\c S}im{\c s}ek, Ged, Jacot, Spadaro,
  Hongler, Gerstner, and Brea]{simsek2021geometry}
Berfin {\c S}im{\c s}ek, Fran{\c c}ois Ged, Arthur Jacot, Francesco Spadaro,
  Cl{\'e}ment Hongler, Wulfram Gerstner, and Johanni Brea.
\newblock Geometry of the loss landscape in overparameterized neural networks:
  Symmetries and invariances.
\newblock In \emph{Proceedings of the 38th International Conference on Machine
  Learning}, 2021.

\bibitem[Stock and Gribonval(2023)]{stock2023embedding}
Pierre Stock and R{\'e}mi Gribonval.
\newblock An embedding of {ReLU} networks and an analysis of their
  identifiability.
\newblock \emph{Constructive Approximation}, 57:\penalty0 853--899, 2023.

\bibitem[Su et~al.(2021)Su, Lu, Pan, Murtadha, Wen, and Liu]{su2021roformer}
Jianlin Su, Yu~Lu, Shengfeng Pan, Ahmed Murtadha, Bo~Wen, and Yunfeng Liu.
\newblock {RoFormer}: Enhanced transformer with rotary position embedding.
\newblock arXiv:2104.09864, 2021.

\bibitem[Sussmann(1992)]{sussmann1992uniqueness}
H{\'e}ctor~J. Sussmann.
\newblock Uniqueness of the weights for minimal feedforward nets with a given
  input-output map.
\newblock \emph{Neural Networks}, 5\penalty0 (4):\penalty0 589--593, 1992.

\bibitem[Theus et~al.(2025)Theus, Cabodi, Anagnostidis, Orvieto, Singh, and
  Boeva]{theus2025glmc}
Alexander Theus, Alessandro Cabodi, Sotiris Anagnostidis, Antonio Orvieto,
  Sidak~Pal Singh, and Valentina Boeva.
\newblock Generalized linear mode connectivity for transformers.
\newblock In \emph{Advances in Neural Information Processing Systems
  (NeurIPS)}, 2025.

\bibitem[Touvron et~al.(2023)Touvron, Lavril, Izacard, Martinet, Lachaux,
  Lacroix, Rozi{\`e}re, Goyal, Hambro, Azhar, Rodriguez, Joulin, Grave, and
  Lample]{touvron2023llama}
Hugo Touvron, Thibaut Lavril, Gautier Izacard, Xavier Martinet, Marie-Anne
  Lachaux, Timoth{\'e}e Lacroix, Baptiste Rozi{\`e}re, Naman Goyal, Eric
  Hambro, Faisal Azhar, Aurelien Rodriguez, Armand Joulin, Edouard Grave, and
  Guillaume Lample.
\newblock {LLaMA}: Open and efficient foundation language models.
\newblock arXiv:2302.13971, 2023.

\bibitem[Trager et~al.(2020)Trager, Kohn, and Bruna]{trager2020pure}
Matthew Trager, Kathl{\'e}n Kohn, and Joan Bruna.
\newblock Pure and spurious critical points: a geometric study of linear
  networks.
\newblock In \emph{International Conference on Learning Representations
  (ICLR)}, 2020.

\bibitem[Tran et~al.(2025)Tran, Vo, Nguyen~The, Tran~Huu, Nguyen-Nhat, Tran,
  Pham, and Nguyen]{tran2025nfn}
Viet-Hoang Tran, Thieu~N. Vo, An~Nguyen~The, Tho Tran~Huu, Minh-Khoi
  Nguyen-Nhat, Thanh Tran, Duy-Tung Pham, and Tan~M. Nguyen.
\newblock Equivariant neural functional networks for transformers.
\newblock In \emph{International Conference on Learning Representations
  (ICLR)}, 2025.

\bibitem[Tran et~al.(2026{\natexlab{a}})Tran, Bui, Lai, Nguyen, Dam, and
  Nguyen]{tran2026conservation}
Viet-Hoang Tran, Vinh~Khanh Bui, Ngoc~Tan Lai, Nam Nguyen, Tuan Dam, and Tan~M.
  Nguyen.
\newblock Conservation laws for modern neural architectures.
\newblock In \emph{International Conference on Machine Learning (ICML)},
  2026{\natexlab{a}}.

\bibitem[Tran et~al.(2026{\natexlab{b}})Tran, Bui, Trinh, Lai, and
  Nguyen]{tran2026functional}
Viet-Hoang Tran, Vinh~Khanh Bui, Van-Hoan Trinh, Ngoc~Tan Lai, and Tan~M.
  Nguyen.
\newblock Functional equivalence in attention: A comprehensive study with
  applications to linear mode connectivity.
\newblock In \emph{International Conference on Machine Learning (ICML)},
  2026{\natexlab{b}}.

\bibitem[Vaswani et~al.(2017)Vaswani, Shazeer, Parmar, Uszkoreit, Jones, Gomez,
  Kaiser, and Polosukhin]{vaswani2017attention}
Ashish Vaswani, Noam Shazeer, Niki Parmar, Jakob Uszkoreit, Llion Jones,
  Aidan~N. Gomez, {\L}ukasz Kaiser, and Illia Polosukhin.
\newblock Attention is all you need.
\newblock In \emph{Advances in Neural Information Processing Systems
  (NeurIPS)}, 2017.

\bibitem[Vla{\v c}i{\'c} and B{\"o}lcskei(2021)]{vlacic2021affine}
Verner Vla{\v c}i{\'c} and Helmut B{\"o}lcskei.
\newblock Affine symmetries and neural network identifiability.
\newblock \emph{Advances in Mathematics}, 376:\penalty0 107485, 2021.

\bibitem[Watanabe(2009)]{watanabe2009algebraic}
Sumio Watanabe.
\newblock \emph{Algebraic Geometry and Statistical Learning Theory}.
\newblock Cambridge University Press, 2009.

\bibitem[Young et~al.(2024)]{young2024yi}
Alex Young et~al.
\newblock Yi: Open foundation models by {01.AI}.
\newblock arXiv:2403.04652, 2024.

\bibitem[Zhang and Sennrich(2019)]{zhang2019rmsnorm}
Biao Zhang and Rico Sennrich.
\newblock Root mean square layer normalization.
\newblock In \emph{Advances in Neural Information Processing Systems
  (NeurIPS)}, 2019.

\bibitem[Zhang et~al.(2025)Zhang, Zheng, Chen, and Li]{zhang2025rotation}
Binchi Zhang, Zaiyi Zheng, Zhengzhang Chen, and Jundong Li.
\newblock Beyond the permutation symmetry of transformers: The role of rotation
  for model fusion.
\newblock In \emph{Proceedings of the 42nd International Conference on Machine
  Learning}, volume 267 of \emph{Proceedings of Machine Learning Research},
  pages 77090--77106, 2025.

\bibitem[Zhang et~al.(2024)Zhang, Zeng, Wang, and Lu]{zhang2024tinyllama}
Peiyuan Zhang, Guangtao Zeng, Tianduo Wang, and Wei Lu.
\newblock {TinyLlama}: An open-source small language model.
\newblock arXiv:2401.02385, 2024.

\bibitem[Zhao et~al.(2023)Zhao, Ganev, Walters, Yu, and
  Dehmamy]{zhao2023symmetries}
Bo~Zhao, Iordan Ganev, Robin Walters, Rose Yu, and Nima Dehmamy.
\newblock Symmetries, flat minima, and the conserved quantities of gradient
  flow.
\newblock In \emph{International Conference on Learning Representations
  (ICLR)}, 2023.

\bibitem[Zhou et~al.(2023)Zhou, Yang, Burns, Cardace, Jiang, Sokota, Kolter,
  and Finn]{zhou2023nfn}
Allan Zhou, Kaien Yang, Kaylee Burns, Adriano Cardace, Yiding Jiang, Samuel
  Sokota, J.~Zico Kolter, and Chelsea Finn.
\newblock Permutation equivariant neural functionals.
\newblock In \emph{Advances in Neural Information Processing Systems
  (NeurIPS)}, 2023.

\end{thebibliography}
